\let\primitiveyear\year
\documentclass{ieeeaccess}
\usepackage{cite}
\usepackage{amsmath,amssymb,amsfonts}
\usepackage{cleveref}
\usepackage{booktabs}
\usepackage{tabularx}
\usepackage[table]{xcolor}
\usepackage{siunitx}
\usepackage{xurl}
\definecolor{urban}{HTML}{D63A3D}
\definecolor{roads}{HTML}{F95849}
\definecolor{bare}{HTML}{9A9A9A}
\definecolor{wetlands}{HTML}{966BC4}
\definecolor{water}{HTML}{2B50C6}
\definecolor{grassland}{HTML}{F99F27}
\definecolor{agricultural}{HTML}{FDD327}
\definecolor{broadleaves}{HTML}{249801}
\definecolor{coniferous}{HTML}{086200}
\definecolor{shrubs}{HTML}{8D8C00}
\definecolor{ignored}{HTML}{2C2C2C}
\usepackage[caption=false,font=footnotesize]{subfig}
\usepackage{algorithmic}
\usepackage{graphicx}
\usepackage{multirow}
\usepackage{textcomp}
\usepackage{adjustbox}
\let\accessyear\year
\let\year\primitiveyear
\let\year\accessyear
\definecolor{accessblue}{cmyk}{1,0.3,0,0.2}

\newcommand{\dataset}{GEOID-Land}

\makeatletter
\newcount\flush@guard
\newcommand{\flushallfloats}{%
  \@tempswafalse
  \ifx\@dbldeferlist\@empty\else\@tempswatrue\fi
  \ifx\@deferlist\@empty\else\@tempswatrue\fi
  \ifx\@currlist\@empty\else\@tempswatrue\fi
  \if@tempswa\expandafter\flushallfloats@do\else\typeout{flushallfloats: no pending floats, nothing to do}\fi}
\newcommand{\flushallfloats@do}{%
  \clearpage
  \flush@guard=0
  \loop
    \ifnum\numexpr(\ifx\@dbldeferlist\@empty0\else1\fi\ifx\@deferlist\@empty0\else1\fi)*(50-\flush@guard)\relax>0
    \advance\flush@guard by 1
    \clearpage
  \repeat
  \ifx\@dbltoplist\@empty\else\mbox{}\clearpage\fi
  \ifx\@dbltoplist\@empty\global\@colroom\@colht\global\vsize\@colht\fi
  \typeout{flushallfloats: done after \the\flush@guard\space extra page breaks}}
\makeatother
\usepackage{bm}
\makeatletter
\AtBeginDocument{\DeclareMathVersion{bold}
\SetSymbolFont{operators}{bold}{T1}{times}{b}{n}
\SetSymbolFont{NewLetters}{bold}{T1}{times}{b}{it}
\SetMathAlphabet{\mathrm}{bold}{T1}{times}{b}{n}
\SetMathAlphabet{\mathit}{bold}{T1}{times}{b}{it}
\SetMathAlphabet{\mathbf}{bold}{T1}{times}{b}{n}
\SetMathAlphabet{\mathtt}{bold}{OT1}{pcr}{b}{n}
\SetSymbolFont{symbols}{bold}{OMS}{cmsy}{b}{n}
\renewcommand\boldmath{\@nomath\boldmath\mathversion{bold}}}
\usepackage{xspace}
\usepackage{etoolbox}
\providecommand{\etal}{\emph{et al.}\xspace}
\makeatother

\def\BibTeX{{\rm B\kern-.05em{\sc i\kern-.025em b}\kern-.08em
    T\kern-.1667em\lower.7ex\hbox{E}\kern-.125emX}}

\begin{document}
\history{Date of publication xxxx 00, 0000, date of current version xxxx 00, 0000.}
\doi{10.1109/ACCESS.2024.0429000}

\title{GEOID-Land: a Pan-European Dataset and Benchmark for Season-Robust Land Cover Mapping}
\author{\uppercase{Luca Barco}\authorrefmark{1,2*}, \IEEEmembership{Member, IEEE},
\uppercase{Marco Galatola}\authorrefmark{2*}, 
\uppercase{Andrea Bragagnolo}\authorrefmark{2},
\uppercase{Gaetano Chiriaco}\authorrefmark{2}, \uppercase{Claudio Rossi}\authorrefmark{2},
\uppercase{Edoardo Arnaudo}\authorrefmark{2}, AND
\uppercase{Paolo Garza}\authorrefmark{1}
}
\address[1]{Machine Intelligence and Data Science group (MINDS) of Department of Control and Computer Engineering (DAUIN), Politecnico di Torino, Corso Duca degli Abruzzi 24, 10129 Torino (TO), Italy (e-mail: name.surname@polito.it)}
\address[2]{AI, Data and Space (ADS), Fondazione LINKS, Via Pier Carlo Boggio 61, 10138 Torino (TO), Italy (e-mail: name.surname@linksfoundation.com)}
\address[*]{Equal contribution}

\tfootnote{This work has been carried out in the context of projects FUTUREFOR (funded in the Horizon Europe Programme HORIZON-EUSPA-2023-SPACE under G.A. 101180278), TWINVERSE (funded in the Horizon Europe Programme HORIZON.2.5-Climate, Energy and Mobility under G.A. 101270783), and REHUBS (funded in the Horizon Europe Programme HORIZON.2.2-Culture, creativity and inclusive society under G.A. 101214051).}

\markboth
{Barco \headeretal: GEOID-Land: a Pan-European Dataset and Benchmark for Season-Robust Land Cover Mapping}
{Barco \headeretal: GEOID-Land: a Pan-European Dataset and Benchmark for Season-Robust Land Cover Mapping}

\corresp{Corresponding author: Luca Barco (e-mail: luca.barco@polito.it).}

\begin{abstract}
Deep learning models have recently enabled the on-demand generation of land cover and land use maps: given any area and date, a map can be produced on the fly rather than waiting for a periodic product. This flexibility exposes a key weakness: requests may occur at any time of the year, not just during the season the model was trained on. For this reason, land cover mapping from satellite imagery must account for seasonal shifts: land cover appearance changes with phenology, and models trained on one season generalize poorly to others. We study this gap by introducing \dataset, a Sentinel-2 dataset covering 749 European cities across diverse climatic zones, with up to four cloudless seasonal mosaics paired over the same areas, and dense 10-class labels derived from Urban Atlas and Copernicus High Resolution Layers. With three segmentation architectures, we show that single-season training degrades sharply across seasons (up to $-30.7$ F1 points from summer to winter). We then compare alternative strategies that exploit seasonal information at different stages: (i) random season selection during training, (ii) multi-temporal fusion at the input, feature, or logit level, (iii) dense seasonal contrastive loss, and (iv) seasonal test-time augmentation that sums the per-season logits.
Surprisingly, the simplest strategy (random season selection during training) already closes most of the gap. Specifically, one random season sample per area is a strong augmentation that recovers most of the loss within the same training budget and, for the larger backbones, matches the performance of the four season-specific models. Explicit integration of season information into models adds little beyond the random-season-selection training strategy. Specifically, multi-temporal fusion and seasonal contrastive learning add at most about 1 point to these backbones, while seasonal test-time augmentation improves every model at no training cost when several seasons are available; combined with random season selection, it is within 1 point of the best result on every architecture. Overall, these findings indicate that seasonal robustness is more derived from seasonal diversity in the data than from explicit season modeling.
\end{abstract}

\begin{keywords}
Land Cover Mapping, Multi-Temporal Fusion, Seasonal Contrastive Learning, Seasonal Generalization, Semantic Segmentation, Sentinel-2, Test-Time Augmentation.
\end{keywords}

\titlepgskip=-21pt

\maketitle
\section{Introduction}
\label{sec:intro}

Accurate, up-to-date land cover maps support environmental monitoring, urban planning, and hazard assessment, yet producing them by manual photo-interpretation does not scale. The Sentinel-2 constellation, with its open-access, 10\,m resolution, and high revisit frequency, has made data-driven mapping at a continental scale feasible and allows an area to be mapped on demand using its most recent acquisition. This allows for a timely map of the current state of an area, requested at any time of the year, rather than a retrospective, static annual product.

The aim of our work is on-demand mapping from a \textit{single acquisition}: given a Sentinel-2 image of an area, acquired at any time of the year, the model must return a robust land cover map, regardless of the period. The challenge largely rests on the fact that, while visual appearances may change drastically over the course of one year (e.g., cropland variation across seasons, deciduous forests remain bare in winter, snow can temporarily cover surfaces), the underlying semantic category should not change.
A natural alternative is a multi-temporal model fed with one image per season. However, such an input is inherently retrospective: a complete seasonal series becomes available only months after the first acquisition and maps the state of an area over a whole year rather than its current state. Instead, on-demand mapping requires a prediction from whatever acquisition is available at the request time. The problem is therefore not data availability but learning a model that generalizes across seasons from a single image.

Learning such a model requires robustness to two sources of distribution shift. The first is temporal: the spectral signature of a class follows its phenological cycle, so a model trained on images from a single season transfers poorly to the others. The second is spatial: since any area may be mapped on demand, the model must also generalize to regions with different climates and landscapes, where the same class can look very different from the training areas. We also illustrate this aspect qualitatively in Section \ref{sec:res_qual}. Since the considered land cover labels are stable across seasons for each area (i.e., each area is always associated with the same labels independently of the season), 
predictions on images of the same area acquired in different seasons should be consistent with each other: a model that is accurate in summer but labels leafless broadleaved forests as bare surfaces in winter produces maps that change with the acquisition date (season) rather than with the land cover.

Studying these aspects requires multiple seasonal images of the same areas sharing a single set of labels across geographically diverse regions. Existing resources do not provide this. Operational 10\,m products either provide one annual land cover map, which merges all seasons into one label map, or per-acquisition predictions without a controlled multi-season evaluation, while existing benchmarks either cover a single season, sample different seasons over different regions, or are restricted to a single country or a few areas (\Cref{tab:dataset_comparison}). To our knowledge, no benchmark pairs multiple cloud-free seasonal mosaics of the same areas with dense labels and geographically disjoint splits, where a seasonal mosaic is a single image of an area obtained by compositing all the low-cloud acquisitions within a given season into one cloud-free observation (\Cref{sec:dataset}).

\begin{table*}[!t]
  \centering
  \caption{Representative land cover datasets and benchmarks on Sentinel-2 or aerial imagery. \textbf{Sampling}: temporal regime (single date, SITS, etc.). \textbf{Area}: total footprint. \textbf{Task}: classification (Cls) or segmentation (Seg).}
  \label{tab:dataset_comparison}
  \footnotesize
  \setlength{\tabcolsep}{4pt}
  \begin{tabular*}{\textwidth}{@{\extracolsep{\fill}}lllcrcl@{}}
    \toprule
    \textbf{Dataset} & \textbf{Region} & \textbf{Sampling} & \textbf{Resol.} & \textbf{Area (km$^2$)} & \textbf{\#Classes} & \textbf{Task} \\
    \midrule
    Dynamic World~\cite{brown2022dynamicworld}      & Global                 & Per-acquisition        & \SI{10}{\metre}                & Global$^\star$          & 9      & Seg \\
    ESA WorldCover~\cite{zanaga2022worldcover}      & Global                 & Annual                 & \SI{10}{\metre}                & Global$^\star$          & 11     & Seg \\
    S2GLC~\cite{malinowski2020s2glc}                & Europe                 & Annual aggregate       & \SI{10}{\metre}                & European$^\star$        & 13     & Seg \\
    \midrule
    BigEarthNet~\cite{sumbul2019bigearthnet}        & 10 countries (Europe)  & Single date            & \SI{10}{\metre}                & $\sim$850\,000          & 19/43  & Cls \\
    So2Sat LCZ42~\cite{zhu2020so2sat}               & 52 cities (global)     & Single date            & \SI{10}{\metre}                & $\sim$40\,000           & 17     & Cls \\
    \midrule
    OpenEarthMap~\cite{xia2023openearthmap}         & 44 countries           & Single date            & \SIrange{0.25}{0.5}{\metre}    & $\sim$800               & 8      & Seg \\
    FLAIR~\cite{garioud2023flair}                   & France                 & Aerial + S2 SITS       & \SI{0.2}{\metre}\,/\,\SI{10}{\metre} & $\sim$800$^\dagger$ & 13--19 & Seg \\
    \midrule
    PASTIS~\cite{garnot2021pastis}                  & 4 regions (France)     & SITS (38--61 dates)    & \SI{10}{\metre}                & $\sim$4\,000            & 18     & Seg / panoptic \\
    DynamicEarthNet~\cite{toker2022dynamicearthnet} & 75 AOIs (global)       & Daily / monthly labels & \SI{3}{\metre}                 & $\sim$700               & 7      & Seg / change \\
    SeasoNet~\cite{kossmann2022seasonet}            & Germany                & 4 seasons              & \SI{10}{\metre}                & $\sim$360\,000$^\ddagger$       & 33     & Seg \\
    SEN12MS~\cite{schmitt2019sen12ms}               & Global                 & 4 seasons (unpaired)   & \SI{10}{\metre}                & $\sim$1\,180\,000       & 17     & Seg (weak) \\
    \midrule
    \textbf{\dataset}                               & 38 countries (Europe)  & 4 seasons (paired)     & \SI{10}{\metre}                & $\sim$584\,000       & 10     & Seg \\
    \bottomrule
  \end{tabular*}

  \smallskip
  \raggedright\scriptsize
  $^\star$Continental or global operational land cover product, not designed as a curated ML benchmark; its area is not directly comparable to benchmark corpora.\\
  $^\dagger$FLAIR-1 statistics. All area figures are approximate, computed as the number of patches $\times$ (patch side in pixels $\times$ resolution)$^2$, counting each location once.\\
  $^\ddagger$Footprint bounded by the area of Germany, which SeasoNet covers in each season.
\end{table*}

Paired seasonal acquisitions also make it possible to study how to reduce this gap. Seasonal information can enter a segmentation pipeline at different levels: (i) in the training data, by sampling a random season of each area at every training step; (ii) in the input, features, or logits, by fusing all seasons with a multi-temporal network; (iii) in the loss, by encouraging season-invariant features~\cite{manas2021seco}; or (iv) at inference, by aggregating predictions across seasons with test-time augmentation (TTA). These strategies differ widely in cost and have not been compared under the same data, training schedule, and architectures. Since our goal is on-demand mapping, where only the most recent acquisition of an area can be relied upon, we evaluate all strategies primarily on single images. Only (i) and (iii) preserve this setting; (ii) and (iv) are treated as complements and comparisons for when several acquisitions are available, not as substitutes for a season-robust single-image model.

Our experiments show that the seasonal gap is substantial: a model trained on a single season loses on average 9.9--14.5 F1 points on the other seasons, and 24.0--30.7 points when trained in summer and tested in winter, with respect to a model trained in winter, mostly on seasonally variable vegetation classes. Data-level diversity (i) closes almost all of this gap: sampling a random season for each training crop, at the same budget as single-season training, matches a set of four season-specific models for the two larger backbones. Surprisingly, other strategies add little on top of this. Seasonal contrastive learning (iii) improves the smallest backbone by about two points and the larger ones by at most one. Multi-temporal fusion (ii) gains less than one point when all four seasons are available and degrades when some are missing; native multi-temporal architectures lose 12.6--20.7 points when given a single image, whereas random season selection (i) with the larger backbones matches them even when they receive all four seasons. Finally, combining random season selection with seasonal TTA (iv) brings every backbone within one point of the best overall result. These findings suggest that seasonal diversity in the training data, rather than architectural or loss-level season modeling, is the main driver of seasonal robustness.

Our contributions can be summarized as follows:
\begin{itemize}
    \item We curate and release \textbf{\dataset{}} (Geospatial Earth Observation Imagery Dataset for Land Cover), a large-scale, multi-seasonal Sentinel-2 land cover dataset covering 749 European cities (1{,}418 tiles, 5{,}401 seasonal images), with four cloudless seasonal mosaics paired over the same areas, specifically aimed at seasonal analyses.
    \item We conduct extensive \textbf{seasonal gap benchmarking} with three representative segmentation architectures (two convolutional (UPerNet with a ResNet-50 or a ConvNeXt-L encoder) and one transformer-based (SegFormer with a MiT-B5 encoder)), quantifying how models trained on one season generalize to the others.
    \item We compare \textbf{strategies to exploit multi-seasonal information} at four different levels: (i) random season selection, (ii) five multi-temporal fusion variants and five native multi-temporal architectures, (iii) a dense adaptation of seasonal contrastive learning with location- and class-based pairing, and (iv) a training-free seasonal TTA. All strategies are trained for the same number of epochs and the same number of crop locations per epoch (joint multi-season strategies thus process up to four times as many images per epoch), averaged over three seeds, and evaluated on both single images and complete seasonal sequences.
\end{itemize}

\dataset{} is publicly available on Hugging Face\footnote{\url{https://hf.co/datasets/links-ads/geoid-land}}, together with the code used in our experiments on GitHub\footnote{\url{https://github.com/links-ads/geoid-land}}.
 
The remainder of this document is organized as follows. \Cref{sec:related_work} reviews land cover datasets and seasonal modeling. \Cref{sec:dataset} describes \dataset{}. \Cref{sec:methodology} presents the training and inference strategies and the experimental setup. \Cref{sec:results} reports the results, and \Cref{sec:conclusion} concludes the paper.

\section{Related Work}
\label{sec:related_work}

\subsubsection{Land cover datasets and benchmarks}
Several operational products provide land cover maps at 10\,m resolution. ESA WorldCover~\cite{zanaga2022worldcover} fuses Sentinel-1 and Sentinel-2 data into 11 classes and is distributed as annual maps, and the Esri land cover map~\cite{karra2021esri} similarly derives an annual product from Sentinel-2. Dynamic World~\cite{brown2022dynamicworld} instead provides per-acquisition predictions in 9 classes from a model trained on approximately 24\,000 annotated tiles.
At the European scale, S2GLC~\cite{malinowski2020s2glc} classifies multi-temporal 2017 Sentinel-2 acquisitions into 13 classes using labels derived from CORINE Land Cover (CLC)~\cite{clc2018} and the Copernicus High Resolution Layers (HRL)~\cite{hrl2018forest,hrl2018grassland}, and ELC10~\cite{venter2021elc10} maps Europe from Sentinel-1 and Sentinel-2 using LUCAS in situ points as training data. These products provide either annual maps or per-acquisition predictions, but they are not designed as machine learning benchmarks with fixed splits, and none of them supports a controlled evaluation across seasons.

Among curated benchmarks, BigEarthNet~\cite{sumbul2019bigearthnet} and So2Sat LCZ42~\cite{zhu2020so2sat} provide large collections of single-date Sentinel-2 patches, but with image-level labels for multi-label land cover classification and local climate zone classification, respectively. Dense segmentation benchmarks are mostly built on very high resolution (VHR) imagery: OpenEarthMap~\cite{xia2023openearthmap} provides 5\,000 globally distributed images with 8 classes, FLAIR~\cite{garioud2023flair} provides 0.20\,m aerial imagery over France with a paired Sentinel-2 time-series branch,
and MiniFrance~\cite{castillo2022minifrance} uses Urban Atlas labels over aerial imagery of French cities. Among multi-temporal benchmarks, DynamicEarthNet~\cite{toker2022dynamicearthnet} provides daily 3\,m imagery with monthly labels, and PASTIS~\cite{garnot2021pastis} provides dense Sentinel-2 time series for crop segmentation. Two datasets explicitly cover the seasons. SEN12MS~\cite{schmitt2019sen12ms} samples all four seasons globally, but each region is observed in a single season, and the labels derive from coarse MODIS products. SeasoNet~\cite{kossmann2022seasonet} provides co-registered seasonal Sentinel-2 imagery with CLC-derived labels and is the closest to our setting, but it is restricted to Germany. No prior benchmark combines pan-European Sentinel-2 imagery, four cloud-free seasonal mosaics paired over the same areas, and dense labels.
\begin{figure*}[t]
    \centering
    \subfloat[]{\includegraphics[height=0.232\textwidth]{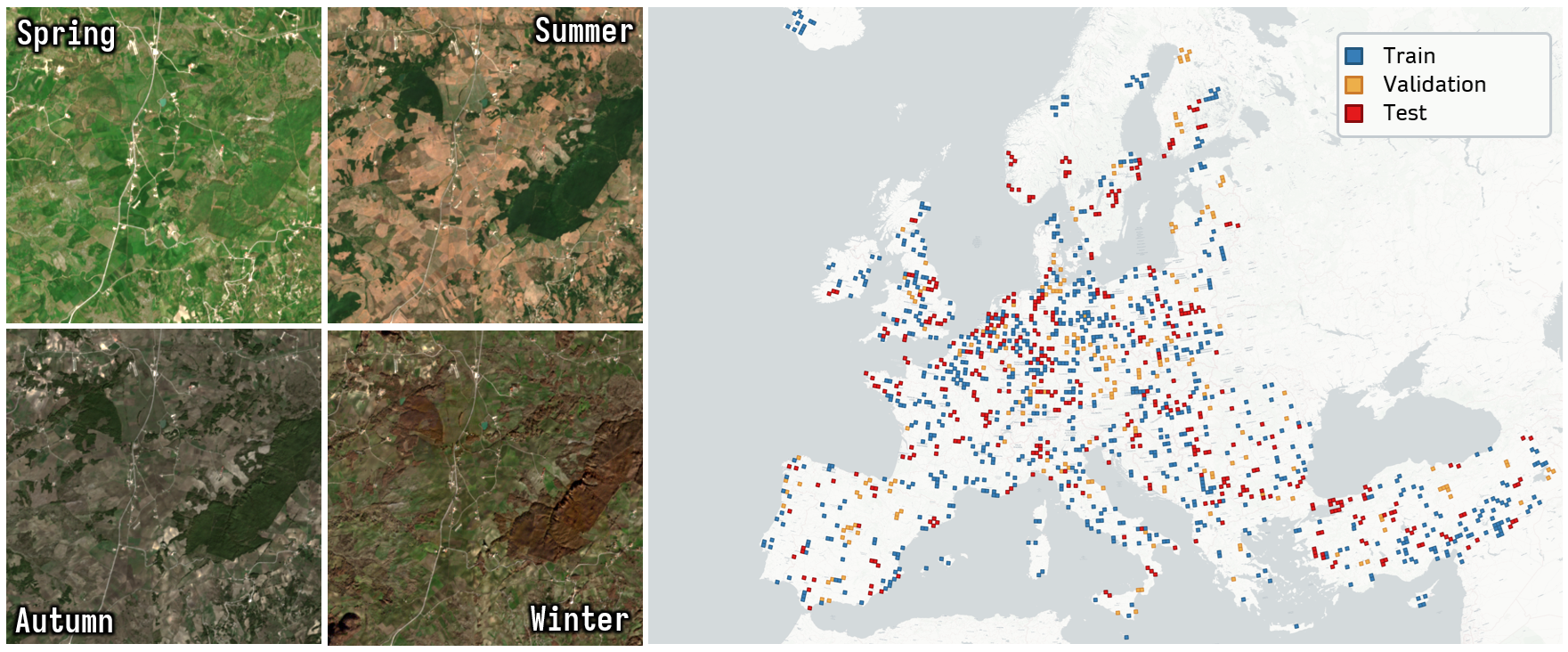}%
        \label{fig:dataset_overview}}
    \hfill
    \subfloat[]{\includegraphics[height=0.232\textwidth]{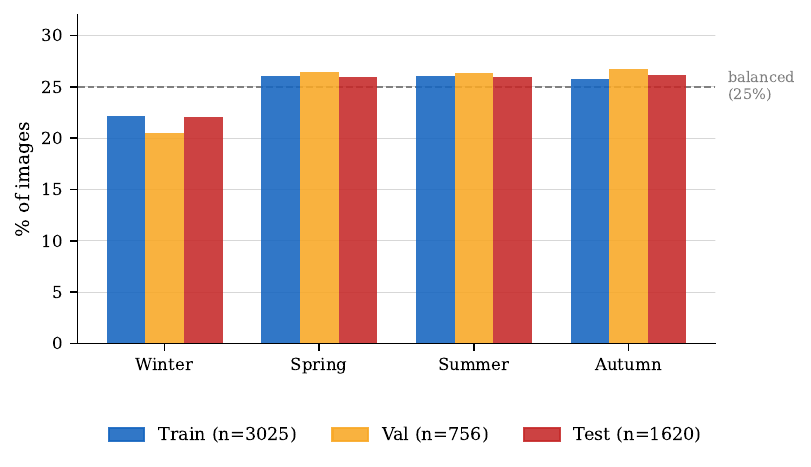}%
        \label{fig:season_occ}}
    \\
    \subfloat[]{\includegraphics[height=0.165\textwidth]{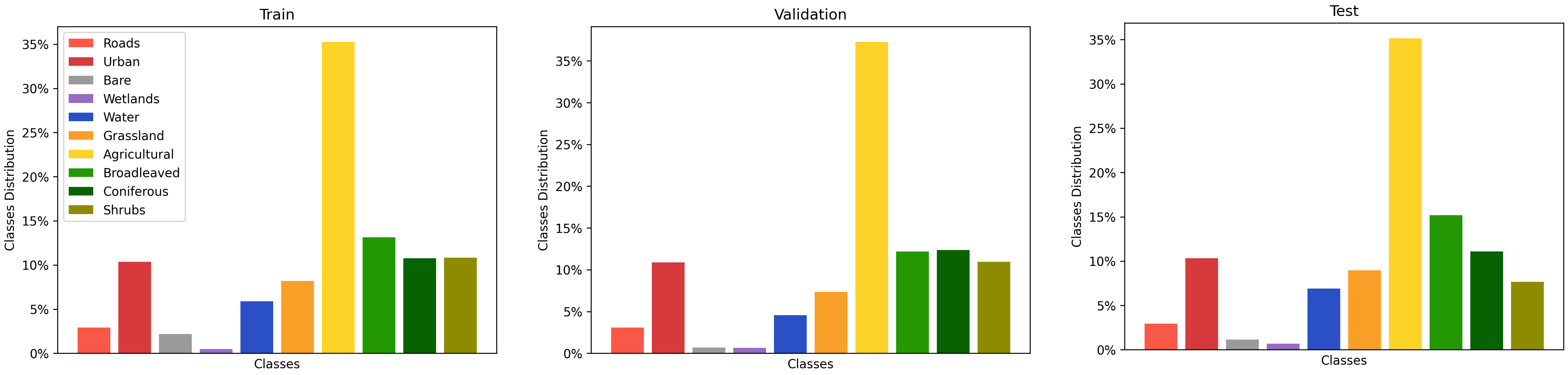}%
        \label{fig:class_dist}}
    \hfill
    \subfloat[]{\includegraphics[height=0.165\textwidth]{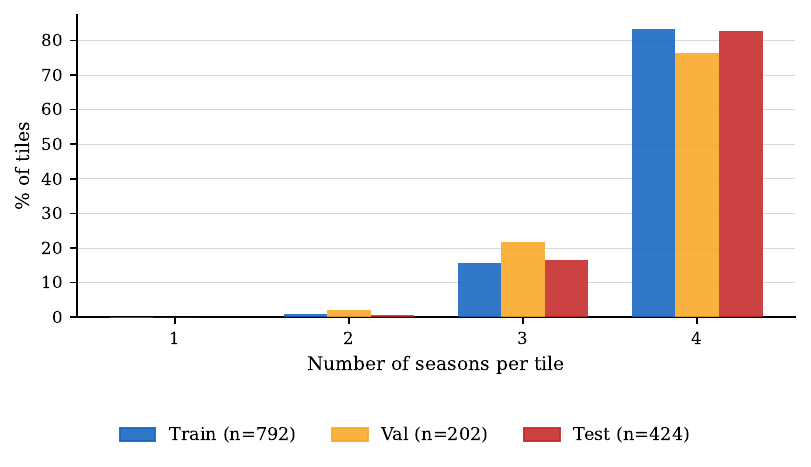}%
        \label{fig:season_compl}}
    \caption{\dataset{} overview. (a) Left: one tile across the four seasonal windows, showing the captured phenological variability; right: distribution of the 749 cities over the train/validation/test splits. (b) Distribution of samples by season. (c) Class distribution. (d) Portion of tiles ($2048\times2048$ px) containing imagery from one, two, three, or all four seasons.}
    \label{fig:dataset}
\end{figure*}
\begin{figure*}
    \centering
    \begin{minipage}[c]{0.7\linewidth}
        \includegraphics[width=\linewidth]{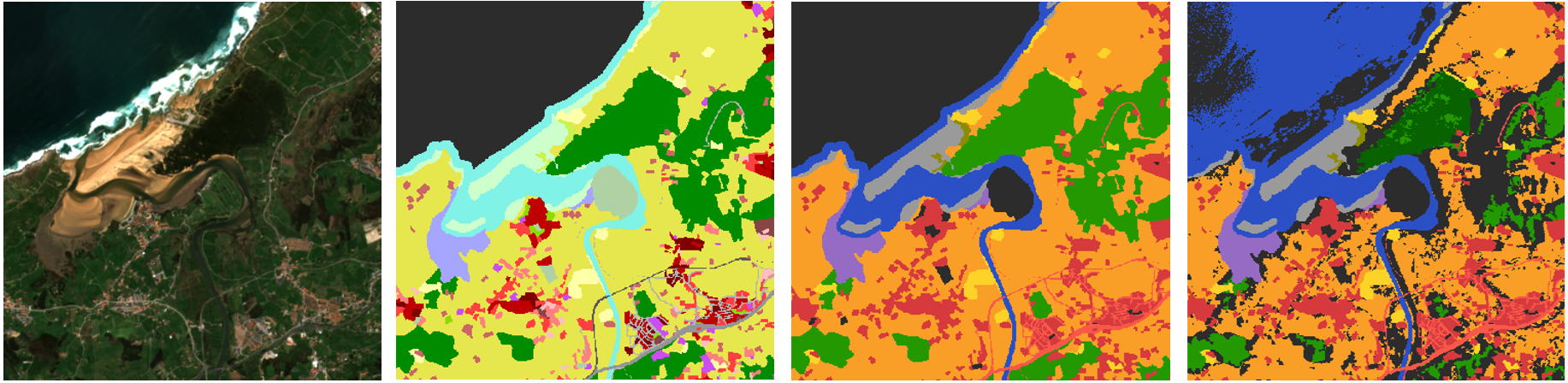}
    \end{minipage}
    \hspace{4pt}
    \begin{minipage}[c]{0.12\linewidth}
        \includegraphics[width=\linewidth]{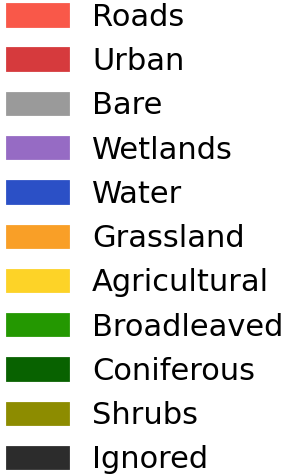}
    \end{minipage}
    \caption{Left: label refinement pipeline. S2 L2A image, raw UA labels, aggregated labels, and final labels filtered through HRL layers. Right: class legend.}
    \label{fig:label_proc}
\end{figure*}

\subsubsection{Segmentation and multi-temporal architectures}
Encoder-decoder networks, such as fully convolutional networks~\cite{long2015fcn} and U-Net~\cite{ronneberger2015unet}, remain common baselines for dense segmentation of multispectral imagery. Later designs improved either the decoder, as in UPerNet~\cite{xiao2018upernet}, which aggregates multi-scale context with a feature pyramid network (FPN) and a pyramid pooling module (PPM), or the encoder, from residual networks~\cite{7780459} to modernized convolutional networks such as ConvNeXt~\cite{liu2022convnext} and hierarchical transformers such as SegFormer~\cite{xie2021segformer}. We adopt these designs as single-image backbones, covering both convolutional and attention-based families.

Multi-temporal methods are common in remote sensing, in particular for crop mapping, where dense Sentinel-2 time series are processed by dedicated spatio-temporal architectures. L-TAE~\cite{garnot2020ltae} and its convolutional extension U-TAE~\cite{garnot2021pastis} encode each acquisition with a shared encoder and aggregate the dates with lightweight temporal attention, while TSViT~\cite{Tarasiou_2023_CVPR} factorizes a vision transformer into a temporal encoder followed by a spatial one, with positional encodings tied to the acquisition date. These architectures fuse the dates at the feature level; the dates can also be stacked at the input or combined at the output by merging per-date predictions, a distinction we adopt for our fusion variants. More recently, geospatial foundation models have been pre-trained on large collections of multi-temporal imagery. Prithvi-EO-2.0~\cite{11296896} is a vision transformer with attention across space and time and with temporal and location embeddings, pre-trained on 4.2 million time series from the Harmonized Landsat and Sentinel-2 archive. Galileo~\cite{pmlr-v267-tseng25a} is a multimodal transformer pre-trained on optical, radar, elevation, and weather inputs over space and time, with two self-supervised objectives targeting global and local features. These models combine the acquisitions inside the network and are usually trained and evaluated on sequences. PANGAEA~\cite{marsocci2024pangaea} compares uni-temporal and multi-temporal inputs for several foundation models, but not under a controlled seasonal shift, and how these models behave when only one acquisition, possibly from an unseen season, is available remains largely unexplored. We evaluate these architectures as native multi-temporal baselines, with both the complete seasonal sequence and a single image as input.

\subsubsection{Seasonal shift and seasonal robustness}
Seasonal shift has received less attention than multi-temporal modeling. Hu~\etal~\cite{hu2021generalization} measure the accuracy loss on SEN12MS when models are tested on seasons not seen during training, showing that seasonal distribution shift is a measurable effect. Geographic shift has been studied more widely: LoveDA~\cite{wang2021loveda} benchmarks domain adaptation between urban and rural scenes, and TimeMatch~\cite{nyborg2022timematch} shows that, for crop mapping across regions, much of the shift is temporal, since the same crop reaches the same phenological stage at different dates in different regions. On-demand mapping is exposed to both, as any area can be requested at any time of the year, yet the two have rarely been studied together for dense land cover segmentation. Temporal consistency of land cover predictions has been addressed across years for the production of annual maps, either with post-classification temporal filters~\cite{souza2020mapbiomas} or with time-series classifiers~\cite{sedona2023consistent}; within a year, however, seasonal evaluations such as~\cite{hu2021generalization} report accuracy per season, rather than whether predictions for the same area agree across seasons.

At the data level, sampling different acquisition dates during training is a common but rarely discussed form of augmentation: self-supervised methods such as SeCo~\cite{manas2021seco} and SSL4EO-S12~\cite{wang2023ssl4eo} draw seasonal views of the same location at random. In supervised land cover segmentation, however, its effect on seasonal robustness has not been measured against approaches that model the seasons explicitly.

At the loss level, contrastive self-supervised learning has been adapted to Earth observation by exploiting time. GASSL~\cite{ayush2021gassl} uses co-located images acquired at different times as positive pairs, SeCo~\cite{manas2021seco} learns season-invariant representations from images of the same location in different seasons, SSL4EO-S12~\cite{wang2023ssl4eo} extends this idea to a large multimodal and multi-seasonal corpus, and CaCo~\cite{mall2023caco} distinguishes short-term, seasonal changes from long-term ones. These methods operate at the image level as pre-training schemes, and their benefit for downstream segmentation under seasonal shift is not evaluated directly. Dense contrastive objectives, which define positives between pixels or local features~\cite{wang2021densecl,xie2021pixpro}, and supervised contrastive learning~\cite{khosla2020supcon}, which defines positives from class labels, provide the two ingredients of our seasonal contrastive loss: pixel correspondences across co-registered seasons and pairing by location or by class.

At inference, test-time augmentation (TTA), i.e., aggregating the predictions obtained on multiple transformed versions of a test input, is an established inference strategy in image classification~\cite{shanmugam2021tta} and segmentation~\cite{wang2019tta}. It differs from test-time adaptation~\cite{wang2021tent}, which updates the model parameters on unlabeled test data: in TTA, the model is left unchanged. The transformations are usually geometric or photometric perturbations of a single image. When co-registered acquisitions of the same area are available, the seasons provide a natural, physically grounded set of views of the same scene. Operational products already aggregate per-acquisition predictions over time, e.g., the annual Esri map~\cite{karra2021esri} and temporal composites of Dynamic World outputs~\cite{brown2022dynamicworld}, but such aggregation has not been evaluated as a TTA strategy against training-time alternatives for land cover segmentation.

\subsubsection{Positioning of this work}
Prior work shows that seasonal shift is measurable~\cite{hu2021generalization} and that co-located seasonal images are a useful learning signal~\cite{manas2021seco}, but the strategies that exploit seasonality have been studied in isolation, on different data, and mostly with multi-temporal inputs at inference. We compare them on the same data, with the same training budget and architectures, at four levels: (i) training data, (ii) input, features, or logits, (iii) loss, and (iv) inference. In line with on-demand mapping, single-image inference is the primary evaluation setting, and multi-season inputs are treated as a complement for when several acquisitions are available.

\section{Dataset}
\label{sec:dataset}

\dataset{} covers 749 European cities (Urban Atlas functional urban areas) in 38 countries, drawn from the Urban Atlas 2018 reference database, spanning Mediterranean, oceanic, continental, and boreal climatic zones (\Cref{fig:dataset_overview}). For each city, we collect Sentinel-2 L2A acquisitions from the four seasons of 2018.
To minimize cloud cover and obtain a representative \textit{seasonal look} for each tile, we generate a single seasonal median composite from a time series of satellite passes.
Seasonal mosaics serve as a controlled proxy for single acquisitions: they isolate the seasonal shift from cloud, haze, and shadow artifacts, so the gaps measured here are likely a lower bound of those observed on raw single-date imagery.
Each acquisition window is restricted to a 60-day interval centered on the core of the season, i.e., Winter (15~Dec~2017--15~Feb~2018), Spring (15~Mar--15~May), Summer (15~Jun--15~Aug), and Autumn (15~Sep--15~Nov), to sample the core of each season rather than transitional periods, although the phenological stage reached within a window varies with latitude and climate.
Specifically, for each tile and season, we retrieve all L2A scenes with scene-level cloud cover below 10\% and compute the per-pixel temporal median across them; no per-pixel cloud or scene-classification (SCL) mask is applied, and the median suppresses residual clouds and shadows that appear in only a minority of acquisitions. Snow is not masked since it is part of the winter appearance that the model must handle: according to an NDSI-based estimate (NDSI\,$>\!0.4$), about 16\% of winter images have more than 20\% of their valid pixels snow-covered, against less than 5\% of spring images and less than 1\% of summer and autumn images. 
By design, we aim for tiles with a complete seasonal set, and \Cref{fig:season_compl} confirms that the large majority provide all four acquisitions. However, coverage remains uneven across seasons (\Cref{fig:season_occ}): winter is the only season falling below the 25\% balanced share, as persistent cloud cover, snow, and low solar illumination inherently limit the number of usable cloudless acquisitions in that window.
We discard the three 60\,m atmospheric bands (B1, B9, B10) and resample the remaining 20\,m bands to 10\,m with nearest-neighbor interpolation on the native Sentinel-2 grid, so that the original radiometry is preserved, retaining 10 of the 13 Sentinel-2 bands at 10\,m GSD, tiled into nonoverlapping $2048\times2048$ images per city UTM zone, yielding 1{,}418 tiles and 5{,}401 tile-season images in total. Tiles are placed on a regular grid of $20.48\times20.48$\,km cells aligned to the city's UTM zone. A cell is retained only if at least 20\% of its area falls within the city's UA extent and it does not overlap a cell already retained for that city. To limit redundancy and the dominance of large metropolitan areas, 25\% of the eligible cells are then sampled at random for each city (at least one per city). \Cref{tab:dataset_comparison} compares \dataset{} with representative land cover datasets and benchmarks.

\subsubsection{Label generation and refinement.} Ground truth labels derive from the Urban Atlas 2018 product~\cite{urbanatlas2018}. Urban Atlas is a land-\emph{use} inventory whose 27-class taxonomy encodes fine functional distinctions, such as graded densities of urban fabric and separate industrial, commercial, and transport units, that are neither spectrally separable at 10\,m GSD nor meaningful for land cover mapping. We therefore remap it to a compact 10-class land cover taxonomy (\textit{Urban}, \textit{Roads}, \textit{Bare surfaces}, \textit{Wetlands}, \textit{Water}, \textit{Grassland}, \textit{Agricultural}, \textit{Broadleaves}, \textit{Coniferous}, \textit{Shrubs}), retaining only categories with a stable spectral signature to provide cleaner and more balanced supervision. \textit{Bare} corresponds to UA class 33000 (open spaces with little or no vegetation, such as beaches, dunes, bare rock, and glaciers) and is therefore referred to as \emph{bare surfaces}. Mineral extraction and dump sites (13100), construction sites (13300), and land without current use (13400) are instead assigned to \textit{Urban}: although they are often spectrally bare, they are human-made or disturbed surfaces embedded in the urban fabric, mixed with buildings, machinery, and paved areas, and their cover changes rapidly over time, so they do not share the stable natural surface conditions that characterize class 33000.
The full correspondence between the Urban Atlas codes and our classes is given in \Cref{tab:class_mapping}.
Within this remapping, two choices are worth noting: road and railroad infrastructure is kept as a separate \textit{Roads} class rather than collapsed into \textit{Urban}, given its distinct linear morphology; and forest is explicitly split into \textit{Broadleaves} and \textit{Coniferous}, since the two exhibit markedly different phenological behavior across seasons, which is central to this work. Categories without a consistent land cover interpretation are assigned the ignore index. An example of this process is given in \Cref{fig:label_proc}.

Labels are further refined using Copernicus HRL layers. Forest pixels are filtered by intersection with the HRL Forest Type layer, with the broadleaved/coniferous distinction derived from HRL. Grassland is retained only where UA and HRL Grassland agree. Forest and grassland pixels on which UA and HRL disagree are assigned the ignore index rather than relabeled, so that only pixels confirmed by both sources supervise these classes. Water is extended along coastlines by assigning NDWI\,$>\!0.5$ pixels to \textit{Water} where the original label is the ignore index. NDWI is computed on a single reference acquisition per tile, namely the spring image, or the first available among summer, autumn, and winter when spring is missing, and the same extension is applied to all seasonal labels of the tile, keeping them season-invariant. Finally, pixels without valid Sentinel-2 data in a given season are set to the ignore index in that season's label only. After refinement, about 50\% of the pixels carry a valid label (50.9\%, 48.8\%, and 50.1\% for training, validation, and test, respectively). The resulting class distribution is shown in \Cref{fig:class_dist}. By construction, the labels encode the season-invariant land cover class rather than the appearance of any single acquisition: Urban Atlas is manually refined and classified through visual interpretation of VHR imagery acquired over 2017--2019~\cite{ua_mapping_guide_v63}, and the HRL refinement layers are annual products. This matches land cover as a stable property and motivates the multi-seasonal strategies of \Cref{sec:methodology}.
Crucially, because the four seasonal mosaics are paired over the same areas, the dataset supports methods that exploit cross-season correspondence.

\subsubsection{Splits.} Splits are constructed at the city level to prevent geographic leakage. City assignment is formulated as an integer linear program that assigns each city to exactly one split while minimizing the total absolute deviation between achieved and target numbers of tile-season images, with targets of 56\%, 14\%, and 30\% for training, validation, and test, respectively, yielding 425, 123, and 201 cities, with a total of 792, 202, and 424 tiles (3{,}025, 756, and 1{,}620 tile-season images) for training, validation, and test respectively. No spatial buffer is enforced between cities of different splits. The resulting seasonal distribution for each split is shown in \Cref{fig:season_occ}.
\begin{table}[!t]
    \centering
    \caption{Mapping from Urban Atlas 2018 classes to the 10-class taxonomy adopted in this work. The ignore index (255) denotes pixels excluded from training and evaluation.}
    \label{tab:class_mapping}
    \footnotesize
    \setlength{\tabcolsep}{4pt}
    \renewcommand{\arraystretch}{1.1}
    \begin{tabularx}{\columnwidth}{@{}l>{\raggedright\arraybackslash}Xc@{}}
        \toprule
        \textbf{LC Class} & \textbf{UA Codes} & \textbf{Color} \\
        \midrule
        Urban                 & 11100, 11210, 11220, 11230, 11240, 11300, 12100, 12300, 12400, 13100, 13300, 13400 & \cellcolor{urban!80} \\
        Roads                 & 12210, 12220, 12230         & \cellcolor{roads!80} \\
        Bare Surfaces         & 33000                       & \cellcolor{bare!80} \\
        Wetlands              & 40000                       & \cellcolor{wetlands!80} \\
        Water                 & 50000                       & \cellcolor{water!80} \\
        Grassland             & 23000                       & \cellcolor{grassland!80} \\
        Agricultural          & 21000, 22000, 24000, 25000  & \cellcolor{agricultural!80} \\
        Broadleaves$^\dagger$ & 31000                       & \cellcolor{broadleaves!80} \\
        Coniferous$^\dagger$  & 31000                       & \cellcolor{coniferous!80} \\
        Shrubs                & 32000                       & \cellcolor{shrubs!80} \\
        Ignored               & 14100, 14200, 91000, 92000  & \cellcolor{ignored!80} \\
        \bottomrule
    \end{tabularx}

    \smallskip
    \raggedright\scriptsize
    $^\dagger$Broadleaves/Coniferous split determined using the HRL Forest Type layer.
\end{table}

\section{Methodology}
\label{sec:methodology}
\begin{figure*}[t]
    \centering
    \resizebox{\textwidth}{!}{\includegraphics{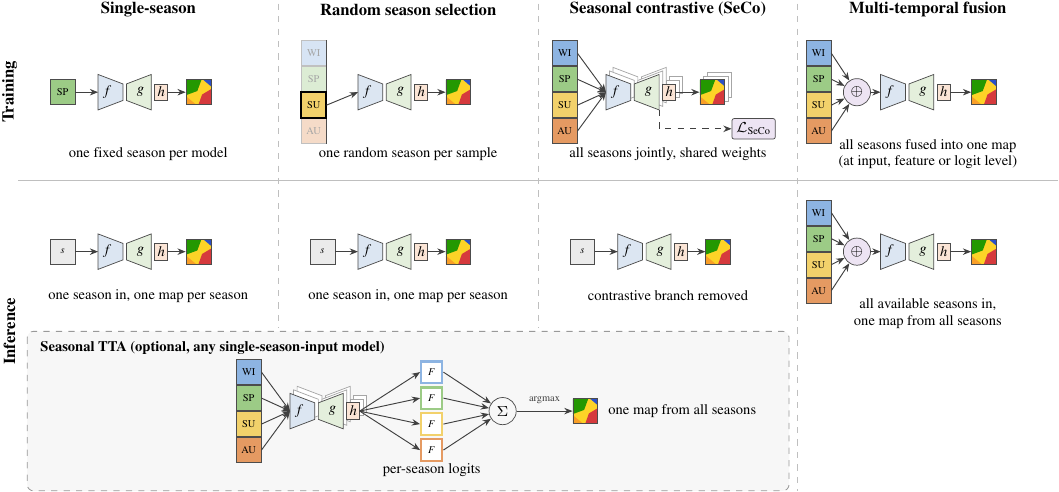}}
    \caption{Overview of the training and inference strategies. Each colored square represents the acquisition of the same area in one season; $f$, $g$, $h$ are the encoder, decoder, and segmentation head. Single-season, random season selection, and SeCo models take one season as input at inference and produce one map per season; seasonal TTA optionally combines these maps by summing the per-season logits. Multi-temporal models fuse all available seasons inside the network and produce a single map. The figure illustrates input-level (early) fusion, while the late variants (\Cref{sec:mt}) fuse decoder features or logits.}
    \label{fig:strategies}
\end{figure*}
\subsection{Problem Statement}
\label{sec:problem}

Land cover mapping is formulated as a dense semantic segmentation task. Given a Sentinel-2 input $\mathbf{X} \in \mathbb{R}^{C \times H \times W}$ with $C = 10$ spectral bands, the goal is to predict a class label $y_{i,j} \in \{0, \ldots, 9\}$ for each pixel $(i,j)$, following the 10-class taxonomy described in \Cref{sec:dataset}. This is achieved through a deep learning model $F$ such that
\begin{equation}
    \mathbf{Y} = \arg\max F(\mathbf{X}), \qquad \mathbf{Y} \in \{0, \ldots, 9\}^{H \times W},
    \label{eq:segmentation}
\end{equation}
where $F$ produces per-pixel logits over the 10 classes and the $\arg\max$ is taken over the class dimension. In the reference labels, pixels without a valid class (\Cref{sec:dataset}) take an additional ignore value (255) and are excluded from the loss and from all metrics.
All methods share an encoder-decoder architecture, where $F$ decomposes as
\begin{equation}
    F = h_\psi \circ g_\phi \circ f_\theta,
    \label{eq:architecture}
\end{equation}
with $f_\theta$ an encoder extracting hierarchical features at progressively reduced spatial resolution, $g_\phi$ a decoder fusing them into a single feature map $\mathbf{Z} \in \mathbb{R}^{D \times H/4 \times W/4}$, and $h_\psi$ a segmentation head (a $1\times1$ convolution followed by $\times4$ bilinear upsampling) mapping decoder features to per-pixel logits.

Three encoder-decoder configurations are evaluated, covering both attention-based and convolutional designs at different capacities: SegFormer~\cite{xie2021segformer} with the MiT-B5 encoder (82.0\,M parameters), and UPerNet~\cite{xiao2018upernet} with either a ResNet-50~\cite{7780459} (30.0\,M) or a ConvNeXt-L~\cite{liu2022convnext} (200.5\,M) encoder. Accordingly, $f_\theta$ is instantiated as MiT-B5, ResNet-50, or ConvNeXt-L, while $g_\phi$ is the corresponding all-MLP SegFormer decoder or the PPM+FPN UPerNet decoder. ResNet-50 is the standard convolutional baseline in remote sensing segmentation; ConvNeXt-L is a modern, high-capacity CNN sharing the same UPerNet decoder, so that the comparison between the two isolates the effect of the encoder; SegFormer MiT-B5 tests whether the findings transfer to hierarchical vision transformers with global self-attention.

\paragraph{Seasonal notation.} Each tile $t$ is observed in a subset $\mathcal{S}_t \subseteq \mathcal{S} = \{\text{WI}, \text{SP}, \text{SU}, \text{AU}\}$ of the four seasons, since not every tile has a valid mosaic for every season (\Cref{fig:season_compl}). We denote by $\mathbf{X}_{t,s}$ the acquisition of tile $t$ in season $s \in \mathcal{S}_t$ and all seasonal acquisitions of a tile share the same target $\mathbf{Y}_t$. The goal is thus a model robust to seasonal changes in the visual appearance, so that the maps predicted for the same tile in different seasons are both accurate and consistent with each other. Unless stated otherwise, models therefore receive a single seasonal image at test time; the use of several seasons at inference is evaluated separately.

\paragraph{Overview.} For each architecture, \emph{single-season} training first quantifies the seasonal gap by training on one season and testing on all of them. We then compare the four levels at which seasonal information can enter the pipeline: (i) the training data, with \emph{random season selection} (RSS), which exposes a single-season-input model to every season under the same number of training samples; (ii) the input, features, or logits, with \emph{multi-temporal fusion}, which combines the seasonal acquisitions inside the network and outputs a single fused map; (iii) the loss, with \emph{seasonal contrastive learning} (SeCo), which keeps a single-season-input network at inference but adds an auxiliary loss aligning features of the same location, or the same location and class, across seasons; and (iv) inference, with \emph{seasonal test-time augmentation} (TTA), which aggregates the predictions of any single-season-input model over all available seasons. Strategies (ii) and (iii) process all seasons of a tile jointly during training; (i) and (iii) yield a single-season-input model, in line with on-demand mapping, whereas (ii) and (iv) require several acquisitions at inference. All strategies are illustrated in \Cref{fig:strategies} and described in detail in the following subsections.

\subsection{Single-Season Training}
\label{sec:ss}
Single-season training measures the seasonal gap, i.e., how well a model trained on one season generalizes to the others. For each architecture, four separate models are trained, one per season (Winter, Spring, Summer, and Autumn), each using only the training images of that season. Since winter mosaics are the scarcest (\Cref{fig:season_occ}), the winter model is trained on slightly fewer images than the others. The validation set uses the same season as training and is used for hyperparameter tuning. Testing each model on every season, and not only on its own, gives a systematic assessment of cross-season generalization.

\subsection{Random Season Selection}
\label{sec:rss}
Random season selection, the data-level strategy (i), measures what is gained by seeing every season during training, without any season-specific mechanism. For each architecture, a single model is trained on the training images of all seasons. Each training sample is drawn by first sampling a tile $t$ and then a season $s$ uniformly at random from its available seasons $\mathcal{S}_t$, so that the model sees $\mathbf{X}_{t,s}$; the season is re-drawn every time the tile is sampled. The number of training samples per epoch is set to that of a single-season model, i.e., each tile is visited as often as in single-season training, but in a random season. The training budget is therefore the same as for single-season training, so that any improvement can be attributed to seasonal diversity rather than to the roughly four times larger number of images available when all seasons are pooled. Validation uses all seasons. No information about the season identity is provided to the model, and no relationship between the seasonal acquisitions of a tile is exploited: the model benefits from increased spectral diversity but treats seasonal variation as ordinary data augmentation rather than as structured information. This makes it a strong multi-season baseline for the strategies that follow.

\subsection{Multi-Temporal Fusion}
\label{sec:mt}
Multi-temporal models implement strategy (ii): they take all seasons of a tile as input and output a single fused map, supervised with the season-invariant label $\mathbf{Y}_t$.

\emph{Joint multi-season training.} Multi-temporal fusion and seasonal contrastive learning (\Cref{sec:seco}) process all available seasons of a tile in the same training step. One training sample is the same area of a tile observed in all its available seasons, $\{\mathbf{X}_{t,s}\}_{s \in \mathcal{S}_t}$, padded to $|\mathcal{S}| = 4$ along the season axis with a binary availability mask. Geometric augmentations (flips, shift, scale, and rotation) are drawn once per tile and applied identically to all its seasons (\emph{aligned augmentation}), so that pixel $(i,j)$ refers to the same ground location in every season. A pixel is considered valid in season $s$ if $s \in \mathcal{S}_t$ and the pixel has valid data in $\mathbf{X}_{t,s}$; we denote this mask by $m_{t,s}(i,j) \in \{0,1\}$.

\begin{figure}[t]
    \centering
    \includegraphics{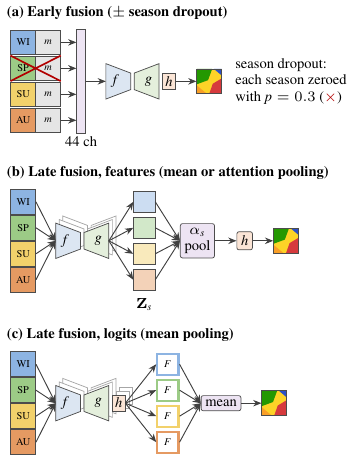}
    \caption{Multi-temporal fusion variants. (a) Early fusion: the seasons and their validity masks $m$ are concatenated into a 44-channel input; with season dropout, each available season is zeroed with probability $0.3$ during training. (b) Late fusion of decoder features $\mathbf{Z}_s$ by masked mean or attention pooling (weights $\alpha_s$), followed by a single head. (c) Late fusion of the per-season logits by masked mean pooling. Stacked blocks denote a network with weights shared across seasons.}
    \label{fig:mt}
\end{figure}

We evaluate five fusion variants, which differ in the stage at which seasonal information is combined (\Cref{fig:mt}).

\emph{Early fusion.} The seasonal acquisitions are placed in fixed slots (WI, SP, SU, AU) and concatenated along the channel axis together with the four validity masks, yielding a $4 \times 10 + 4 = 44$-channel input, where missing seasons and invalid pixels are zero-filled. 

\emph{Early fusion with season dropout.} As above, but during training, each available season is independently dropped (zeroed and flagged unavailable) with probability $p = 0.3$, always keeping at least one season per tile. This simulates missing acquisitions and prevents the model from relying on a specific season being present.

\emph{Late fusion.} A shared single-season-input network is applied to each season independently, and the per-season outputs are pooled over the valid seasons at each pixel. Given per-season representations $\mathbf{r}_s$, masked mean pooling is
\begin{equation}
    \bar{\mathbf{r}}(i,j) = \frac{\sum_{s} m_{t,s}(i,j)\, \mathbf{r}_s(i,j)}{\sum_{s} m_{t,s}(i,j)}.
    \label{eq:late_mean}
\end{equation}
Three variants are considered: \emph{logit mean pooling}, with $\mathbf{r}_s = F(\mathbf{X}_{t,s})$, which averages the per-season predictions of a shared network; \emph{feature mean pooling}, with $\mathbf{r}_s = \mathbf{Z}_s = g_\phi(f_\theta(\mathbf{X}_{t,s}))$, followed by a single segmentation head $h_\psi(\bar{\mathbf{Z}})$; and \emph{feature attention pooling}, where the decoder features are combined with per-pixel weights
\begin{equation}
    \alpha_s(i,j) = \frac{m_{t,s}(i,j)\, \exp\big(\mathbf{w}^\top \mathbf{Z}_s(i,j) + b_s\big)}{\sum_{s'} m_{t,s'}(i,j)\, \exp\big(\mathbf{w}^\top \mathbf{Z}_{s'}(i,j) + b_{s'}\big)},
    \label{eq:late_attn}
\end{equation}
computed by a $1\times1$ convolution $\mathbf{w}$ on the features plus a learned per-season bias $b_s$, and $\bar{\mathbf{Z}} = \sum_s \alpha_s \mathbf{Z}_s$.

At inference, multi-temporal models are evaluated both with all available seasons (fused prediction) and with a single season as input, the latter measuring robustness to missing seasons.

\emph{Native multi-temporal architectures.} As a reference for (ii), we also evaluate five architectures designed for image time series, U-TAE~\cite{garnot2021pastis}, TSViT~\cite{Tarasiou_2023_CVPR}, Galileo-Tiny~\cite{pmlr-v267-tseng25a}, and Prithvi-EO-2.0~\cite{11296896} with 100M and 300M parameters, with the same data, number of epochs, and evaluation protocols as the fusion variants. Their implementation details are given in the Appendix.

\subsection{Seasonal Contrastive Learning}
\label{sec:seco}
\begin{figure}[t]
    \centering
    \resizebox{\columnwidth}{!}{\includegraphics{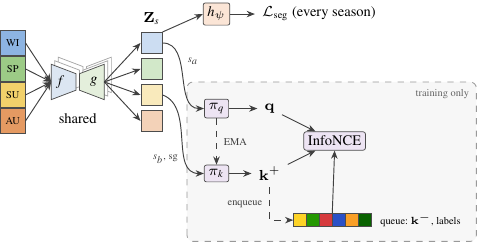}}
    \caption{Seasonal contrastive learning. All seasons of a crop location pass through the shared encoder and decoder. Decoder features feed the segmentation head and, at training time only, a query projector $\pi_q$ and a momentum key projector $\pi_k$ (sg: stop-gradient). The InfoNCE loss contrasts the query of pixel $p$ in season $s_a$ with its key in season $s_b$ and with negatives from a queue of past keys.}
    \label{fig:seco}
\end{figure}

For the loss-level strategy (iii), we adapt Seasonal Contrast (SeCo)~\cite{manas2021seco}, originally an image-level self-supervised pre-training scheme, into a dense auxiliary objective trained jointly with segmentation. Unlike the original, the resulting loss is supervised (with class pairing), uses no momentum encoder, and is not a pre-training stage; we therefore refer to it as a SeCo-style loss and, for brevity, denote the models trained with it as SeCo in the following. The goal is to make the decoder features season-invariant, so that a single-season-input model generalizes better across seasons while keeping inference unchanged. Training samples, aligned augmentation, and validity masks are those of multi-temporal fusion (\Cref{sec:mt}). All seasons of a tile are processed in a single forward pass through the shared encoder and decoder, producing decoder features $\mathbf{Z}_s \in \mathbb{R}^{D \times H/4 \times W/4}$ for every $s \in \mathcal{S}_t$, which feed both the segmentation head and, at training time only, a contrastive head (\Cref{fig:seco}).

Following MoCo~v2~\cite{he2020momentum,chen2020improved}, the contrastive head consists of a query projector $\pi_q$ and a key projector $\pi_k$, both two-layer MLPs ($D \to D \to 128$), followed by $\ell_2$ normalization. The query projector is trained by back-propagation, whereas the key projector is an exponential moving average of $\pi_q$ with momentum $0.999$ and is applied to detached features; the backbone is shared and is not duplicated. For every pair of valid seasons $(s_a, s_b)$ of a tile and a sampled pixel $p$, the anchor is $\mathbf{q} = \pi_q(\mathbf{Z}_{s_a}(p))$ and the positive key is $\mathbf{k}^+ = \pi_k(\mathbf{Z}_{s_b}(p))$, i.e., the feature of the \emph{same ground location} in another season. Negatives $\mathcal{N}$ are drawn from a first-in-first-out queue of past keys and their class labels. The per-anchor loss is the InfoNCE objective~\cite{oord2018representation}
\begin{equation}
    \ell(\mathbf{q}) = -\log \frac{\exp(\mathbf{q}^\top \mathbf{k}^+ / \tau)}{\exp(\mathbf{q}^\top \mathbf{k}^+ / \tau) + \sum_{\mathbf{k}^- \in \mathcal{N}} \exp(\mathbf{q}^\top \mathbf{k}^- / \tau)},
    \label{eq:infonce}
\end{equation}
with temperature $\tau = 0.07$, and $\mathcal{L}_{\text{SeCo}}$ is its average over anchors and over all $\binom{|\mathcal{S}_t|}{2}$ season pairs. Two pairing modes are compared:
\begin{itemize}
    \item \emph{Location pairing}, faithful to the original SeCo: positives are the same pixel in two seasons (both labeled), and all queue entries act as negatives. Labels are not used by the contrastive term.
    \item \emph{Class pairing}: positives are the same pixel in two seasons, labeled with class $c$ (the label is shared across seasons), and the negatives are restricted to queue entries whose label differs from $c$; the loss is computed for every class present in the tile and averaged. This removes false negatives of the same class and injects label information into the contrastive term.
\end{itemize}

The training objective is
\begin{equation}
    \mathcal{L} = \mathcal{L}_{\text{seg}} + \lambda(e)\, \mathcal{L}_{\text{SeCo}},
    \label{eq:seco_total}
\end{equation}
where $\mathcal{L}_{\text{seg}}$ is the segmentation loss summed over all valid seasons of the tile, and $\lambda(e)$ is linearly warmed up from $0$ to $\lambda = 0.2$ over the first two epochs, so that the contrastive term does not dominate while the segmentation features are still unstructured. The weight $\lambda$, the temperature $\tau$, and the pairing configuration, as well as the season-dropout probability of the multi-temporal models (\Cref{sec:mt}), were selected on the validation set. At test time, the contrastive head is discarded, and the model is evaluated as a standard single-season-input network, with or without seasonal TTA.

\subsection{Seasonal Test-Time Augmentation}
\label{sec:tta}
Unlike the training-time strategies above, seasonal TTA (strategy (iv)) is a lightweight, model-agnostic add-on applied purely at inference to any single-season-input model. The available seasonal acquisitions of each tile are passed independently through the model, and the resulting per-pixel logits are summed over the seasons in which the pixel is valid before the final argmax, yielding a single prediction per tile:
\begin{equation}
    \hat{\mathbf{Y}}_t(i,j) = \arg\max \sum_{s \in \mathcal{S}_t} m_{t,s}(i,j)\, F(\mathbf{X}_{t,s})(i,j).
    \label{eq:tta}
\end{equation}
Seasonal TTA does not remove the need for a season-robust model: it applies only when several acquisitions of a tile are available; otherwise, the single-image predictions it aggregates remain the operational output. Since the log-softmax differs from the logits only by a class-independent term, summing the logits selects the same class as multiplying the per-season probabilities, i.e., their geometric mean: a season in which the model is confident in one class can outweigh seasons with flatter predictions. Seasonal TTA is applied to the single-season, random season selection, and SeCo models. For multi-temporal models, the corresponding ``all seasons'' evaluation is the learned fusion of \Cref{sec:mt}, of which the logit mean pooling variant is the trained analog of \Cref{eq:tta}.

\subsection{Implementation Details and Evaluation Protocol}
\label{sec:impl}

\paragraph{Input and architectures.} All models are implemented with the Segmentation Models PyTorch library~\cite{iakubovskii2019smp} and initialized from ImageNet~\cite{deng2009imagenet} weights: ImageNet-1k for ResNet-50 and MiT-B5, and ImageNet-22k pre-training followed by ImageNet-1k fine-tuning for ConvNeXt-L. The 10 bands are ordered so that the first three channels are R, G, and B, and the pretrained three-channel stem is extended to $C_{\text{in}}$ channels by cyclically repeating its filters and rescaling them by $3/C_{\text{in}}$, so that the RGB channels inherit the original RGB filters. For single-season-input models $C_{\text{in}} = 10$; for early fusion $C_{\text{in}} = 44$, and the same cyclic rule is applied over the concatenated input. Input values are converted to surface reflectance by dividing the L2A digital numbers by $10^4$ and clipped to $[0, 1]$. In every decoder, group normalization~\cite{wu2018group} is applied with 32 groups, which is robust to the small and variable batch sizes of the multi-season settings; encoders keep their original normalization.

\paragraph{Training.} Models are trained on random $512\times512$ crops. For each crop, an image is drawn uniformly with replacement and the top-left corner is sampled uniformly within the bounding box of its labeled pixels. For single-season models, an epoch contains as many crops as there are $512\times512$ grid cells in the training images of that season (16 per $2048\times2048$ tile), i.e., from 10{,}736 crops for winter to 12{,}624 for summer. For random season selection, the image is chosen by drawing a tile and then one of its seasons, and an epoch contains one season's worth of crops per tile (12{,}672). For the multi-season strategies, a training sample is a single crop location read from all available seasons of the tile, i.e., a stack of up to four co-registered $512\times512$ crops, with 12{,}672 crop locations per epoch. Crops are augmented with random horizontal and vertical flips and a random shift-scale-rotation (rotation up to $180^\circ$), each with probability $0.5$. The segmentation loss is a class-weighted cross-entropy with inverse-frequency weights and the unlabeled pixels ignored. All models are optimized with AdamW~\cite{loshchilov2019decoupled} (learning rate $10^{-4}$, weight decay $10^{-4}$, constant schedule) for 20 epochs. Single-season and random season selection models use a batch of 8 single-season crops. Multi-temporal models use a batch of 2 crop locations, i.e., up to 8 crops per forward pass, the same memory footprint as the single-season-input baselines. SeCo models use a batch of 4 crop locations (up to 16 crops) with gradient accumulation over 4 steps (16 locations per update), gradient clipping at 1.0. With the same number of crop locations per epoch, multi-temporal models therefore perform four times as many optimizer updates as RSS models (6{,}336 against 1{,}584 per epoch), and SeCo models half as many (792).
The contrastive loss uses up to 16{,}224 pixels per season pair (nearly all of the $128\times128$ feature map) and a queue of 16{,}224 keys. Multi-temporal fusion variants are trained on all three backbones. Every configuration is trained with three random seeds, and the checkpoint of the last epoch is used for testing. Experiments were run on NVIDIA A100 GPUs and RTX 2080~Ti GPUs: the ConvNeXt-L and SegFormer MiT-B5 models were trained on an A100 (a full card or a 40\,GB MIG slice), the ResNet-50 single-season, RSS, and multi-temporal models on an RTX 2080~Ti (11\,GB), and all SeCo models on a full A100.

\paragraph{Evaluation.} Inference is performed on a nonoverlapping $512\times512$ grid covering each test tile, without augmentation, in 16-bit mixed precision for all models. Each model is tested under the following protocols: \textit{per season}, restricting the test set to the images of a single season (WI, SP, SU, AU); \textit{all seasons} (ALL), where every tile-season image of the test set is predicted independently, one season at a time; and ALL with seasonal TTA (\Cref{eq:tta}), or with learned fusion for multi-temporal models, which produces one map per tile. Since ALL accumulates over every tile-season image whereas ALL with TTA (or fusion) produces one map per tile, the two protocols weight tiles with fewer available seasons differently. We report macro-averaged F1 score and IoU over the 10 classes, as well as per-class F1 and IoU, accumulated over all pixels of the test set and excluding unlabeled pixels. 

\section{Results}
\label{sec:results}
\providecolor{gapcol}{RGB}{214,96,77}
\begin{table*}[!t]
\centering
\caption{Seasonal gap of single-season training. Test macro F1 (\%), mean over 3 seeds, for each training season (rows) and test season (columns); per-class scores averaged over in-domain and cross-season pairs are in the Appendix, and standard deviations and per-class scores of each pair are in the supplementary material. Underlined: in-domain (training season $=$ test season). Shading: drop with respect to the in-domain model of the same test season (darker = larger drop, saturated at 30 points). ALL: every test image predicted on its own; TTA: logit-sum seasonal TTA. The RSS row (one model trained on all seasons at the same budget) is shown for comparison.}
\label{tab:ss_gap}
\setlength{\tabcolsep}{3pt}
\begin{adjustbox}{max width=\textwidth}
\begin{tabular}{l|cccccc|cccccc|cccccc}
\toprule
& \multicolumn{6}{c|}{ResNet-50 (UPerNet)} & \multicolumn{6}{c|}{ConvNeXt-L (UPerNet)} & \multicolumn{6}{c}{SegFormer MiT-B5} \\
Train $\downarrow$ / Test $\rightarrow$ & WI & SP & SU & AU & ALL & TTA & WI & SP & SU & AU & ALL & TTA & WI & SP & SU & AU & ALL & TTA \\
\midrule
WI & \underline{62.0} & \cellcolor{gapcol!35}46.3 & \cellcolor{gapcol!46}40.2 & \cellcolor{gapcol!21}52.6 & 50.7 & 52.7 & \underline{64.2} & \cellcolor{gapcol!26}51.3 & \cellcolor{gapcol!34}48.1 & \cellcolor{gapcol!16}55.9 & 55.0 & 57.0 & \underline{64.6} & \cellcolor{gapcol!24}52.5 & \cellcolor{gapcol!31}50.0 & \cellcolor{gapcol!12}58.1 & 56.5 & 59.0 \\
SP & \cellcolor{gapcol!21}50.3 & \underline{65.1} & \cellcolor{gapcol!10}60.0 & \cellcolor{gapcol!8}59.6 & 58.6 & 64.5 & \cellcolor{gapcol!18}54.4 & \underline{65.7} & \cellcolor{gapcol!12}60.2 & \cellcolor{gapcol!7}61.1 & 60.6 & 64.3 & \cellcolor{gapcol!19}54.3 & \underline{65.8} & \cellcolor{gapcol!10}61.6 & \cellcolor{gapcol!6}61.7 & 61.1 & 64.9 \\
SU & \cellcolor{gapcol!55}31.3 & \cellcolor{gapcol!32}47.8 & \underline{65.2} & \cellcolor{gapcol!20}52.8 & 49.5 & 55.6 & \cellcolor{gapcol!48}37.9 & \cellcolor{gapcol!22}53.5 & \underline{66.7} & \cellcolor{gapcol!8}60.5 & 54.9 & 61.9 & \cellcolor{gapcol!44}40.6 & \cellcolor{gapcol!19}55.2 & \underline{66.8} & \cellcolor{gapcol!6}61.5 & 56.1 & 63.2 \\
AU & \cellcolor{gapcol!31}45.4 & \cellcolor{gapcol!24}51.9 & \cellcolor{gapcol!14}57.4 & \underline{63.9} & 54.7 & 61.9 & \cellcolor{gapcol!22}52.2 & \cellcolor{gapcol!15}57.4 & \cellcolor{gapcol!10}61.1 & \underline{64.9} & 59.3 & 64.1 & \cellcolor{gapcol!22}52.5 & \cellcolor{gapcol!15}57.9 & \cellcolor{gapcol!10}61.3 & \underline{64.7} & 59.4 & 64.3 \\
\midrule
RSS & \cellcolor{gapcol!6}58.9 & \cellcolor{gapcol!6}62.1 & \cellcolor{gapcol!2}63.9 & \cellcolor{gapcol!2}62.6 & 62.0 & 64.6 & \cellcolor{gapcol!1}63.6 & 65.5 & 66.4 & 65.6 & 65.4 & 67.3 & \cellcolor{gapcol!1}64.0 & 65.7 & 66.8 & 66.5 & 65.8 & 67.5 \\
\bottomrule
\end{tabular}
\end{adjustbox}
\end{table*}

This section first reports the seasonal gap of single-season training and then the four strategies of \Cref{sec:methodology}: (i) random season selection, (ii) multi-temporal fusion, (iii) seasonal contrastive learning, and (iv) seasonal test-time augmentation. Results are reported as the mean and standard deviation over the three seeds (17, 42, 127). Per-class F1 and IoU of the configurations discussed in this section are reported in the Appendix, and those of every experiment, for all backbones and test protocols, in the supplementary material. The main findings are summarized in \Cref{sec:conclusion}.

\subsection{The Seasonal Gap}
\label{sec:res_gap}

\Cref{tab:ss_gap} reports every training/test season pair of single-season training. In-domain (i.e., in-season) performance is similar across seasons, between 62.0 and 66.8 depending on the season and backbone, so no season is intrinsically much harder to map when training and test seasons coincide. Performance drops sharply when they differ: averaged over the twelve cross-season pairs, the change compared with the in-domain models is $-14.5$ points for ResNet-50, $-10.9$ for ConvNeXt-L, and $-9.9$ for SegFormer MiT-B5.

The gap is strongly asymmetric across seasons. Winter is the hardest target: models trained on another season reach, on average, 42.3 (ResNet-50), 48.2 (ConvNeXt-L), and 49.1 (SegFormer MiT-B5) on winter images, from $-15.5$ to $-19.7$ points with respect to the winter models, whereas autumn is the easiest target (from $-4.3$ to $-8.9$ points with respect to the autumn models). Summer is the least transferable source, and spring is the most transferable. The spring model also obtains the best ALL score on every backbone (58.6, 60.6, and 61.1) and is therefore used as the single-season reference in \Cref{tab:comparison,tab:comparison_backbones}; this choice is based on the test scores and only selects which single-season row appears in those tables since all four single-season models are reported in \Cref{tab:ss_gap}. The worst pair is always summer to winter (31.3, 37.9, and 40.6), i.e., the two seasons that are farthest apart phenologically, and the reverse direction is also among the weakest (40.2, 48.1, and 50.0).

The per-class results show that the gap is concentrated on vegetated and seasonally variable classes. For ConvNeXt-L trained on spring, the F1 drop from spring to winter is largest for shrubs ($-22.6$), bare surfaces ($-15.8$), broadleaves ($-14.9$), and grassland ($-12.3$), while urban areas and roads change by only $-4.5$ and $-4.6$ points. The most extreme case is broadleaves for the summer model, whose F1 falls from 81.1 in summer to 9.7 in winter, consistent with leafless deciduous canopies (and snow cover, where present) no longer resembling the foliated forests seen in training. Even the evergreen coniferous class loses 12.4 points on average over backbones and cross-season pairs (\Cref{tab:app_ss_f1}), which suggests that snow and illumination, and not only phenology, contribute to the winter gap.

Larger encoders (ConvNeXt-L and SegFormer MiT-B5) reduce the gap but do not remove it: the average in-domain F1 varies by only 1.4 points across backbones (64.1 to 65.5), whereas the average cross-season F1 rises from 49.6 (ResNet-50) to 54.5 (ConvNeXt-L) and 55.6 (SegFormer MiT-B5). Capacity thus mostly improves transfer to unseen seasons rather than in-domain accuracy.

\providecommand{\pmstd}[1]{{\scriptsize$\pm$#1}}
\begin{table*}[!t]
\centering
\caption{Comparison of training strategies for each backbone. Test macro F1 (\%), mean$\pm$std over 3 seeds (17, 42, 127). Single-season-input columns: each seasonal image is predicted on its own. Multi-season column: every available season of a tile is used, through logit-sum TTA for single-season-input models or through the learned fusion for multi-temporal models. Img./ep.: training images seen per epoch. Best single-model result per column in bold, within each backbone. Season experts (reference, not bolded): the four single-season models used together, each test image predicted by the model trained on its season (WI--AU: in-domain scores; ALL: every image routed to its season's model; TTA/fusion not reported, as it would be a four-model ensemble).}
\label{tab:comparison}
\setlength{\tabcolsep}{4pt}
\renewcommand{\arraystretch}{0.95}
\begin{tabular}{llr|ccccc|c}
\toprule
& & & \multicolumn{5}{c|}{Single-season-input test} & Multi-season \\
Family & Method & Img./ep. & WI & SP & SU & AU & ALL & TTA / fusion \\
\midrule
\multicolumn{9}{l}{\textbf{ResNet-50 (UPerNet)}} \\
\midrule
Single-season & Trained on SP & 12.6k & 50.3\pmstd{1.2} & \textbf{65.1}\pmstd{1.4} & 60.0\pmstd{1.5} & 59.6\pmstd{1.3} & 58.6\pmstd{1.1} & 64.5\pmstd{1.4} \\
\addlinespace[3pt]
Random-season & RSS & 12.7k & 58.9\pmstd{1.0} & 62.1\pmstd{0.8} & 63.9\pmstd{0.6} & 62.6\pmstd{0.9} & 62.0\pmstd{0.2} & 64.6\pmstd{0.6} \\
\addlinespace[3pt]
\multirow{5}{*}{Multi-temporal}
 & Early fusion & 48.4k & 9.8\pmstd{0.8} & 23.3\pmstd{7.7} & 30.6\pmstd{12.0} & 29.8\pmstd{2.8} & 26.6\pmstd{1.0} & 62.4\pmstd{1.6} \\
 & Early fusion + season dropout & 48.4k & 29.5\pmstd{7.3} & 48.3\pmstd{2.7} & 52.9\pmstd{1.7} & 44.0\pmstd{5.9} & 44.9\pmstd{2.7} & 61.4\pmstd{2.1} \\
 & Late, logits mean & 48.4k & 50.4\pmstd{0.4} & 53.9\pmstd{1.7} & 59.3\pmstd{0.4} & 59.8\pmstd{1.9} & 55.9\pmstd{0.6} & 64.7\pmstd{1.9} \\
 & Late, feature mean & 48.4k & 49.7\pmstd{0.4} & 54.9\pmstd{0.6} & 60.9\pmstd{0.4} & 60.8\pmstd{0.4} & 56.6\pmstd{0.3} & 65.2\pmstd{0.9} \\
 & Late, feature attention & 48.4k & 44.8\pmstd{1.6} & 53.2\pmstd{2.1} & 61.7\pmstd{0.5} & 60.5\pmstd{0.1} & 54.8\pmstd{1.0} & 64.9\pmstd{1.1} \\
\addlinespace[3pt]
\multirow{2}{*}{SeCo}
 & Location pairing & 48.4k & \textbf{60.9}\pmstd{0.8} & 64.5\pmstd{0.6} & \textbf{65.7}\pmstd{0.6} & \textbf{64.5}\pmstd{0.6} & \textbf{64.0}\pmstd{0.6} & \textbf{65.6}\pmstd{0.5} \\
 & Class pairing & 48.4k & 59.7\pmstd{0.9} & 64.0\pmstd{0.3} & 64.6\pmstd{0.4} & 63.7\pmstd{0.4} & 63.1\pmstd{0.4} & 64.8\pmstd{0.8} \\
\cmidrule(l){1-9}
Reference & Season experts (4 models) & 48.4k & 62.0\pmstd{1.2} & 65.1\pmstd{1.4} & 65.2\pmstd{2.2} & 63.9\pmstd{1.3} & 64.2\pmstd{0.6} & -- \\
\midrule
\multicolumn{9}{l}{\textbf{ConvNeXt-L (UPerNet)}} \\
\midrule
Single-season & Trained on SP & 12.6k & 54.4\pmstd{1.9} & 65.7\pmstd{0.5} & 60.2\pmstd{0.3} & 61.1\pmstd{0.7} & 60.6\pmstd{0.7} & 64.3\pmstd{0.8} \\
\addlinespace[3pt]
Random-season & RSS & 12.7k & 63.6\pmstd{0.3} & 65.5\pmstd{0.1} & 66.4\pmstd{0.1} & 65.6\pmstd{0.1} & 65.4\pmstd{0.1} & 67.3\pmstd{0.4} \\
\addlinespace[3pt]
\multirow{5}{*}{Multi-temporal}
 & Early fusion & 48.4k & 44.9\pmstd{3.3} & 49.4\pmstd{1.7} & 60.0\pmstd{0.3} & 58.6\pmstd{0.9} & 53.8\pmstd{0.7} & 66.6\pmstd{0.2} \\
 & Early fusion + season dropout & 48.4k & 61.9\pmstd{0.6} & 64.7\pmstd{0.6} & 66.2\pmstd{0.3} & 65.2\pmstd{0.5} & 64.6\pmstd{0.2} & \textbf{67.5}\pmstd{0.2} \\
 & Late, logits mean & 48.4k & 55.2\pmstd{0.7} & 60.9\pmstd{0.2} & 63.3\pmstd{0.4} & 62.5\pmstd{0.2} & 60.7\pmstd{0.2} & 66.6\pmstd{0.3} \\
 & Late, feature mean & 48.4k & 55.0\pmstd{0.3} & 61.4\pmstd{0.6} & 63.5\pmstd{0.7} & 63.1\pmstd{0.8} & 60.9\pmstd{0.6} & 66.9\pmstd{0.4} \\
 & Late, feature attention & 48.4k & 53.3\pmstd{0.7} & 60.7\pmstd{1.3} & 64.3\pmstd{0.2} & 63.7\pmstd{0.2} & 60.4\pmstd{0.5} & 67.3\pmstd{0.5} \\
\addlinespace[3pt]
\multirow{2}{*}{SeCo}
 & Location pairing & 48.4k & \textbf{64.7}\pmstd{0.9} & \textbf{66.2}\pmstd{0.5} & \textbf{67.0}\pmstd{0.3} & \textbf{66.3}\pmstd{0.3} & \textbf{66.1}\pmstd{0.4} & \textbf{67.5}\pmstd{0.4} \\
 & Class pairing & 48.4k & 64.5\pmstd{0.3} & 66.0\pmstd{0.5} & 66.8\pmstd{0.4} & 65.9\pmstd{0.2} & 65.9\pmstd{0.2} & 67.3\pmstd{0.3} \\
\cmidrule(l){1-9}
Reference & Season experts (4 models) & 48.4k & 64.2\pmstd{0.7} & 65.7\pmstd{0.5} & 66.7\pmstd{0.6} & 64.9\pmstd{0.5} & 65.5\pmstd{0.3} & -- \\
\midrule
\multicolumn{9}{l}{\textbf{SegFormer MiT-B5}} \\
\midrule
Single-season & Trained on SP & 12.6k & 54.3\pmstd{1.2} & \textbf{65.8}\pmstd{0.6} & 61.6\pmstd{0.5} & 61.7\pmstd{0.3} & 61.1\pmstd{0.4} & 64.9\pmstd{0.6} \\
\addlinespace[3pt]
Random-season & RSS & 12.7k & 64.0\pmstd{1.0} & 65.7\pmstd{0.8} & \textbf{66.8}\pmstd{0.3} & \textbf{66.5}\pmstd{0.5} & \textbf{65.8}\pmstd{0.6} & 67.5\pmstd{0.6} \\
\addlinespace[3pt]
\multirow{5}{*}{Multi-temporal}
 & Early fusion & 48.4k & 40.4\pmstd{3.1} & 44.6\pmstd{5.0} & 59.4\pmstd{0.6} & 56.3\pmstd{1.5} & 51.3\pmstd{1.8} & 67.1\pmstd{0.3} \\
 & Early fusion + season dropout & 48.4k & 58.2\pmstd{1.4} & 63.3\pmstd{0.4} & 64.9\pmstd{0.2} & 64.9\pmstd{0.4} & 63.1\pmstd{0.4} & 67.3\pmstd{0.5} \\
 & Late, logits mean & 48.4k & 55.4\pmstd{0.3} & 62.1\pmstd{0.2} & 64.7\pmstd{0.8} & 64.6\pmstd{0.2} & 61.7\pmstd{0.2} & 68.0\pmstd{0.4} \\
 & Late, feature mean & 48.4k & 55.7\pmstd{0.3} & 62.0\pmstd{0.9} & 64.7\pmstd{0.3} & 64.3\pmstd{0.2} & 61.6\pmstd{0.1} & \textbf{68.1}\pmstd{0.0} \\
 & Late, feature attention & 48.4k & 54.0\pmstd{0.1} & 61.9\pmstd{0.5} & 65.2\pmstd{0.4} & 64.2\pmstd{0.3} & 60.9\pmstd{0.1} & 68.0\pmstd{0.4} \\
\addlinespace[3pt]
\multirow{2}{*}{SeCo}
 & Location pairing & 48.4k & \textbf{64.2}\pmstd{0.4} & \textbf{65.8}\pmstd{0.1} & \textbf{66.8}\pmstd{0.1} & 66.1\pmstd{0.2} & \textbf{65.8}\pmstd{0.2} & 67.2\pmstd{0.2} \\
 & Class pairing & 48.4k & 63.9\pmstd{0.4} & 65.5\pmstd{0.3} & 66.5\pmstd{0.5} & 65.9\pmstd{0.7} & 65.5\pmstd{0.5} & 66.9\pmstd{0.6} \\
\cmidrule(l){1-9}
Reference & Season experts (4 models) & 48.4k & 64.6\pmstd{0.2} & 65.8\pmstd{0.6} & 66.8\pmstd{0.4} & 64.7\pmstd{0.2} & 65.6\pmstd{0.3} & -- \\
\bottomrule
\end{tabular}\\[2pt]
\end{table*}

\providecommand{\pmstd}[1]{{\scriptsize$\pm$#1}}
\begin{table*}[t]
\centering
\caption{Comparison of training strategies across backbones. Test macro F1 (\%), mean$\pm$std over 3 seeds (17, 42, 127). WI: hardest single season. ALL: every test image predicted on its own. TTA/fus.: logit-sum TTA over all seasons of a tile (learned fusion for the multi-temporal models). Best per column in bold.}
\label{tab:comparison_backbones}
\setlength{\tabcolsep}{4pt}
\begin{tabular}{l|ccc|ccc|ccc}
\toprule
& \multicolumn{3}{c|}{ResNet-50 (UPerNet)} & \multicolumn{3}{c|}{ConvNeXt-L (UPerNet)} & \multicolumn{3}{c}{SegFormer MiT-B5} \\
Method & WI & ALL & TTA/fus. & WI & ALL & TTA/fus. & WI & ALL & TTA/fus. \\
\midrule
Single-season (SP) & 50.3\pmstd{1.2} & 58.6\pmstd{1.1} & 64.5\pmstd{1.4} & 54.4\pmstd{1.9} & 60.6\pmstd{0.7} & 64.3\pmstd{0.8} & 54.3\pmstd{1.2} & 61.1\pmstd{0.4} & 64.9\pmstd{0.6} \\
RSS & 58.9\pmstd{1.0} & 62.0\pmstd{0.2} & 64.6\pmstd{0.6} & 63.6\pmstd{0.3} & 65.4\pmstd{0.1} & 67.3\pmstd{0.4} & 64.0\pmstd{1.0} & \textbf{65.8}\pmstd{0.6} & 67.5\pmstd{0.6} \\
MT, best variant$^{\S}$ & 49.7\pmstd{0.4} & 56.6\pmstd{0.3} & 65.2\pmstd{0.9} & 61.9\pmstd{0.6} & 64.6\pmstd{0.2} & \textbf{67.5}\pmstd{0.2} & 55.7\pmstd{0.3} & 61.6\pmstd{0.1} & \textbf{68.1}\pmstd{0.0} \\
SeCo, location & \textbf{60.9}\pmstd{0.8} & \textbf{64.0}\pmstd{0.6} & \textbf{65.6}\pmstd{0.5} & \textbf{64.7}\pmstd{0.9} & \textbf{66.1}\pmstd{0.4} & \textbf{67.5}\pmstd{0.4} & \textbf{64.2}\pmstd{0.4} & \textbf{65.8}\pmstd{0.2} & 67.2\pmstd{0.2} \\
SeCo, class & 59.7\pmstd{0.9} & 63.1\pmstd{0.4} & 64.8\pmstd{0.8} & 64.5\pmstd{0.3} & 65.9\pmstd{0.2} & 67.3\pmstd{0.3} & 63.9\pmstd{0.4} & 65.5\pmstd{0.5} & 66.9\pmstd{0.6} \\
\bottomrule
\end{tabular}\\[2pt]
{\footnotesize $^{\S}$Best multi-temporal variant per backbone, selected by its TTA/fus. score: ResNet-50: late fusion, feature mean pooling; ConvNeXt-L: early fusion + season dropout; SegFormer MiT-B5: late fusion, feature mean pooling. All variants are reported in \cref{tab:comparison}.}
\end{table*}

\subsection{Random Season Selection}
\label{sec:res_rss}

RSS removes most of the seasonal gap without any season-specific mechanism. Compared with the best single-season model (spring), RSS improves the ALL score by $+3.4$ (ResNet-50), $+4.8$ (ConvNeXt-L), and $+4.8$ (SegFormer MiT-B5) points, and the winter score by $+8.6$, $+9.2$, and $+9.7$ points. For the two larger backbones, a single RSS model is within 0.6 points of the in-domain single-season model on winter, spring, and summer, and better on autumn ($+0.7$ and $+1.8$). For ResNet-50, RSS remains below the in-domain models, from $-1.3$ to $-3.1$ points. Since RSS uses one season's crops per tile and epoch, the same budget as single-season training (12{,}672 crops against 10{,}736--12{,}624), these gains come from seasonal diversity rather than from more training data.

\subsection{Multi-Temporal Fusion}
\label{sec:res_mt}
The five fusion variants are evaluated both with all seasons and with a single season as input (\Cref{tab:comparison}).

\emph{Where to fuse.} With all seasons available, the fusion variants reach similar scores on each backbone: 66.6--67.5 for ConvNeXt-L, 67.1--68.1 for SegFormer MiT-B5, and 61.4--65.2 for ResNet-50. Late fusion of decoder features obtains the highest mean for SegFormer MiT-B5 (68.1) and ResNet-50 (65.2), and early fusion with season dropout for ConvNeXt-L (67.5), although the top variants of each backbone are within the seed variability. Compared with RSS with seasonal TTA, which uses the same seasonal information at inference without any trained fusion, the best variant improves by $+0.2$ (ConvNeXt-L), $+0.6$ (SegFormer MiT-B5), and $+0.5$ (ResNet-50) points; in IoU, these differences are at most 0.5 points and change sign for ConvNeXt-L. Logit mean pooling, the trained counterpart of seasonal TTA, differs from RSS with TTA by $-0.7$ points for ConvNeXt-L and by $+0.1$ and $+0.5$ points for ResNet-50 and SegFormer MiT-B5, so learning the aggregation brings no consistent benefit over a training-free sum of logits.

\emph{Robustness to missing seasons.} When a single season is given as input, plain early fusion collapses, since it was always trained with all available seasons: its ALL score drops to 53.8 (ConvNeXt-L), 51.3 (SegFormer MiT-B5), and 26.6 (ResNet-50), with winter the most affected. Season dropout largely fixes this for ConvNeXt-L (64.6 on ALL and 61.9 on winter, against 65.4 and 63.6 for RSS) and partly for SegFormer MiT-B5 (63.1 and 58.2), but not for ResNet-50 (44.9 and 29.5). Late fusion variants degrade more gracefully, because the per-season branch is a single-season-input network, but they remain below RSS on ALL, from $-4.2$ to $-7.2$ points. Multi-temporal fusion is therefore advantageous only when all seasons are reliably available at inference, and even then by less than one point over RSS with TTA.

\subsubsection{Native Multi-Temporal Architectures}
\label{sec:res_native}
The five native multi-temporal architectures (\Cref{sec:mt}) serve as a reference for multi-temporal fusion. With all four seasons as input, they reach 62.1 (U-TAE), 63.0 (TSViT), 64.3 and 64.6 (Prithvi-EO-2.0, 100M and 300M), and 66.4 F1 (Galileo-Tiny). With a single image as input, RSS reaches 62.0 (ResNet-50), 65.4 (ConvNeXt-L), and 65.8 (SegFormer MiT-B5) on ALL, and 58.9, 63.6, and 64.0 on winter; SeCo with location pairing (\Cref{sec:res_seco}) reaches 64.0, 66.1, and 65.8 on ALL, and 60.9, 64.7, and 64.2 on winter. Given a single image, the native architectures reach 42.3 (TSViT) to 53.8 (Galileo-Tiny) on ALL. For the two larger backbones, a single-season-input model trained on all seasons thus achieves, from one image of any season, the accuracy that native multi-temporal architectures reach only with the complete seasonal series, while the latter lose 12.6 to 20.7 points when given a single image. The two families, however, also differ in architecture and pre-training. Per-class results are reported in the Appendix (\Cref{tab:app_native_f1,tab:app_native_iou}), together with their implementation details.

\subsection{Seasonal Contrastive Learning}
\label{sec:res_seco}
Since SeCo keeps a single-season-input network at inference, it is directly comparable with RSS on every protocol (\Cref{tab:comparison}). Its benefit decreases with backbone capacity. For ResNet-50, location pairing improves on RSS by $+1.8$ to $+2.5$ points on every season and by $+2.0$ on ALL, and is the best ResNet-50 model in every column of \Cref{tab:comparison_backbones}. For ConvNeXt-L, the improvement is $+0.6$ to $+1.1$ points per season and $+0.8$ on ALL. The largest gain is in winter (64.7 vs.\ 63.6), with SeCo even exceeding the winter-only model (64.2). For SegFormer MiT-B5, SeCo and RSS are within 0.4 points on every target. With seasonal TTA, the advantage over RSS shrinks to $+1.0$, $+0.2$, and $-0.3$ points for ResNet-50, ConvNeXt-L, and SegFormer MiT-B5, respectively.

Location pairing matches or outperforms class pairing on every backbone and target, so injecting labels into the contrastive term, and removing same-class negatives, is not needed: aligning the features of the same location across seasons suffices. Part of the SeCo improvement may also stem from its training setup rather than from the contrastive objective itself: each training sample contains all seasons of a crop location, so SeCo processes about four times as many images per epoch as RSS (\Cref{tab:comparison}), with a different batch composition, half as many optimizer updates, and a segmentation loss summed over all seasons (\Cref{sec:impl}).

\subsection{Seasonal Test-Time Augmentation}
\label{sec:res_tta}

Seasonal TTA (\Cref{eq:tta}) improves every single-season-input model on every backbone (TTA columns of \Cref{tab:ss_gap,tab:comparison}). As expected from \Cref{sec:tta}, the gain is largest when single-season performance is uneven: from $+3.7$ to $+7.2$ points for models trained on spring, summer, or autumn. The winter models gain only $+2.0$ to $+2.5$ points, as they are weak on all other seasons and few of their per-season predictions are reliable. Season-robust models gain less but consistently: $+1.7$ to $+2.6$ points for RSS and $+1.4$ to $+1.7$ for SeCo.

TTA alone does not make single-season training competitive: the spring model with TTA (64.3 for ConvNeXt-L) remains below RSS without TTA (65.4), except for ResNet-50, where it reaches the score of RSS with TTA (64.5 against 64.6). Conversely, TTA levels the strategies that already see all seasons in training: with all seasons available at inference, RSS, SeCo with location pairing, and the best multi-temporal variant are within 0.2 points for ConvNeXt-L, 0.9 for SegFormer MiT-B5, and 1.0 for ResNet-50. Seasonal TTA requires no training and no change to the model, at the cost of one forward pass per available season, which makes it the simplest way to exploit seasonal acquisitions at inference.

\subsection{Per-Class Analysis}
\label{sec:res_class}

The classes that drive the seasonal gap are those that benefit most from seasonal diversity in training. For ConvNeXt-L on winter images, RSS improves on the spring model by $+19.3$ points for shrubs (58.7 against 39.4), $+13.5$ for broadleaves (77.2 against 63.7), $+13.2$ for bare surfaces (38.0 against 24.8), and $+7.6$ for grassland (61.5 against 53.9), while urban areas, roads, and water change by less than six points. With all seasons available, RSS, SeCo, and the best multi-temporal model of ConvNeXt-L differ by about one point or less on most classes, with two exceptions: the best multi-temporal model is better on bare surfaces ($+4.2$; 46.0 against 41.8 for RSS with TTA) but worse on urban areas ($-2.4$; 78.1 against 80.6).

Three classes remain hard regardless of strategy and backbone: roads (25.0--32.3 F1 with RSS on ALL), wetlands (31.5--38.7), and bare surfaces (36.7--40.0). Roads are thin structures close to the 10\,m resolution limit, while wetlands and bare surfaces are among the rarest and most heterogeneous classes (they receive the largest loss weights); these difficulties are not resolved by seasonal information.

\subsection{Generalization Across Backbones}
\label{sec:res_backbones}

\Cref{tab:comparison,tab:comparison_backbones} show that the main conclusions hold for all three backbones. The seasonal gap shrinks with capacity but is substantial on every backbone, and RSS improves on the best single-season model by $+3.4$ to $+4.8$ points on ALL and $+8.6$ to $+9.7$ on winter. The ranking among the strategies that use all seasons in training depends on the backbone: SeCo with location pairing is the best single-season-input model for ResNet-50 and ConvNeXt-L and is tied with RSS for SegFormer MiT-B5; with all seasons at inference, the highest means are obtained by SeCo for ResNet-50 (65.6), by SeCo and early fusion with season dropout for ConvNeXt-L (67.5), and by late feature fusion for SegFormer MiT-B5 (68.1). In every case, RSS with TTA is within 1.0 point of the best result.

These small margins come at a substantial cost. Multi-temporal fusion and SeCo process all seasons of each crop location at every step, about four times as many images per epoch as RSS; they require co-registered seasonal stacks and aligned augmentation, and multi-temporal models additionally need all seasons at inference to reach their best score. RSS uses a standard single-season-input pipeline and can be combined with TTA whenever several seasons are available.

\subsection{Qualitative Results}
\label{sec:res_qual}

\begin{figure*}[t]
    \centering
    \includegraphics[width=\textwidth]{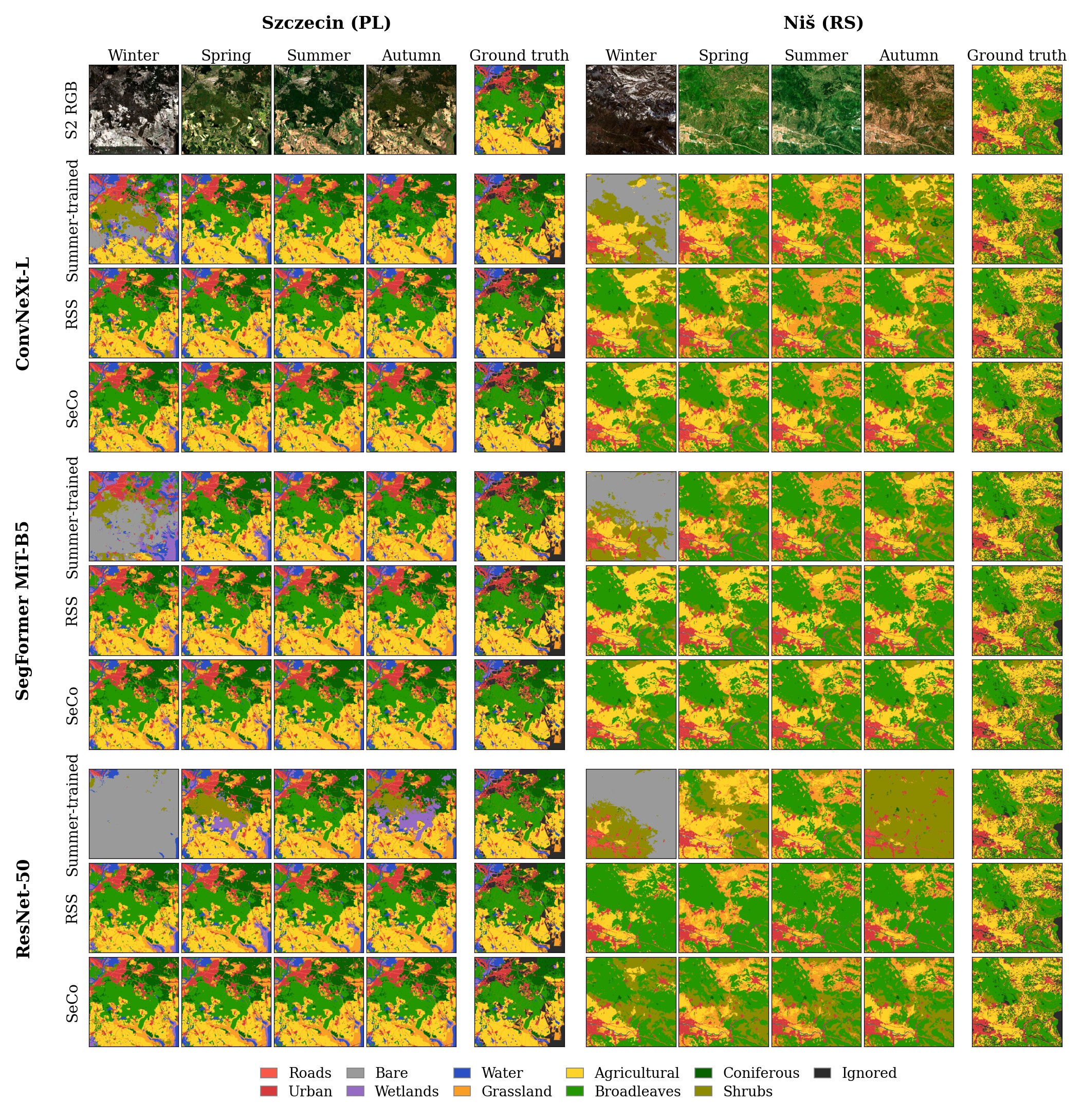}
    \caption{Qualitative results of the three backbones on two test tiles, Szczecin (PL, left) and Niš (RS, right). The tiles are chosen among the test tiles with at least 85\% labeled area and clean imagery in all seasons. Each column is a test season, predicted on its own; for each backbone (seed 42), the rows show the model trained on summer only, random season selection (RSS), and SeCo with location pairing. The first row shows the Sentinel-2 input; the last column of each tile repeats the season-invariant ground truth in every row (dark areas are unlabeled).}
    \label{fig:qual_all}
\end{figure*}

\Cref{fig:qual_all} illustrates the main findings for the three backbones on two test tiles from different climates: Szczecin, a lowland mosaic of forest, cropland, and urban areas, and Niš, a hilly area dominated by broadleaf forest and agriculture. Unless stated otherwise, the values below are pixel accuracies over the labeled pixels of each tile. Considering ConvNeXt-L, the summer-trained model is reliable in the seasons that resemble its training data but fails in winter. In Szczecin, where the winter image is largely snow-covered, it labels the forest and cropland in the center of the tile as shrubs, bare surfaces, and wetlands, classes that are almost absent from the ground truth; it predicts broadleaves on only 7\% of the tile against 27\% in the reference, and its accuracy drops from 82.2 in summer to 36.2 in winter ($-46.0$). In Niš, the collapse is even more complete: in winter, the broadleaf forest, 38\% of the tile, disappears from the prediction and 44\% of the tile is labeled as bare surfaces, with accuracy falling from 65.0 to 23.6 ($-41.4$). This is the per-class collapse of broadleaves measured in \Cref{sec:res_gap}, seen on the map: leafless deciduous canopies in winter no longer resemble the forests seen in summer training.

RSS and SeCo, in contrast, produce nearly the same map in every season. The fraction of labeled pixels that receive the same class in all four seasons is 80.5\% for RSS and 82.2\% for SeCo in Szczecin, against 32.2\% for the summer-trained model, and 54.0\% and 65.5\% against 17.7\% in Niš. In Szczecin, RSS loses only 3.4 points of accuracy from summer to winter (82.4 to 79.0). The two models also agree with each other on most pixels (91.0\% in Szczecin and 80.1\% in Niš), with small and scattered differences, consistent with their difference of less than one F1 point. The remaining errors are not seasonal: Niš is harder for every model and in every season (accuracies of 59--72\% for RSS and SeCo), likely because its fine-grained mosaic of small fields, shrubs, and forest patches is only partially resolved at 10\,m.

The other two backbones show the same pattern (middle and bottom rows of \Cref{fig:qual_all}). On these tiles, the summer-trained SegFormer MiT-B5 fails in winter even more than ConvNeXt-L, although its average seasonal gap is the smallest of the three backbones (\Cref{tab:ss_gap}): it labels 40\% of Szczecin and 56\% of Niš as bare surfaces, and its accuracy falls from 82.7 in summer to 12.9 in winter in Szczecin ($-69.8$) and from 59.7 to 17.7 in Niš ($-42.0$). RSS and SeCo are again stable across seasons, with 80.9\% and 82.9\% of the labeled pixels receiving the same class in all four seasons in Szczecin (11.7\% for the summer-trained model) and 70.7\% and 73.8\% in Niš (11.6\%), and the two maps are identical on 92.4\% and 87.0\% of the pixels, respectively.

The summer-trained ResNet-50 collapses further: it labels 95\% of the snow-covered Szczecin tile as bare surfaces and also fails outside winter, predicting almost no broadleaves in spring and autumn in Szczecin and labeling 89\% of Niš as shrubs in autumn. For ResNet-50, RSS and SeCo also differ more: in Niš, RSS overpredicts broadleaves (54--68\% of the tile against 38\% in the reference), whereas SeCo is closer to the reference and improves the per-tile macro F1 by $+7.6$ to $+10.7$ points depending on the season, in line with the larger benefit of SeCo for the smallest backbone (\Cref{sec:res_seco}).

\section{Conclusion and Future Work}
\label{sec:conclusion}

This paper introduced \dataset{}, a pan-European Sentinel-2 land cover dataset that pairs up to four cloudless seasonal mosaics over the same areas with dense 10-class labels and city-disjoint splits, and used it to study seasonal generalization in semantic segmentation under controlled conditions. With three backbones (UPerNet with ResNet-50 and ConvNeXt-L, and SegFormer MiT-B5) and three seeds per configuration, we compared strategies that exploit seasonal information at the data level (random season selection), at the input, feature, or logit level (five multi-temporal fusion variants, compared with five native multi-temporal architectures), at the loss level (a dense adaptation of seasonal contrastive learning with location and class pairing), and at inference (seasonal test-time augmentation).

The experiments lead to four conclusions. First, the seasonal gap is large: models trained on a single season lose 9.9--14.5 F1 points on average across the other seasons, with winter the hardest target and summer-to-winter transfer the worst case ($-24.0$ to $-30.7$ points with respect to a model trained in winter), driven by seasonally variable classes such as broadleaves, shrubs, and grassland. Larger encoders reduce the gap but do not close it. Second, simply sampling a random season for each training crop, at the same training budget as single-season training, improves the score on all seasons by 3.4--4.8 points and on winter by 8.6--9.7 points; for the two larger backbones, it recovers the in-domain performance of every season to within 0.6 points and matches four season-specific models used together. Third, mechanisms that model seasons explicitly during training bring limited additional benefit: SeCo improves on random season selection by about two points for ResNet-50, by about one point for ConvNeXt-L, and not at all for SegFormer MiT-B5, with location pairing at least as good as class pairing; multi-temporal fusion reaches its best scores when all seasons are available, but exceeds random season selection with TTA by less than one point, and degrades markedly when seasons are missing, a weakness that season dropout mitigates only for the larger backbones. Both SeCo and multi-temporal fusion process about four times as many images per epoch as random season selection, with different numbers of optimizer updates. Fourth, seasonal test-time augmentation improves every single-season-input model at no training cost, and random season selection with TTA is within one point of the best result on every backbone.

Overall, these results indicate that seasonal diversity in the training data, rather than explicit season modeling, is the main driver of seasonal robustness. For practitioners, we recommend training a standard single-season-input model with random season selection and, when several seasonal acquisitions are available at inference, combining its predictions with seasonal TTA; explicit multi-temporal models are worth their cost only when all seasons are reliably available and when the last fraction of a point matters. Classes limited by spatial resolution or rarity, such as roads, wetlands, and bare surfaces, remain the main source of error for every strategy.

Several limitations could be addressed in future work. \dataset{} covers a single reference year and Europe only, so robustness to inter-annual variability and to other climatic zones remains to be tested. Seasonal information is represented by four composites, whereas operational systems often process irregular single-date acquisitions with clouds and gaps. The joint multi-season strategies process more images per epoch than random season selection, so a budget-matched comparison, e.g., with an equal number of images or gradient updates, would separate the effect of the training objective from that of the data volume. Finally, future work could extend the benchmark to other sources such as Sentinel-1 SAR, which is insensitive to cloud cover and offers a complementary view of vegetation phenology, or to recent geospatial foundation models, to assess whether large-scale pre-training further reduces the seasonal gap.

\section{Acknowledgments}
During the preparation of this manuscript, the authors used Claude (Opus 5.5, Anthropic) to refine the language and improve the readability of the text. After using this tool, the authors reviewed and edited the content as needed and take full responsibility for the content of the publication.
\appendices
\section{\break Per-Class Results}

The following tables report the per-class F1 and IoU (\%), as mean$\pm$std over three seeds (17, 42, 127), of the configurations discussed in \cref{sec:results}: single-season training and the season experts (\cref{tab:app_ss_f1,tab:app_ss_iou}); random season selection and SeCo with location and class pairing (\cref{tab:app_rss_seco_f1,tab:app_rss_seco_iou}); multi-temporal fusion (\cref{tab:app_mt_f1,tab:app_mt_iou}); and native multi-temporal architectures (\cref{tab:app_native_f1,tab:app_native_iou}). The test protocols are those of \cref{sec:impl}: WI (winter images), ALL (every seasonal image predicted on its own), and ALL (TTA), which for multi-temporal models is the fused prediction from all seasons. The supplementary material reports the full results of every experiment, for each training and test season. The IoU tables lead to the same conclusions as the F1 tables; the comments below refer to F1.

\Cref{tab:app_ss_f1,tab:app_ss_iou} detail \cref{tab:ss_gap} per class, averaging the four in-domain models and the twelve cross-season pairs. Averaged over backbones, the change from in-domain to cross-season is largest for broadleaves ($-29.7$), followed by bare surfaces and wetlands ($-16.2$), shrubs ($-15.2$), grassland ($-14.8$), and coniferous ($-12.4$), whereas it is small for agricultural areas ($-4.5$), water ($-3.5$), urban areas ($-3.2$), and roads ($-1.7$).

\Cref{tab:app_rss_seco_f1,tab:app_rss_seco_iou} report random season selection and SeCo. Even with all seasons seen in training, winter remains the hardest season for RSS on bare surfaces ($-6.5$ with respect to the mean of the other three seasons, averaged over backbones; per-season results in the supplementary material), grassland ($-4.7$), and shrubs ($-4.2$); the other classes change by at most $-2.6$, and wetlands are unaffected ($+0.3$). Bare surfaces are also the least stable class across seeds, with a mean standard deviation of 5.2 points against at most 1.5 for the other classes. On winter images, location pairing improves on RSS consistently for two classes that are hard for every model: bare surfaces ($+1.5$ to $+5.0$ depending on the backbone) and roads ($+1.4$ to $+3.2$); for ConvNeXt-L, grassland ($+2.1$) and wetlands ($+2.0$) improve as much. The difference between the two pairing modes is concentrated on bare surfaces, where location pairing is better by $+4.8$ points on ALL on average over backbones; on the other classes, the two modes are within 0.6 points on average, although wetlands differ by up to 2.6 points on individual backbones.

\Cref{tab:app_mt_f1,tab:app_mt_iou} report the five fusion variants for each backbone. With all seasons available, the best variant of each backbone improves on RSS with TTA mainly for bare surfaces ($+3.4$ to $+6.3$) and roads ($+1.6$ to $+5.3$), and is slightly worse for urban areas ($-0.2$ to $-2.5$) and agricultural areas ($-0.9$ to $-1.1$), as well as for wetlands on SegFormer MiT-B5 and ResNet-50 ($-2.1$ and $-2.6$).

\Cref{tab:app_native_f1,tab:app_native_iou} report the five native multi-temporal architectures of \cref{sec:res_native}. With all seasons as input, their macro F1 ranges from 62.1 (U-TAE) to 66.4 (Galileo-Tiny); with a single image, it drops to 42.3--53.8 on ALL. 

\section{\break Implementation Details of the Native Multi-Temporal Architectures}
The native architectures are trained with the same data, crop sampling, augmentations, loss, optimizer, batch of two crop locations, number of epochs, and evaluation protocols as the multi-temporal fusion variants (\cref{sec:impl}); only the model and, where stated, the learning rate change. The seasons of a tile are placed in four fixed chronological slots (WI, SP, SU, AU), each associated with a nominal day of year (15, 105, 196, and 288), and missing or entirely no-data seasons are zero-filled and excluded from the temporal attention. No season dropout is applied. In the single-image protocols (WI--AU and ALL), the sequence contains only the season under test. U-TAE and TSViT have no pre-trained weights for this input and are trained from scratch with the hyperparameters of their reference implementations on PASTIS, including a learning rate of $10^{-3}$; for TSViT, the learning rate is warmed up over the first two epochs (10\% of training, as in the reference). Since TSViT processes one temporal sequence per patch, each $512\times512$ crop is split into $64\times64$ windows with $4\times4$ patches, instead of the $24\times24$ inputs with $2\times2$ patches of the reference, to keep the memory footprint tractable. Galileo-Tiny and Prithvi-EO-2.0 are initialized from their released pre-trained weights and fine-tuned with the learning rate of the fusion variants ($10^{-4}$). For Galileo-Tiny, the Sentinel-2 bands are grouped into its RGB, red-edge, NIR, and SWIR inputs together with NDVI, all other modalities are masked, and the season is given as the month of its nominal day of year; the encoder runs on $64\times64$ windows with $8\times8$ patches, which are stitched back to the full crop. Prithvi-EO-2.0, pre-trained on four-frame time series of the Harmonized Landsat and Sentinel-2 archive, uses the variants with temporal encodings, given the year and the nominal day of year of each season; the patch embedding of its six pre-trained bands (B02, B03, B04, B8A, B11, and B12) is initialized from the released weights, and that of the four remaining bands (B05--B07 and B08) from scratch. For both foundation models, the features of four encoder blocks are averaged over dates (and, for Galileo, over band groups), converted into a multi-scale pyramid, and decoded by UPerNet, as for the convolutional baselines. TSViT, Galileo-Tiny, and Prithvi-EO-2.0 are trained in 16-bit mixed precision.

\begin{table*}[p]
\centering
\caption{Single-season training, per-class F1 (\%), mean$\pm$std over 3 seeds (17, 42, 127). In-domain: mean over the four models tested on their training season. Cross-season: mean over the twelve pairs with different training and test seasons. Single-season, ALL (TTA): mean over the four models of the seasonal TTA prediction. Season experts: each test image predicted by the model trained on its season. Full results for every training/test pair in the supplementary material.}
\label{tab:app_ss_f1}
\setlength{\tabcolsep}{2.5pt}
\renewcommand{\arraystretch}{0.9}
\resizebox{\textwidth}{!}{%
\begin{tabular}{lllcccccccccc|c}
\toprule
Model & Method & Target & agric. & bare & broadl. & conif. & grassl. & roads & shrubs & urban & water & wetl. & \textbf{Avg.} \\
\midrule
\multirow{4}{*}{\shortstack[l]{ConvNeXt-L\\(UPerNet)}}&In-domain&--&83.4{\scriptsize$\pm$0.1}&37.2{\scriptsize$\pm$1.3}&79.6{\scriptsize$\pm$0.2}&82.2{\scriptsize$\pm$0.1}&66.0{\scriptsize$\pm$0.2}&34.0{\scriptsize$\pm$0.5}&62.1{\scriptsize$\pm$0.5}&78.3{\scriptsize$\pm$0.3}&94.9{\scriptsize$\pm$0.1}&35.8{\scriptsize$\pm$2.1}&65.3{\scriptsize$\pm$0.4}\\
&Cross-season&--&79.7{\scriptsize$\pm$0.4}&21.1{\scriptsize$\pm$2.5}&53.6{\scriptsize$\pm$0.7}&71.4{\scriptsize$\pm$0.4}&51.0{\scriptsize$\pm$1.0}&32.7{\scriptsize$\pm$0.3}&47.9{\scriptsize$\pm$0.9}&75.5{\scriptsize$\pm$0.7}&91.3{\scriptsize$\pm$0.2}&20.5{\scriptsize$\pm$0.9}&54.5{\scriptsize$\pm$0.4}\\
&Single-season&ALL (TTA)&83.4{\scriptsize$\pm$0.1}&26.7{\scriptsize$\pm$2.9}&69.9{\scriptsize$\pm$0.3}&80.5{\scriptsize$\pm$0.3}&62.3{\scriptsize$\pm$0.6}&34.9{\scriptsize$\pm$0.7}&57.6{\scriptsize$\pm$0.6}&79.3{\scriptsize$\pm$0.4}&95.1{\scriptsize$\pm$0.3}&28.8{\scriptsize$\pm$1.2}&61.8{\scriptsize$\pm$0.3}\\
&Season experts&ALL&83.4{\scriptsize$\pm$0.1}&38.2{\scriptsize$\pm$0.8}&79.6{\scriptsize$\pm$0.1}&82.2{\scriptsize$\pm$0.1}&66.2{\scriptsize$\pm$0.2}&34.2{\scriptsize$\pm$0.4}&62.2{\scriptsize$\pm$0.4}&78.3{\scriptsize$\pm$0.3}&94.9{\scriptsize$\pm$0.1}&35.9{\scriptsize$\pm$2.0}&65.5{\scriptsize$\pm$0.3}\\
\midrule
\multirow{4}{*}{\shortstack[l]{SegFormer\\MiT-B5}}&In-domain&--&83.3{\scriptsize$\pm$0.4}&37.1{\scriptsize$\pm$2.9}&79.7{\scriptsize$\pm$0.0}&82.2{\scriptsize$\pm$0.2}&66.6{\scriptsize$\pm$0.4}&32.5{\scriptsize$\pm$0.3}&62.7{\scriptsize$\pm$0.2}&78.2{\scriptsize$\pm$0.3}&94.8{\scriptsize$\pm$0.1}&37.8{\scriptsize$\pm$1.0}&65.5{\scriptsize$\pm$0.3}\\
&Cross-season&--&79.6{\scriptsize$\pm$0.4}&23.0{\scriptsize$\pm$0.9}&55.5{\scriptsize$\pm$2.1}&73.0{\scriptsize$\pm$0.5}&53.4{\scriptsize$\pm$2.4}&31.2{\scriptsize$\pm$0.3}&49.7{\scriptsize$\pm$0.3}&75.8{\scriptsize$\pm$0.6}&91.5{\scriptsize$\pm$0.6}&23.3{\scriptsize$\pm$1.6}&55.6{\scriptsize$\pm$0.2}\\
&Single-season&ALL (TTA)&83.4{\scriptsize$\pm$0.3}&28.9{\scriptsize$\pm$2.1}&71.6{\scriptsize$\pm$1.5}&80.8{\scriptsize$\pm$0.1}&63.9{\scriptsize$\pm$2.1}&33.3{\scriptsize$\pm$0.4}&58.8{\scriptsize$\pm$0.9}&79.0{\scriptsize$\pm$0.4}&95.3{\scriptsize$\pm$0.1}&33.5{\scriptsize$\pm$1.6}&62.8{\scriptsize$\pm$0.3}\\
&Season experts&ALL&83.3{\scriptsize$\pm$0.4}&37.4{\scriptsize$\pm$2.8}&79.8{\scriptsize$\pm$0.0}&82.2{\scriptsize$\pm$0.2}&66.7{\scriptsize$\pm$0.5}&32.8{\scriptsize$\pm$0.2}&62.9{\scriptsize$\pm$0.2}&78.2{\scriptsize$\pm$0.4}&94.9{\scriptsize$\pm$0.1}&37.9{\scriptsize$\pm$1.1}&65.6{\scriptsize$\pm$0.3}\\
\midrule
\multirow{4}{*}{\shortstack[l]{ResNet-50\\(UPerNet)}}&In-domain&--&81.3{\scriptsize$\pm$0.8}&41.0{\scriptsize$\pm$1.7}&76.9{\scriptsize$\pm$1.1}&80.6{\scriptsize$\pm$0.1}&64.2{\scriptsize$\pm$0.4}&28.4{\scriptsize$\pm$0.4}&60.3{\scriptsize$\pm$0.6}&77.1{\scriptsize$\pm$0.5}&94.3{\scriptsize$\pm$0.2}&36.7{\scriptsize$\pm$3.0}&64.1{\scriptsize$\pm$0.5}\\
&Cross-season&--&75.2{\scriptsize$\pm$1.7}&22.4{\scriptsize$\pm$2.4}&37.9{\scriptsize$\pm$3.9}&63.3{\scriptsize$\pm$2.8}&47.9{\scriptsize$\pm$2.2}&26.1{\scriptsize$\pm$0.6}&42.1{\scriptsize$\pm$1.3}&72.7{\scriptsize$\pm$0.5}&90.6{\scriptsize$\pm$0.3}&17.9{\scriptsize$\pm$0.9}&49.6{\scriptsize$\pm$0.7}\\
&Single-season&ALL (TTA)&80.5{\scriptsize$\pm$0.8}&34.1{\scriptsize$\pm$5.9}&54.7{\scriptsize$\pm$3.0}&76.4{\scriptsize$\pm$2.0}&60.2{\scriptsize$\pm$1.0}&28.7{\scriptsize$\pm$0.6}&50.6{\scriptsize$\pm$2.0}&77.5{\scriptsize$\pm$0.5}&94.8{\scriptsize$\pm$0.0}&29.6{\scriptsize$\pm$1.4}&58.7{\scriptsize$\pm$1.1}\\
&Season experts&ALL&81.4{\scriptsize$\pm$0.8}&42.1{\scriptsize$\pm$1.9}&77.0{\scriptsize$\pm$1.1}&80.6{\scriptsize$\pm$0.1}&64.3{\scriptsize$\pm$0.4}&28.6{\scriptsize$\pm$0.5}&60.3{\scriptsize$\pm$0.9}&77.1{\scriptsize$\pm$0.5}&94.3{\scriptsize$\pm$0.2}&36.7{\scriptsize$\pm$3.0}&64.2{\scriptsize$\pm$0.6}\\
\bottomrule
\end{tabular}}
\end{table*}

\begin{table*}[p]
\centering
\caption{Random season selection (RSS) and SeCo with location and class pairing, per-class F1 (\%), mean$\pm$std over 3 seeds (17, 42, 127). WI and ALL: each seasonal image predicted on its own; ALL (TTA): logits summed over all available seasons of each tile. Best mean per backbone and target in bold. Results on SP, SU, and AU in the supplementary material.}
\label{tab:app_rss_seco_f1}
\setlength{\tabcolsep}{2.5pt}
\renewcommand{\arraystretch}{0.9}
\resizebox{\textwidth}{!}{%
\begin{tabular}{lllcccccccccc|c}
\toprule
Model & Method & Target & agric. & bare & broadl. & conif. & grassl. & roads & shrubs & urban & water & wetl. & \textbf{Avg.} \\
\midrule
\multirow{9}{*}{\shortstack[l]{ConvNeXt-L\\(UPerNet)}}&\multirow{3}{*}{RSS}&WI&81.9{\scriptsize$\pm$1.5}&38.0{\scriptsize$\pm$5.0}&77.2{\scriptsize$\pm$0.5}&80.7{\scriptsize$\pm$0.2}&61.5{\scriptsize$\pm$2.7}&30.3{\scriptsize$\pm$0.7}&58.7{\scriptsize$\pm$1.2}&\textbf{78.1}{\scriptsize$\pm$0.5}&93.7{\scriptsize$\pm$0.2}&36.4{\scriptsize$\pm$1.1}&63.6{\scriptsize$\pm$0.3}\\
&&ALL&83.4{\scriptsize$\pm$0.5}&39.9{\scriptsize$\pm$3.7}&79.0{\scriptsize$\pm$0.4}&82.0{\scriptsize$\pm$0.1}&64.9{\scriptsize$\pm$1.7}&32.3{\scriptsize$\pm$1.2}&62.3{\scriptsize$\pm$0.9}&\textbf{79.2}{\scriptsize$\pm$0.4}&94.9{\scriptsize$\pm$0.1}&36.0{\scriptsize$\pm$1.6}&65.4{\scriptsize$\pm$0.1}\\
&&ALL (TTA)&\textbf{84.9}{\scriptsize$\pm$0.2}&41.8{\scriptsize$\pm$4.5}&80.9{\scriptsize$\pm$0.3}&83.0{\scriptsize$\pm$0.2}&68.7{\scriptsize$\pm$0.5}&33.0{\scriptsize$\pm$1.6}&65.1{\scriptsize$\pm$1.1}&\textbf{80.6}{\scriptsize$\pm$0.3}&95.6{\scriptsize$\pm$0.1}&39.2{\scriptsize$\pm$2.2}&67.3{\scriptsize$\pm$0.4}\\
\cmidrule(l){2-14}
&\multirow{3}{*}{SeCo, location}&WI&82.6{\scriptsize$\pm$0.2}&\textbf{39.9}{\scriptsize$\pm$6.5}&\textbf{78.1}{\scriptsize$\pm$0.1}&\textbf{81.1}{\scriptsize$\pm$0.0}&63.6{\scriptsize$\pm$0.2}&31.7{\scriptsize$\pm$0.6}&\textbf{60.2}{\scriptsize$\pm$0.3}&77.5{\scriptsize$\pm$0.7}&\textbf{94.3}{\scriptsize$\pm$0.4}&38.4{\scriptsize$\pm$2.4}&\textbf{64.7}{\scriptsize$\pm$0.9}\\
&&ALL&\textbf{83.6}{\scriptsize$\pm$0.1}&\textbf{41.4}{\scriptsize$\pm$4.2}&79.6{\scriptsize$\pm$0.0}&\textbf{82.2}{\scriptsize$\pm$0.0}&66.5{\scriptsize$\pm$0.1}&33.5{\scriptsize$\pm$0.5}&\textbf{63.1}{\scriptsize$\pm$0.3}&78.6{\scriptsize$\pm$0.6}&\textbf{95.2}{\scriptsize$\pm$0.3}&37.8{\scriptsize$\pm$1.1}&\textbf{66.1}{\scriptsize$\pm$0.4}\\
&&ALL (TTA)&84.5{\scriptsize$\pm$0.1}&\textbf{42.6}{\scriptsize$\pm$4.1}&80.9{\scriptsize$\pm$0.0}&\textbf{83.1}{\scriptsize$\pm$0.1}&69.0{\scriptsize$\pm$0.2}&34.4{\scriptsize$\pm$0.6}&65.1{\scriptsize$\pm$0.2}&79.9{\scriptsize$\pm$0.5}&\textbf{95.7}{\scriptsize$\pm$0.3}&39.7{\scriptsize$\pm$1.5}&\textbf{67.5}{\scriptsize$\pm$0.4}\\
\cmidrule(l){2-14}
&\multirow{3}{*}{SeCo, class}&WI&\textbf{82.8}{\scriptsize$\pm$0.4}&36.7{\scriptsize$\pm$1.1}&78.0{\scriptsize$\pm$0.1}&\textbf{81.1}{\scriptsize$\pm$0.1}&\textbf{64.1}{\scriptsize$\pm$0.3}&\textbf{32.2}{\scriptsize$\pm$0.6}&59.8{\scriptsize$\pm$0.2}&76.8{\scriptsize$\pm$1.8}&94.2{\scriptsize$\pm$0.3}&\textbf{39.5}{\scriptsize$\pm$3.2}&64.5{\scriptsize$\pm$0.3}\\
&&ALL&\textbf{83.6}{\scriptsize$\pm$0.4}&36.9{\scriptsize$\pm$2.2}&\textbf{79.7}{\scriptsize$\pm$0.1}&\textbf{82.2}{\scriptsize$\pm$0.0}&\textbf{66.7}{\scriptsize$\pm$0.4}&\textbf{34.1}{\scriptsize$\pm$0.7}&\textbf{63.1}{\scriptsize$\pm$0.3}&77.9{\scriptsize$\pm$1.3}&95.1{\scriptsize$\pm$0.2}&\textbf{39.5}{\scriptsize$\pm$1.5}&65.9{\scriptsize$\pm$0.2}\\
&&ALL (TTA)&84.6{\scriptsize$\pm$0.4}&38.2{\scriptsize$\pm$3.0}&\textbf{81.0}{\scriptsize$\pm$0.1}&\textbf{83.1}{\scriptsize$\pm$0.0}&\textbf{69.2}{\scriptsize$\pm$0.4}&\textbf{35.0}{\scriptsize$\pm$0.9}&\textbf{65.3}{\scriptsize$\pm$0.4}&79.3{\scriptsize$\pm$1.2}&95.5{\scriptsize$\pm$0.3}&\textbf{41.7}{\scriptsize$\pm$1.9}&67.3{\scriptsize$\pm$0.3}\\
\midrule
\multirow{9}{*}{\shortstack[l]{SegFormer\\MiT-B5}}&\multirow{3}{*}{RSS}&WI&\textbf{83.1}{\scriptsize$\pm$0.3}&34.2{\scriptsize$\pm$8.3}&77.7{\scriptsize$\pm$0.3}&80.5{\scriptsize$\pm$0.2}&63.6{\scriptsize$\pm$0.6}&28.6{\scriptsize$\pm$1.4}&\textbf{61.4}{\scriptsize$\pm$0.3}&77.5{\scriptsize$\pm$0.6}&93.2{\scriptsize$\pm$0.3}&\textbf{40.1}{\scriptsize$\pm$0.9}&64.0{\scriptsize$\pm$1.0}\\
&&ALL&\textbf{84.2}{\scriptsize$\pm$0.2}&\textbf{40.0}{\scriptsize$\pm$5.4}&79.2{\scriptsize$\pm$0.3}&81.8{\scriptsize$\pm$0.1}&66.9{\scriptsize$\pm$0.5}&30.5{\scriptsize$\pm$1.3}&\textbf{63.8}{\scriptsize$\pm$0.7}&\textbf{78.7}{\scriptsize$\pm$0.6}&94.7{\scriptsize$\pm$0.3}&\textbf{38.7}{\scriptsize$\pm$0.2}&\textbf{65.8}{\scriptsize$\pm$0.6}\\
&&ALL (TTA)&\textbf{85.3}{\scriptsize$\pm$0.2}&\textbf{41.2}{\scriptsize$\pm$5.2}&80.9{\scriptsize$\pm$0.2}&82.9{\scriptsize$\pm$0.1}&\textbf{70.0}{\scriptsize$\pm$0.6}&31.2{\scriptsize$\pm$1.6}&\textbf{65.9}{\scriptsize$\pm$0.8}&\textbf{80.2}{\scriptsize$\pm$0.5}&95.6{\scriptsize$\pm$0.2}&\textbf{42.0}{\scriptsize$\pm$0.6}&\textbf{67.5}{\scriptsize$\pm$0.6}\\
\cmidrule(l){2-14}
&\multirow{3}{*}{SeCo, location}&WI&82.9{\scriptsize$\pm$0.2}&\textbf{35.7}{\scriptsize$\pm$3.7}&77.8{\scriptsize$\pm$0.2}&81.0{\scriptsize$\pm$0.1}&\textbf{64.1}{\scriptsize$\pm$0.7}&30.9{\scriptsize$\pm$0.3}&60.5{\scriptsize$\pm$0.7}&\textbf{77.6}{\scriptsize$\pm$0.1}&93.5{\scriptsize$\pm$0.4}&38.1{\scriptsize$\pm$2.1}&\textbf{64.2}{\scriptsize$\pm$0.4}\\
&&ALL&83.7{\scriptsize$\pm$0.2}&38.0{\scriptsize$\pm$1.4}&79.4{\scriptsize$\pm$0.3}&82.2{\scriptsize$\pm$0.1}&\textbf{67.0}{\scriptsize$\pm$0.3}&33.0{\scriptsize$\pm$0.4}&63.2{\scriptsize$\pm$0.6}&78.5{\scriptsize$\pm$0.3}&94.9{\scriptsize$\pm$0.1}&38.1{\scriptsize$\pm$1.3}&\textbf{65.8}{\scriptsize$\pm$0.2}\\
&&ALL (TTA)&84.7{\scriptsize$\pm$0.2}&39.4{\scriptsize$\pm$2.0}&80.8{\scriptsize$\pm$0.3}&83.1{\scriptsize$\pm$0.2}&69.6{\scriptsize$\pm$0.3}&33.9{\scriptsize$\pm$0.6}&65.2{\scriptsize$\pm$0.5}&79.8{\scriptsize$\pm$0.2}&95.6{\scriptsize$\pm$0.1}&40.2{\scriptsize$\pm$1.2}&67.2{\scriptsize$\pm$0.2}\\
\cmidrule(l){2-14}
&\multirow{3}{*}{SeCo, class}&WI&82.5{\scriptsize$\pm$0.4}&32.2{\scriptsize$\pm$5.0}&\textbf{78.2}{\scriptsize$\pm$0.2}&\textbf{81.2}{\scriptsize$\pm$0.1}&64.0{\scriptsize$\pm$0.5}&\textbf{31.1}{\scriptsize$\pm$0.4}&60.5{\scriptsize$\pm$0.3}&77.1{\scriptsize$\pm$0.6}&\textbf{93.8}{\scriptsize$\pm$0.5}&38.1{\scriptsize$\pm$0.8}&63.9{\scriptsize$\pm$0.4}\\
&&ALL&83.3{\scriptsize$\pm$0.2}&35.7{\scriptsize$\pm$4.3}&\textbf{79.8}{\scriptsize$\pm$0.2}&\textbf{82.3}{\scriptsize$\pm$0.1}&66.6{\scriptsize$\pm$0.4}&\textbf{33.3}{\scriptsize$\pm$0.5}&63.2{\scriptsize$\pm$0.2}&78.1{\scriptsize$\pm$0.7}&\textbf{95.1}{\scriptsize$\pm$0.3}&37.8{\scriptsize$\pm$1.4}&65.5{\scriptsize$\pm$0.5}\\
&&ALL (TTA)&84.3{\scriptsize$\pm$0.2}&36.6{\scriptsize$\pm$5.3}&\textbf{81.1}{\scriptsize$\pm$0.3}&\textbf{83.2}{\scriptsize$\pm$0.2}&69.2{\scriptsize$\pm$0.3}&\textbf{34.3}{\scriptsize$\pm$0.9}&65.2{\scriptsize$\pm$0.3}&79.5{\scriptsize$\pm$0.6}&\textbf{95.8}{\scriptsize$\pm$0.3}&40.1{\scriptsize$\pm$1.4}&66.9{\scriptsize$\pm$0.6}\\
\midrule
\multirow{9}{*}{\shortstack[l]{ResNet-50\\(UPerNet)}}&\multirow{3}{*}{RSS}&WI&79.3{\scriptsize$\pm$0.6}&29.1{\scriptsize$\pm$4.6}&72.1{\scriptsize$\pm$1.8}&76.2{\scriptsize$\pm$2.2}&58.8{\scriptsize$\pm$1.7}&23.3{\scriptsize$\pm$1.4}&55.1{\scriptsize$\pm$2.3}&74.9{\scriptsize$\pm$0.1}&89.7{\scriptsize$\pm$1.8}&30.5{\scriptsize$\pm$1.8}&58.9{\scriptsize$\pm$1.0}\\
&&ALL&81.2{\scriptsize$\pm$0.1}&36.7{\scriptsize$\pm$3.0}&74.8{\scriptsize$\pm$1.1}&79.0{\scriptsize$\pm$1.0}&63.3{\scriptsize$\pm$1.1}&25.0{\scriptsize$\pm$1.1}&58.8{\scriptsize$\pm$2.4}&76.7{\scriptsize$\pm$0.1}&93.0{\scriptsize$\pm$0.9}&31.5{\scriptsize$\pm$1.5}&62.0{\scriptsize$\pm$0.2}\\
&&ALL (TTA)&82.9{\scriptsize$\pm$0.2}&\textbf{39.7}{\scriptsize$\pm$5.0}&77.4{\scriptsize$\pm$1.0}&80.7{\scriptsize$\pm$0.8}&67.3{\scriptsize$\pm$0.9}&25.7{\scriptsize$\pm$1.2}&61.7{\scriptsize$\pm$2.0}&78.4{\scriptsize$\pm$0.1}&94.8{\scriptsize$\pm$0.8}&37.8{\scriptsize$\pm$1.3}&64.6{\scriptsize$\pm$0.6}\\
\cmidrule(l){2-14}
&\multirow{3}{*}{SeCo, location}&WI&80.5{\scriptsize$\pm$0.5}&\textbf{34.1}{\scriptsize$\pm$8.6}&\textbf{73.1}{\scriptsize$\pm$0.7}&78.2{\scriptsize$\pm$1.1}&60.1{\scriptsize$\pm$0.8}&26.5{\scriptsize$\pm$0.7}&\textbf{56.1}{\scriptsize$\pm$1.2}&75.4{\scriptsize$\pm$0.7}&92.5{\scriptsize$\pm$0.4}&\textbf{32.2}{\scriptsize$\pm$1.7}&\textbf{60.9}{\scriptsize$\pm$0.8}\\
&&ALL&82.3{\scriptsize$\pm$0.8}&\textbf{41.5}{\scriptsize$\pm$5.6}&\textbf{76.2}{\scriptsize$\pm$0.2}&80.4{\scriptsize$\pm$0.2}&64.3{\scriptsize$\pm$0.3}&28.2{\scriptsize$\pm$0.6}&\textbf{60.6}{\scriptsize$\pm$0.6}&77.0{\scriptsize$\pm$0.2}&94.1{\scriptsize$\pm$0.2}&\textbf{35.6}{\scriptsize$\pm$2.4}&\textbf{64.0}{\scriptsize$\pm$0.6}\\
&&ALL (TTA)&83.5{\scriptsize$\pm$0.7}&39.3{\scriptsize$\pm$5.2}&78.8{\scriptsize$\pm$0.3}&\textbf{81.9}{\scriptsize$\pm$0.2}&67.5{\scriptsize$\pm$0.2}&29.1{\scriptsize$\pm$0.7}&\textbf{63.4}{\scriptsize$\pm$0.6}&78.6{\scriptsize$\pm$0.1}&95.1{\scriptsize$\pm$0.1}&\textbf{38.8}{\scriptsize$\pm$2.6}&\textbf{65.6}{\scriptsize$\pm$0.5}\\
\cmidrule(l){2-14}
&\multirow{3}{*}{SeCo, class}&WI&\textbf{81.1}{\scriptsize$\pm$0.8}&26.3{\scriptsize$\pm$2.7}&72.5{\scriptsize$\pm$2.0}&\textbf{78.4}{\scriptsize$\pm$0.9}&\textbf{60.4}{\scriptsize$\pm$0.6}&\textbf{27.3}{\scriptsize$\pm$0.7}&54.2{\scriptsize$\pm$1.9}&\textbf{75.5}{\scriptsize$\pm$0.5}&\textbf{93.0}{\scriptsize$\pm$0.7}&28.5{\scriptsize$\pm$6.2}&59.7{\scriptsize$\pm$0.9}\\
&&ALL&\textbf{82.6}{\scriptsize$\pm$0.6}&33.9{\scriptsize$\pm$1.3}&\textbf{76.2}{\scriptsize$\pm$0.8}&\textbf{80.5}{\scriptsize$\pm$0.3}&\textbf{64.6}{\scriptsize$\pm$0.7}&\textbf{29.1}{\scriptsize$\pm$0.6}&60.0{\scriptsize$\pm$0.7}&\textbf{77.1}{\scriptsize$\pm$0.2}&\textbf{94.4}{\scriptsize$\pm$0.3}&33.0{\scriptsize$\pm$5.1}&63.1{\scriptsize$\pm$0.4}\\
&&ALL (TTA)&\textbf{83.8}{\scriptsize$\pm$0.5}&32.8{\scriptsize$\pm$2.5}&\textbf{78.9}{\scriptsize$\pm$0.5}&\textbf{81.9}{\scriptsize$\pm$0.1}&\textbf{68.1}{\scriptsize$\pm$0.5}&\textbf{30.1}{\scriptsize$\pm$0.6}&63.2{\scriptsize$\pm$0.4}&\textbf{78.7}{\scriptsize$\pm$0.3}&\textbf{95.2}{\scriptsize$\pm$0.1}&35.1{\scriptsize$\pm$5.7}&64.8{\scriptsize$\pm$0.8}\\
\bottomrule
\end{tabular}}
\end{table*}

\begin{table*}[p]
\centering
\caption{Multi-temporal fusion, per-class F1 (\%), mean$\pm$std over 3 seeds (17, 42, 127). ALL: a single seasonal image as input; ALL (TTA): fused prediction from all available seasons of each tile. Best mean per backbone and target in bold. Results for each single input season in the supplementary material.}
\label{tab:app_mt_f1}
\setlength{\tabcolsep}{2.5pt}
\renewcommand{\arraystretch}{0.9}
\resizebox{\textwidth}{!}{%
\begin{tabular}{lllcccccccccc|c}
\toprule
Model & Method & Target & agric. & bare & broadl. & conif. & grassl. & roads & shrubs & urban & water & wetl. & \textbf{Avg.} \\
\midrule
\multirow{10}{*}{\shortstack[l]{ConvNeXt-L\\(UPerNet)}}&\multirow{2}{*}{Early fusion}&ALL&75.0{\scriptsize$\pm$1.2}&23.0{\scriptsize$\pm$2.8}&62.9{\scriptsize$\pm$4.7}&74.1{\scriptsize$\pm$1.1}&50.8{\scriptsize$\pm$2.0}&29.7{\scriptsize$\pm$1.1}&43.3{\scriptsize$\pm$1.5}&71.8{\scriptsize$\pm$2.7}&92.0{\scriptsize$\pm$0.6}&15.7{\scriptsize$\pm$1.8}&53.8{\scriptsize$\pm$0.7}\\
&&ALL (TTA)&83.5{\scriptsize$\pm$0.2}&39.6{\scriptsize$\pm$0.7}&81.2{\scriptsize$\pm$0.1}&83.2{\scriptsize$\pm$0.0}&68.0{\scriptsize$\pm$0.5}&35.4{\scriptsize$\pm$1.2}&63.7{\scriptsize$\pm$0.6}&77.3{\scriptsize$\pm$2.7}&95.7{\scriptsize$\pm$0.0}&38.4{\scriptsize$\pm$1.3}&66.6{\scriptsize$\pm$0.2}\\
\cmidrule(l){2-14}
&\multirow{2}{*}{\shortstack[l]{Early fusion +\\ season dropout}}&ALL&\textbf{82.5}{\scriptsize$\pm$0.4}&\textbf{42.4}{\scriptsize$\pm$1.3}&\textbf{77.9}{\scriptsize$\pm$0.3}&\textbf{81.2}{\scriptsize$\pm$0.2}&\textbf{65.7}{\scriptsize$\pm$0.4}&\textbf{32.7}{\scriptsize$\pm$1.5}&\textbf{61.3}{\scriptsize$\pm$0.4}&\textbf{76.2}{\scriptsize$\pm$0.6}&\textbf{93.8}{\scriptsize$\pm$0.7}&\textbf{32.4}{\scriptsize$\pm$1.4}&\textbf{64.6}{\scriptsize$\pm$0.2}\\
&&ALL (TTA)&84.0{\scriptsize$\pm$0.1}&\textbf{46.0}{\scriptsize$\pm$2.4}&80.8{\scriptsize$\pm$0.2}&82.9{\scriptsize$\pm$0.0}&\textbf{69.4}{\scriptsize$\pm$0.2}&34.6{\scriptsize$\pm$1.3}&\textbf{64.4}{\scriptsize$\pm$0.2}&78.1{\scriptsize$\pm$0.9}&95.3{\scriptsize$\pm$0.5}&\textbf{39.5}{\scriptsize$\pm$1.2}&\textbf{67.5}{\scriptsize$\pm$0.2}\\
\cmidrule(l){2-14}
&\multirow{2}{*}{\shortstack[l]{Late fusion,\\ logits mean pool.}}&ALL&78.8{\scriptsize$\pm$0.6}&33.9{\scriptsize$\pm$0.3}&74.6{\scriptsize$\pm$0.5}&78.6{\scriptsize$\pm$0.3}&59.5{\scriptsize$\pm$0.5}&32.4{\scriptsize$\pm$0.6}&53.7{\scriptsize$\pm$1.2}&75.2{\scriptsize$\pm$1.0}&93.0{\scriptsize$\pm$0.3}&26.9{\scriptsize$\pm$0.3}&60.7{\scriptsize$\pm$0.2}\\
&&ALL (TTA)&83.5{\scriptsize$\pm$0.4}&37.7{\scriptsize$\pm$3.8}&\textbf{81.4}{\scriptsize$\pm$0.3}&83.4{\scriptsize$\pm$0.0}&67.7{\scriptsize$\pm$0.3}&36.3{\scriptsize$\pm$0.9}&63.8{\scriptsize$\pm$0.3}&\textbf{79.6}{\scriptsize$\pm$0.7}&\textbf{95.9}{\scriptsize$\pm$0.1}&36.7{\scriptsize$\pm$1.4}&66.6{\scriptsize$\pm$0.3}\\
\cmidrule(l){2-14}
&\multirow{2}{*}{\shortstack[l]{Late fusion,\\ feature mean pool.}}&ALL&79.5{\scriptsize$\pm$1.1}&35.3{\scriptsize$\pm$3.3}&74.8{\scriptsize$\pm$0.3}&78.8{\scriptsize$\pm$0.4}&60.7{\scriptsize$\pm$0.7}&\textbf{32.7}{\scriptsize$\pm$0.2}&54.5{\scriptsize$\pm$0.8}&74.3{\scriptsize$\pm$1.0}&93.0{\scriptsize$\pm$0.8}&26.0{\scriptsize$\pm$0.4}&60.9{\scriptsize$\pm$0.6}\\
&&ALL (TTA)&\textbf{84.2}{\scriptsize$\pm$0.5}&39.2{\scriptsize$\pm$4.1}&81.3{\scriptsize$\pm$0.1}&\textbf{83.5}{\scriptsize$\pm$0.1}&68.9{\scriptsize$\pm$0.3}&\textbf{37.3}{\scriptsize$\pm$0.8}&64.2{\scriptsize$\pm$0.3}&78.9{\scriptsize$\pm$0.7}&\textbf{95.9}{\scriptsize$\pm$0.2}&35.5{\scriptsize$\pm$0.7}&66.9{\scriptsize$\pm$0.4}\\
\cmidrule(l){2-14}
&\multirow{2}{*}{\shortstack[l]{Late fusion,\\ feature attn. pool.}}&ALL&79.7{\scriptsize$\pm$0.6}&32.0{\scriptsize$\pm$3.4}&73.7{\scriptsize$\pm$1.5}&79.0{\scriptsize$\pm$0.3}&60.5{\scriptsize$\pm$0.7}&32.2{\scriptsize$\pm$0.6}&53.2{\scriptsize$\pm$0.4}&74.4{\scriptsize$\pm$0.3}&91.7{\scriptsize$\pm$0.6}&27.6{\scriptsize$\pm$1.0}&60.4{\scriptsize$\pm$0.5}\\
&&ALL (TTA)&\textbf{84.2}{\scriptsize$\pm$0.5}&42.9{\scriptsize$\pm$4.6}&81.3{\scriptsize$\pm$0.1}&83.4{\scriptsize$\pm$0.1}&68.3{\scriptsize$\pm$0.5}&36.7{\scriptsize$\pm$0.6}&64.2{\scriptsize$\pm$0.2}&79.3{\scriptsize$\pm$0.1}&95.6{\scriptsize$\pm$0.2}&37.2{\scriptsize$\pm$0.8}&67.3{\scriptsize$\pm$0.5}\\
\midrule
\multirow{10}{*}{\shortstack[l]{SegFormer\\MiT-B5}}&\multirow{2}{*}{Early fusion}&ALL&73.2{\scriptsize$\pm$0.3}&24.6{\scriptsize$\pm$4.0}&60.6{\scriptsize$\pm$5.0}&68.3{\scriptsize$\pm$2.3}&49.8{\scriptsize$\pm$1.8}&26.0{\scriptsize$\pm$1.3}&36.3{\scriptsize$\pm$7.8}&68.4{\scriptsize$\pm$2.2}&91.4{\scriptsize$\pm$1.7}&14.9{\scriptsize$\pm$1.1}&51.3{\scriptsize$\pm$1.8}\\
&&ALL (TTA)&83.7{\scriptsize$\pm$0.5}&45.6{\scriptsize$\pm$1.3}&81.0{\scriptsize$\pm$0.2}&82.7{\scriptsize$\pm$0.1}&69.1{\scriptsize$\pm$0.6}&33.2{\scriptsize$\pm$1.5}&64.2{\scriptsize$\pm$0.7}&77.3{\scriptsize$\pm$1.2}&\textbf{95.9}{\scriptsize$\pm$0.1}&38.7{\scriptsize$\pm$1.4}&67.1{\scriptsize$\pm$0.3}\\
\cmidrule(l){2-14}
&\multirow{2}{*}{\shortstack[l]{Early fusion +\\ season dropout}}&ALL&\textbf{81.4}{\scriptsize$\pm$0.8}&\textbf{39.5}{\scriptsize$\pm$4.9}&\textbf{76.6}{\scriptsize$\pm$0.3}&\textbf{80.5}{\scriptsize$\pm$0.4}&\textbf{63.6}{\scriptsize$\pm$0.9}&28.8{\scriptsize$\pm$0.4}&\textbf{59.0}{\scriptsize$\pm$0.9}&\textbf{75.2}{\scriptsize$\pm$0.9}&92.7{\scriptsize$\pm$1.3}&\textbf{33.4}{\scriptsize$\pm$1.5}&\textbf{63.1}{\scriptsize$\pm$0.4}\\
&&ALL (TTA)&83.7{\scriptsize$\pm$0.4}&46.9{\scriptsize$\pm$3.7}&80.5{\scriptsize$\pm$0.3}&82.7{\scriptsize$\pm$0.2}&69.0{\scriptsize$\pm$0.3}&31.4{\scriptsize$\pm$0.4}&63.4{\scriptsize$\pm$0.7}&78.0{\scriptsize$\pm$0.5}&95.2{\scriptsize$\pm$0.7}&\textbf{42.5}{\scriptsize$\pm$2.2}&67.3{\scriptsize$\pm$0.5}\\
\cmidrule(l){2-14}
&\multirow{2}{*}{\shortstack[l]{Late fusion,\\ logits mean pool.}}&ALL&80.6{\scriptsize$\pm$0.9}&35.4{\scriptsize$\pm$2.0}&75.4{\scriptsize$\pm$0.2}&79.6{\scriptsize$\pm$0.2}&62.8{\scriptsize$\pm$0.0}&31.8{\scriptsize$\pm$1.1}&55.6{\scriptsize$\pm$1.4}&74.3{\scriptsize$\pm$1.3}&\textbf{92.9}{\scriptsize$\pm$0.2}&28.4{\scriptsize$\pm$1.9}&61.7{\scriptsize$\pm$0.2}\\
&&ALL (TTA)&\textbf{84.5}{\scriptsize$\pm$0.4}&\textbf{48.4}{\scriptsize$\pm$1.8}&81.4{\scriptsize$\pm$0.6}&83.5{\scriptsize$\pm$0.2}&\textbf{70.1}{\scriptsize$\pm$0.3}&\textbf{35.5}{\scriptsize$\pm$1.5}&64.4{\scriptsize$\pm$1.3}&78.9{\scriptsize$\pm$0.8}&95.8{\scriptsize$\pm$0.2}&37.9{\scriptsize$\pm$4.0}&68.0{\scriptsize$\pm$0.4}\\
\cmidrule(l){2-14}
&\multirow{2}{*}{\shortstack[l]{Late fusion,\\ feature mean pool.}}&ALL&80.4{\scriptsize$\pm$0.5}&35.8{\scriptsize$\pm$1.1}&75.2{\scriptsize$\pm$0.7}&79.5{\scriptsize$\pm$0.3}&62.5{\scriptsize$\pm$0.3}&31.6{\scriptsize$\pm$0.7}&56.0{\scriptsize$\pm$0.3}&73.9{\scriptsize$\pm$1.4}&92.7{\scriptsize$\pm$0.5}&28.8{\scriptsize$\pm$0.7}&61.6{\scriptsize$\pm$0.1}\\
&&ALL (TTA)&84.2{\scriptsize$\pm$0.2}&47.5{\scriptsize$\pm$2.5}&81.5{\scriptsize$\pm$0.1}&83.5{\scriptsize$\pm$0.0}&69.7{\scriptsize$\pm$0.2}&35.4{\scriptsize$\pm$0.5}&64.8{\scriptsize$\pm$0.6}&78.5{\scriptsize$\pm$0.9}&95.8{\scriptsize$\pm$0.2}&39.9{\scriptsize$\pm$2.8}&\textbf{68.1}{\scriptsize$\pm$0.0}\\
\cmidrule(l){2-14}
&\multirow{2}{*}{\shortstack[l]{Late fusion,\\ feature attn. pool.}}&ALL&79.9{\scriptsize$\pm$0.8}&26.2{\scriptsize$\pm$2.4}&75.1{\scriptsize$\pm$0.4}&79.6{\scriptsize$\pm$0.4}&62.9{\scriptsize$\pm$0.4}&\textbf{32.1}{\scriptsize$\pm$0.6}&55.8{\scriptsize$\pm$1.0}&74.9{\scriptsize$\pm$0.9}&92.2{\scriptsize$\pm$0.4}&30.1{\scriptsize$\pm$0.9}&60.9{\scriptsize$\pm$0.1}\\
&&ALL (TTA)&84.0{\scriptsize$\pm$0.6}&45.2{\scriptsize$\pm$1.0}&\textbf{81.7}{\scriptsize$\pm$0.1}&\textbf{83.6}{\scriptsize$\pm$0.0}&69.5{\scriptsize$\pm$0.4}&\textbf{35.5}{\scriptsize$\pm$1.1}&\textbf{64.9}{\scriptsize$\pm$0.9}&\textbf{79.2}{\scriptsize$\pm$0.5}&\textbf{95.9}{\scriptsize$\pm$0.1}&40.2{\scriptsize$\pm$2.0}&68.0{\scriptsize$\pm$0.4}\\
\midrule
\multirow{10}{*}{\shortstack[l]{ResNet-50\\(UPerNet)}}&\multirow{2}{*}{Early fusion}&ALL&30.9{\scriptsize$\pm$14.3}&8.9{\scriptsize$\pm$4.4}&37.0{\scriptsize$\pm$2.8}&32.5{\scriptsize$\pm$9.6}&33.2{\scriptsize$\pm$2.9}&12.4{\scriptsize$\pm$0.7}&19.2{\scriptsize$\pm$1.3}&37.9{\scriptsize$\pm$5.6}&51.3{\scriptsize$\pm$8.1}&2.2{\scriptsize$\pm$0.5}&26.6{\scriptsize$\pm$1.0}\\
&&ALL (TTA)&79.7{\scriptsize$\pm$0.1}&35.2{\scriptsize$\pm$5.9}&78.0{\scriptsize$\pm$0.2}&79.8{\scriptsize$\pm$0.2}&64.8{\scriptsize$\pm$0.2}&28.1{\scriptsize$\pm$0.8}&56.2{\scriptsize$\pm$1.1}&75.4{\scriptsize$\pm$1.5}&92.7{\scriptsize$\pm$2.4}&33.9{\scriptsize$\pm$6.8}&62.4{\scriptsize$\pm$1.6}\\
\cmidrule(l){2-14}
&\multirow{2}{*}{\shortstack[l]{Early fusion +\\ season dropout}}&ALL&60.6{\scriptsize$\pm$7.5}&15.6{\scriptsize$\pm$3.8}&58.5{\scriptsize$\pm$5.0}&61.7{\scriptsize$\pm$3.2}&48.5{\scriptsize$\pm$1.6}&17.1{\scriptsize$\pm$1.0}&35.7{\scriptsize$\pm$2.7}&65.0{\scriptsize$\pm$1.0}&70.9{\scriptsize$\pm$10.7}&15.1{\scriptsize$\pm$1.0}&44.9{\scriptsize$\pm$2.7}\\
&&ALL (TTA)&77.1{\scriptsize$\pm$2.7}&33.3{\scriptsize$\pm$10.6}&77.2{\scriptsize$\pm$0.6}&79.7{\scriptsize$\pm$0.0}&65.5{\scriptsize$\pm$0.6}&25.7{\scriptsize$\pm$1.9}&54.9{\scriptsize$\pm$3.9}&74.9{\scriptsize$\pm$1.6}&94.5{\scriptsize$\pm$0.3}&31.1{\scriptsize$\pm$2.9}&61.4{\scriptsize$\pm$2.1}\\
\cmidrule(l){2-14}
&\multirow{2}{*}{\shortstack[l]{Late fusion,\\ logits mean pool.}}&ALL&75.9{\scriptsize$\pm$1.8}&26.6{\scriptsize$\pm$3.0}&64.1{\scriptsize$\pm$1.5}&74.2{\scriptsize$\pm$0.7}&56.7{\scriptsize$\pm$1.2}&\textbf{28.1}{\scriptsize$\pm$0.2}&47.9{\scriptsize$\pm$2.6}&\textbf{74.1}{\scriptsize$\pm$0.8}&\textbf{91.9}{\scriptsize$\pm$0.3}&19.9{\scriptsize$\pm$2.9}&55.9{\scriptsize$\pm$0.6}\\
&&ALL (TTA)&81.5{\scriptsize$\pm$1.2}&\textbf{44.4}{\scriptsize$\pm$5.7}&77.3{\scriptsize$\pm$2.0}&81.3{\scriptsize$\pm$0.3}&66.1{\scriptsize$\pm$0.8}&\textbf{31.2}{\scriptsize$\pm$0.3}&58.7{\scriptsize$\pm$3.1}&78.3{\scriptsize$\pm$0.2}&95.2{\scriptsize$\pm$0.6}&32.7{\scriptsize$\pm$9.2}&64.7{\scriptsize$\pm$1.9}\\
\cmidrule(l){2-14}
&\multirow{2}{*}{\shortstack[l]{Late fusion,\\ feature mean pool.}}&ALL&\textbf{76.6}{\scriptsize$\pm$2.3}&\textbf{27.9}{\scriptsize$\pm$1.7}&\textbf{65.2}{\scriptsize$\pm$1.2}&74.7{\scriptsize$\pm$1.1}&\textbf{56.8}{\scriptsize$\pm$1.4}&27.7{\scriptsize$\pm$0.5}&48.4{\scriptsize$\pm$1.4}&73.6{\scriptsize$\pm$0.5}&\textbf{91.9}{\scriptsize$\pm$0.2}&\textbf{23.4}{\scriptsize$\pm$2.5}&\textbf{56.6}{\scriptsize$\pm$0.3}\\
&&ALL (TTA)&81.9{\scriptsize$\pm$2.0}&43.1{\scriptsize$\pm$3.2}&\textbf{78.4}{\scriptsize$\pm$1.5}&81.3{\scriptsize$\pm$0.4}&66.3{\scriptsize$\pm$0.9}&31.0{\scriptsize$\pm$0.8}&61.1{\scriptsize$\pm$1.0}&78.2{\scriptsize$\pm$0.5}&95.3{\scriptsize$\pm$0.3}&\textbf{35.2}{\scriptsize$\pm$5.6}&\textbf{65.2}{\scriptsize$\pm$0.9}\\
\cmidrule(l){2-14}
&\multirow{2}{*}{\shortstack[l]{Late fusion,\\ feature attn. pool.}}&ALL&75.9{\scriptsize$\pm$2.0}&18.4{\scriptsize$\pm$1.2}&59.9{\scriptsize$\pm$2.3}&\textbf{75.3}{\scriptsize$\pm$0.7}&56.2{\scriptsize$\pm$2.2}&27.6{\scriptsize$\pm$0.8}&\textbf{48.6}{\scriptsize$\pm$2.4}&73.9{\scriptsize$\pm$1.1}&91.4{\scriptsize$\pm$0.1}&21.3{\scriptsize$\pm$3.8}&54.8{\scriptsize$\pm$1.0}\\
&&ALL (TTA)&\textbf{82.2}{\scriptsize$\pm$1.3}&40.5{\scriptsize$\pm$4.0}&78.3{\scriptsize$\pm$1.2}&\textbf{81.4}{\scriptsize$\pm$0.1}&\textbf{66.5}{\scriptsize$\pm$0.8}&31.0{\scriptsize$\pm$1.3}&\textbf{61.6}{\scriptsize$\pm$2.3}&\textbf{78.5}{\scriptsize$\pm$0.5}&\textbf{95.4}{\scriptsize$\pm$0.2}&33.7{\scriptsize$\pm$4.5}&64.9{\scriptsize$\pm$1.1}\\
\bottomrule
\end{tabular}}
\end{table*}

\begin{table*}[p]
\centering
\caption{Native multi-temporal architectures, per-class F1 (\%), mean$\pm$std over 3 seeds (17, 42, 127). ALL: a single seasonal image as input; ALL (TTA): all available seasons of each tile as input. Best mean per target in bold. Results for each single input season in the supplementary material.}
\label{tab:app_native_f1}
\setlength{\tabcolsep}{2.5pt}
\renewcommand{\arraystretch}{0.9}
\resizebox{\textwidth}{!}{%
\begin{tabular}{llcccccccccc|c}
\toprule
Model & Target & agric. & bare & broadl. & conif. & grassl. & roads & shrubs & urban & water & wetl. & \textbf{Avg.} \\
\midrule
\multirow{2}{*}{U-TAE}&ALL&51.2{\scriptsize$\pm$4.9}&12.6{\scriptsize$\pm$0.6}&52.5{\scriptsize$\pm$3.8}&73.2{\scriptsize$\pm$1.4}&47.5{\scriptsize$\pm$0.8}&20.6{\scriptsize$\pm$3.0}&32.0{\scriptsize$\pm$1.4}&62.4{\scriptsize$\pm$3.7}&86.3{\scriptsize$\pm$5.8}&10.9{\scriptsize$\pm$1.2}&44.9{\scriptsize$\pm$0.8}\\
&ALL (TTA)&80.8{\scriptsize$\pm$0.9}&29.5{\scriptsize$\pm$4.4}&79.6{\scriptsize$\pm$0.9}&82.0{\scriptsize$\pm$0.5}&67.1{\scriptsize$\pm$0.9}&27.7{\scriptsize$\pm$4.2}&58.0{\scriptsize$\pm$1.4}&74.8{\scriptsize$\pm$1.9}&93.2{\scriptsize$\pm$4.0}&28.6{\scriptsize$\pm$2.4}&62.1{\scriptsize$\pm$0.9}\\
\cmidrule(l){1-13}
\multirow{2}{*}{TSViT}&ALL&64.7{\scriptsize$\pm$1.4}&13.6{\scriptsize$\pm$1.6}&51.2{\scriptsize$\pm$3.5}&53.8{\scriptsize$\pm$3.7}&44.5{\scriptsize$\pm$1.3}&11.8{\scriptsize$\pm$2.1}&28.0{\scriptsize$\pm$2.6}&58.6{\scriptsize$\pm$0.7}&90.6{\scriptsize$\pm$1.0}&6.2{\scriptsize$\pm$3.9}&42.3{\scriptsize$\pm$0.4}\\
&ALL (TTA)&81.6{\scriptsize$\pm$0.7}&36.0{\scriptsize$\pm$1.9}&79.8{\scriptsize$\pm$0.8}&81.8{\scriptsize$\pm$0.4}&65.7{\scriptsize$\pm$0.9}&21.7{\scriptsize$\pm$5.0}&59.4{\scriptsize$\pm$1.1}&73.3{\scriptsize$\pm$0.5}&95.3{\scriptsize$\pm$0.4}&35.6{\scriptsize$\pm$3.3}&63.0{\scriptsize$\pm$1.0}\\
\cmidrule(l){1-13}
\multirow{2}{*}{Galileo-Tiny}&ALL&\textbf{72.7}{\scriptsize$\pm$2.8}&\textbf{24.7}{\scriptsize$\pm$2.6}&\textbf{62.3}{\scriptsize$\pm$2.0}&\textbf{76.2}{\scriptsize$\pm$2.1}&54.5{\scriptsize$\pm$1.7}&\textbf{22.0}{\scriptsize$\pm$2.2}&\textbf{44.5}{\scriptsize$\pm$1.0}&\textbf{70.8}{\scriptsize$\pm$0.8}&\textbf{93.5}{\scriptsize$\pm$0.2}&16.9{\scriptsize$\pm$3.2}&\textbf{53.8}{\scriptsize$\pm$0.6}\\
&ALL (TTA)&\textbf{83.5}{\scriptsize$\pm$0.6}&42.1{\scriptsize$\pm$3.7}&\textbf{80.8}{\scriptsize$\pm$0.1}&\textbf{82.9}{\scriptsize$\pm$0.2}&\textbf{67.9}{\scriptsize$\pm$1.0}&\textbf{28.9}{\scriptsize$\pm$1.4}&\textbf{63.4}{\scriptsize$\pm$1.5}&\textbf{77.8}{\scriptsize$\pm$0.5}&\textbf{95.7}{\scriptsize$\pm$0.2}&\textbf{41.6}{\scriptsize$\pm$2.9}&\textbf{66.4}{\scriptsize$\pm$0.2}\\
\cmidrule(l){1-13}
\multirow{2}{*}{Prithvi-EO-2.0 100M}&ALL&67.0{\scriptsize$\pm$3.1}&14.3{\scriptsize$\pm$1.9}&60.6{\scriptsize$\pm$2.4}&75.8{\scriptsize$\pm$1.9}&55.3{\scriptsize$\pm$1.1}&16.9{\scriptsize$\pm$2.5}&40.8{\scriptsize$\pm$2.6}&60.2{\scriptsize$\pm$1.1}&89.8{\scriptsize$\pm$0.3}&\textbf{19.7}{\scriptsize$\pm$1.4}&50.0{\scriptsize$\pm$1.0}\\
&ALL (TTA)&82.0{\scriptsize$\pm$1.0}&40.9{\scriptsize$\pm$3.1}&80.0{\scriptsize$\pm$0.7}&82.3{\scriptsize$\pm$0.2}&67.8{\scriptsize$\pm$0.3}&21.6{\scriptsize$\pm$3.7}&61.0{\scriptsize$\pm$1.0}&72.9{\scriptsize$\pm$1.6}&\textbf{95.7}{\scriptsize$\pm$0.1}&38.7{\scriptsize$\pm$0.3}&64.3{\scriptsize$\pm$0.6}\\
\cmidrule(l){1-13}
\multirow{2}{*}{Prithvi-EO-2.0 300M}&ALL&67.8{\scriptsize$\pm$2.4}&16.9{\scriptsize$\pm$2.4}&60.3{\scriptsize$\pm$1.4}&76.1{\scriptsize$\pm$1.2}&\textbf{55.5}{\scriptsize$\pm$0.2}&15.9{\scriptsize$\pm$2.3}&42.3{\scriptsize$\pm$0.6}&61.7{\scriptsize$\pm$0.8}&90.1{\scriptsize$\pm$0.4}&18.4{\scriptsize$\pm$3.0}&50.5{\scriptsize$\pm$0.8}\\
&ALL (TTA)&82.2{\scriptsize$\pm$0.8}&\textbf{43.9}{\scriptsize$\pm$6.6}&80.1{\scriptsize$\pm$0.6}&82.2{\scriptsize$\pm$0.3}&67.6{\scriptsize$\pm$0.4}&20.1{\scriptsize$\pm$2.7}&61.5{\scriptsize$\pm$0.8}&74.2{\scriptsize$\pm$0.6}&95.5{\scriptsize$\pm$0.1}&38.8{\scriptsize$\pm$1.7}&64.6{\scriptsize$\pm$0.4}\\
\bottomrule
\end{tabular}}
\end{table*}

\begin{table*}[p]
\centering
\caption{Single-season training, per-class IoU (\%), mean$\pm$std over 3 seeds (17, 42, 127). In-domain: mean over the four models tested on their training season. Cross-season: mean over the twelve pairs with different training and test seasons. Single-season, ALL (TTA): mean over the four models of the seasonal TTA prediction. Season experts: each test image predicted by the model trained on its season. Full results for every training/test pair in the supplementary material.}
\label{tab:app_ss_iou}
\setlength{\tabcolsep}{2.5pt}
\renewcommand{\arraystretch}{0.9}
\resizebox{\textwidth}{!}{%
\begin{tabular}{lllcccccccccc|c}
\toprule
Model & Method & Target & agric. & bare & broadl. & conif. & grassl. & roads & shrubs & urban & water & wetl. & \textbf{Avg.} \\
\midrule
\multirow{4}{*}{\shortstack[l]{ConvNeXt-L\\(UPerNet)}}&In-domain&--&71.5{\scriptsize$\pm$0.2}&23.1{\scriptsize$\pm$0.9}&66.1{\scriptsize$\pm$0.2}&69.7{\scriptsize$\pm$0.1}&49.3{\scriptsize$\pm$0.2}&20.5{\scriptsize$\pm$0.4}&45.1{\scriptsize$\pm$0.5}&64.3{\scriptsize$\pm$0.4}&90.2{\scriptsize$\pm$0.2}&21.9{\scriptsize$\pm$1.5}&52.2{\scriptsize$\pm$0.3}\\
&Cross-season&--&66.4{\scriptsize$\pm$0.5}&12.1{\scriptsize$\pm$1.5}&39.3{\scriptsize$\pm$0.6}&56.3{\scriptsize$\pm$0.4}&35.0{\scriptsize$\pm$0.9}&19.5{\scriptsize$\pm$0.2}&31.9{\scriptsize$\pm$0.8}&60.8{\scriptsize$\pm$0.9}&84.2{\scriptsize$\pm$0.3}&11.5{\scriptsize$\pm$0.6}&41.7{\scriptsize$\pm$0.3}\\
&Single-season&ALL (TTA)&71.5{\scriptsize$\pm$0.2}&15.8{\scriptsize$\pm$1.7}&54.7{\scriptsize$\pm$0.5}&67.4{\scriptsize$\pm$0.4}&45.4{\scriptsize$\pm$0.6}&21.1{\scriptsize$\pm$0.5}&40.6{\scriptsize$\pm$0.6}&65.7{\scriptsize$\pm$0.5}&90.7{\scriptsize$\pm$0.5}&16.9{\scriptsize$\pm$0.8}&49.0{\scriptsize$\pm$0.2}\\
&Season experts&ALL&71.6{\scriptsize$\pm$0.2}&23.6{\scriptsize$\pm$0.6}&66.2{\scriptsize$\pm$0.2}&69.8{\scriptsize$\pm$0.1}&49.4{\scriptsize$\pm$0.2}&20.6{\scriptsize$\pm$0.3}&45.2{\scriptsize$\pm$0.5}&64.3{\scriptsize$\pm$0.4}&90.3{\scriptsize$\pm$0.2}&21.9{\scriptsize$\pm$1.5}&52.3{\scriptsize$\pm$0.2}\\
\midrule
\multirow{4}{*}{\shortstack[l]{SegFormer\\MiT-B5}}&In-domain&--&71.3{\scriptsize$\pm$0.5}&22.9{\scriptsize$\pm$2.1}&66.3{\scriptsize$\pm$0.0}&69.7{\scriptsize$\pm$0.2}&49.9{\scriptsize$\pm$0.5}&19.4{\scriptsize$\pm$0.2}&45.7{\scriptsize$\pm$0.2}&64.1{\scriptsize$\pm$0.5}&90.2{\scriptsize$\pm$0.2}&23.3{\scriptsize$\pm$0.8}&52.3{\scriptsize$\pm$0.3}\\
&Cross-season&--&66.3{\scriptsize$\pm$0.5}&13.3{\scriptsize$\pm$0.6}&41.1{\scriptsize$\pm$1.5}&58.0{\scriptsize$\pm$0.6}&37.0{\scriptsize$\pm$2.0}&18.5{\scriptsize$\pm$0.2}&33.5{\scriptsize$\pm$0.3}&61.0{\scriptsize$\pm$0.8}&84.6{\scriptsize$\pm$0.9}&13.3{\scriptsize$\pm$1.0}&42.7{\scriptsize$\pm$0.2}\\
&Single-season&ALL (TTA)&71.5{\scriptsize$\pm$0.5}&17.1{\scriptsize$\pm$1.5}&56.5{\scriptsize$\pm$1.3}&67.8{\scriptsize$\pm$0.1}&47.2{\scriptsize$\pm$2.2}&20.0{\scriptsize$\pm$0.3}&41.7{\scriptsize$\pm$0.9}&65.3{\scriptsize$\pm$0.6}&91.0{\scriptsize$\pm$0.3}&20.2{\scriptsize$\pm$1.1}&49.8{\scriptsize$\pm$0.3}\\
&Season experts&ALL&71.4{\scriptsize$\pm$0.5}&23.0{\scriptsize$\pm$2.1}&66.4{\scriptsize$\pm$0.0}&69.8{\scriptsize$\pm$0.2}&50.0{\scriptsize$\pm$0.5}&19.6{\scriptsize$\pm$0.2}&45.8{\scriptsize$\pm$0.2}&64.1{\scriptsize$\pm$0.5}&90.3{\scriptsize$\pm$0.2}&23.4{\scriptsize$\pm$0.8}&52.4{\scriptsize$\pm$0.3}\\
\midrule
\multirow{4}{*}{\shortstack[l]{ResNet-50\\(UPerNet)}}&In-domain&--&68.5{\scriptsize$\pm$1.1}&26.1{\scriptsize$\pm$1.4}&62.6{\scriptsize$\pm$1.4}&67.5{\scriptsize$\pm$0.2}&47.3{\scriptsize$\pm$0.4}&16.5{\scriptsize$\pm$0.3}&43.2{\scriptsize$\pm$0.6}&62.7{\scriptsize$\pm$0.7}&89.2{\scriptsize$\pm$0.3}&22.5{\scriptsize$\pm$2.2}&50.6{\scriptsize$\pm$0.5}\\
&Cross-season&--&60.5{\scriptsize$\pm$2.1}&13.1{\scriptsize$\pm$1.4}&26.6{\scriptsize$\pm$3.1}&48.1{\scriptsize$\pm$2.8}&32.5{\scriptsize$\pm$1.5}&15.1{\scriptsize$\pm$0.4}&27.0{\scriptsize$\pm$1.1}&57.3{\scriptsize$\pm$0.6}&83.1{\scriptsize$\pm$0.4}&10.0{\scriptsize$\pm$0.5}&37.3{\scriptsize$\pm$0.7}\\
&Single-season&ALL (TTA)&67.4{\scriptsize$\pm$1.1}&21.1{\scriptsize$\pm$4.3}&40.3{\scriptsize$\pm$3.0}&62.1{\scriptsize$\pm$2.5}&43.3{\scriptsize$\pm$1.0}&16.7{\scriptsize$\pm$0.4}&34.2{\scriptsize$\pm$1.8}&63.2{\scriptsize$\pm$0.6}&90.1{\scriptsize$\pm$0.1}&17.5{\scriptsize$\pm$1.0}&45.6{\scriptsize$\pm$1.0}\\
&Season experts&ALL&68.6{\scriptsize$\pm$1.1}&26.7{\scriptsize$\pm$1.5}&62.7{\scriptsize$\pm$1.5}&67.6{\scriptsize$\pm$0.2}&47.4{\scriptsize$\pm$0.4}&16.7{\scriptsize$\pm$0.3}&43.2{\scriptsize$\pm$0.9}&62.7{\scriptsize$\pm$0.7}&89.2{\scriptsize$\pm$0.3}&22.5{\scriptsize$\pm$2.3}&50.7{\scriptsize$\pm$0.5}\\
\bottomrule
\end{tabular}}
\end{table*}

\begin{table*}[p]
\centering
\caption{Random season selection (RSS) and SeCo with location and class pairing, per-class IoU (\%), mean$\pm$std over 3 seeds (17, 42, 127). WI and ALL: each seasonal image predicted on its own; ALL (TTA): logits summed over all available seasons of each tile. Best mean per backbone and target in bold. Results on SP, SU, and AU in the supplementary material.}
\label{tab:app_rss_seco_iou}
\setlength{\tabcolsep}{2.5pt}
\renewcommand{\arraystretch}{0.9}
\resizebox{\textwidth}{!}{%
\begin{tabular}{lllcccccccccc|c}
\toprule
Model & Method & Target & agric. & bare & broadl. & conif. & grassl. & roads & shrubs & urban & water & wetl. & \textbf{Avg.} \\
\midrule
\multirow{9}{*}{\shortstack[l]{ConvNeXt-L\\(UPerNet)}}&\multirow{3}{*}{RSS}&WI&69.3{\scriptsize$\pm$2.2}&23.5{\scriptsize$\pm$3.8}&62.9{\scriptsize$\pm$0.7}&67.7{\scriptsize$\pm$0.2}&44.4{\scriptsize$\pm$2.8}&17.8{\scriptsize$\pm$0.5}&41.5{\scriptsize$\pm$1.2}&\textbf{64.1}{\scriptsize$\pm$0.7}&88.2{\scriptsize$\pm$0.3}&22.3{\scriptsize$\pm$0.9}&50.2{\scriptsize$\pm$0.4}\\
&&ALL&71.5{\scriptsize$\pm$0.7}&25.0{\scriptsize$\pm$2.9}&65.3{\scriptsize$\pm$0.6}&69.4{\scriptsize$\pm$0.1}&48.0{\scriptsize$\pm$1.8}&19.3{\scriptsize$\pm$0.9}&45.3{\scriptsize$\pm$0.9}&\textbf{65.6}{\scriptsize$\pm$0.6}&90.2{\scriptsize$\pm$0.2}&21.9{\scriptsize$\pm$1.2}&52.2{\scriptsize$\pm$0.1}\\
&&ALL (TTA)&\textbf{73.7}{\scriptsize$\pm$0.3}&26.5{\scriptsize$\pm$3.6}&67.9{\scriptsize$\pm$0.5}&71.0{\scriptsize$\pm$0.2}&52.3{\scriptsize$\pm$0.6}&19.8{\scriptsize$\pm$1.2}&48.3{\scriptsize$\pm$1.2}&\textbf{67.4}{\scriptsize$\pm$0.5}&91.5{\scriptsize$\pm$0.2}&24.4{\scriptsize$\pm$1.7}&54.3{\scriptsize$\pm$0.2}\\
\cmidrule(l){2-14}
&\multirow{3}{*}{SeCo, location}&WI&70.4{\scriptsize$\pm$0.3}&\textbf{25.1}{\scriptsize$\pm$5.0}&\textbf{64.0}{\scriptsize$\pm$0.1}&\textbf{68.2}{\scriptsize$\pm$0.1}&46.7{\scriptsize$\pm$0.2}&18.9{\scriptsize$\pm$0.4}&\textbf{43.1}{\scriptsize$\pm$0.3}&63.3{\scriptsize$\pm$1.0}&\textbf{89.3}{\scriptsize$\pm$0.7}&23.7{\scriptsize$\pm$1.8}&\textbf{51.3}{\scriptsize$\pm$0.7}\\
&&ALL&71.8{\scriptsize$\pm$0.2}&\textbf{26.1}{\scriptsize$\pm$3.3}&66.1{\scriptsize$\pm$0.0}&\textbf{69.8}{\scriptsize$\pm$0.1}&49.8{\scriptsize$\pm$0.2}&20.2{\scriptsize$\pm$0.4}&\textbf{46.1}{\scriptsize$\pm$0.3}&64.7{\scriptsize$\pm$0.8}&\textbf{90.9}{\scriptsize$\pm$0.6}&23.3{\scriptsize$\pm$0.8}&\textbf{52.9}{\scriptsize$\pm$0.4}\\
&&ALL (TTA)&73.2{\scriptsize$\pm$0.2}&\textbf{27.1}{\scriptsize$\pm$3.4}&68.0{\scriptsize$\pm$0.0}&\textbf{71.2}{\scriptsize$\pm$0.1}&52.7{\scriptsize$\pm$0.3}&20.8{\scriptsize$\pm$0.4}&48.2{\scriptsize$\pm$0.3}&66.5{\scriptsize$\pm$0.7}&\textbf{91.7}{\scriptsize$\pm$0.6}&24.8{\scriptsize$\pm$1.2}&\textbf{54.4}{\scriptsize$\pm$0.3}\\
\cmidrule(l){2-14}
&\multirow{3}{*}{SeCo, class}&WI&\textbf{70.7}{\scriptsize$\pm$0.6}&22.5{\scriptsize$\pm$0.8}&63.9{\scriptsize$\pm$0.2}&\textbf{68.2}{\scriptsize$\pm$0.1}&\textbf{47.1}{\scriptsize$\pm$0.3}&\textbf{19.2}{\scriptsize$\pm$0.4}&42.7{\scriptsize$\pm$0.2}&62.3{\scriptsize$\pm$2.3}&89.0{\scriptsize$\pm$0.5}&\textbf{24.6}{\scriptsize$\pm$2.5}&51.0{\scriptsize$\pm$0.1}\\
&&ALL&\textbf{71.9}{\scriptsize$\pm$0.7}&22.6{\scriptsize$\pm$1.7}&\textbf{66.2}{\scriptsize$\pm$0.1}&\textbf{69.8}{\scriptsize$\pm$0.1}&\textbf{50.0}{\scriptsize$\pm$0.4}&\textbf{20.5}{\scriptsize$\pm$0.5}&\textbf{46.1}{\scriptsize$\pm$0.3}&63.9{\scriptsize$\pm$1.7}&90.7{\scriptsize$\pm$0.4}&\textbf{24.6}{\scriptsize$\pm$1.2}&52.6{\scriptsize$\pm$0.3}\\
&&ALL (TTA)&73.3{\scriptsize$\pm$0.6}&23.7{\scriptsize$\pm$2.3}&\textbf{68.1}{\scriptsize$\pm$0.1}&71.1{\scriptsize$\pm$0.1}&\textbf{52.9}{\scriptsize$\pm$0.4}&\textbf{21.2}{\scriptsize$\pm$0.7}&\textbf{48.5}{\scriptsize$\pm$0.4}&65.7{\scriptsize$\pm$1.6}&91.4{\scriptsize$\pm$0.5}&\textbf{26.3}{\scriptsize$\pm$1.5}&54.2{\scriptsize$\pm$0.3}\\
\midrule
\multirow{9}{*}{\shortstack[l]{SegFormer\\MiT-B5}}&\multirow{3}{*}{RSS}&WI&\textbf{71.1}{\scriptsize$\pm$0.4}&20.9{\scriptsize$\pm$5.9}&63.5{\scriptsize$\pm$0.4}&67.4{\scriptsize$\pm$0.3}&46.7{\scriptsize$\pm$0.6}&16.7{\scriptsize$\pm$1.0}&\textbf{44.3}{\scriptsize$\pm$0.3}&\textbf{63.3}{\scriptsize$\pm$0.8}&87.2{\scriptsize$\pm$0.5}&\textbf{25.1}{\scriptsize$\pm$0.7}&50.6{\scriptsize$\pm$0.7}\\
&&ALL&\textbf{72.7}{\scriptsize$\pm$0.3}&\textbf{25.1}{\scriptsize$\pm$4.2}&65.5{\scriptsize$\pm$0.4}&69.2{\scriptsize$\pm$0.1}&50.3{\scriptsize$\pm$0.6}&18.0{\scriptsize$\pm$0.9}&\textbf{46.8}{\scriptsize$\pm$0.8}&\textbf{64.9}{\scriptsize$\pm$0.8}&90.0{\scriptsize$\pm$0.5}&\textbf{24.0}{\scriptsize$\pm$0.2}&\textbf{52.6}{\scriptsize$\pm$0.4}\\
&&ALL (TTA)&\textbf{74.4}{\scriptsize$\pm$0.3}&\textbf{26.0}{\scriptsize$\pm$4.1}&68.0{\scriptsize$\pm$0.3}&70.8{\scriptsize$\pm$0.2}&\textbf{53.8}{\scriptsize$\pm$0.7}&18.5{\scriptsize$\pm$1.1}&\textbf{49.2}{\scriptsize$\pm$0.9}&\textbf{66.9}{\scriptsize$\pm$0.6}&91.6{\scriptsize$\pm$0.4}&\textbf{26.6}{\scriptsize$\pm$0.5}&\textbf{54.6}{\scriptsize$\pm$0.4}\\
\cmidrule(l){2-14}
&\multirow{3}{*}{SeCo, location}&WI&70.8{\scriptsize$\pm$0.2}&\textbf{21.8}{\scriptsize$\pm$2.7}&63.7{\scriptsize$\pm$0.3}&68.1{\scriptsize$\pm$0.1}&\textbf{47.2}{\scriptsize$\pm$0.8}&18.3{\scriptsize$\pm$0.2}&43.4{\scriptsize$\pm$0.8}&\textbf{63.3}{\scriptsize$\pm$0.2}&87.7{\scriptsize$\pm$0.7}&23.6{\scriptsize$\pm$1.6}&\textbf{50.8}{\scriptsize$\pm$0.3}\\
&&ALL&72.0{\scriptsize$\pm$0.4}&23.5{\scriptsize$\pm$1.0}&65.9{\scriptsize$\pm$0.4}&69.8{\scriptsize$\pm$0.1}&\textbf{50.4}{\scriptsize$\pm$0.3}&19.8{\scriptsize$\pm$0.3}&46.2{\scriptsize$\pm$0.6}&64.6{\scriptsize$\pm$0.3}&90.4{\scriptsize$\pm$0.2}&23.5{\scriptsize$\pm$1.0}&\textbf{52.6}{\scriptsize$\pm$0.2}\\
&&ALL (TTA)&73.5{\scriptsize$\pm$0.4}&24.5{\scriptsize$\pm$1.5}&67.7{\scriptsize$\pm$0.5}&71.1{\scriptsize$\pm$0.2}&53.4{\scriptsize$\pm$0.3}&20.4{\scriptsize$\pm$0.4}&48.3{\scriptsize$\pm$0.6}&66.4{\scriptsize$\pm$0.2}&91.5{\scriptsize$\pm$0.2}&25.2{\scriptsize$\pm$0.9}&54.2{\scriptsize$\pm$0.2}\\
\cmidrule(l){2-14}
&\multirow{3}{*}{SeCo, class}&WI&70.3{\scriptsize$\pm$0.5}&19.3{\scriptsize$\pm$3.6}&\textbf{64.2}{\scriptsize$\pm$0.3}&\textbf{68.3}{\scriptsize$\pm$0.1}&47.1{\scriptsize$\pm$0.5}&\textbf{18.4}{\scriptsize$\pm$0.3}&43.4{\scriptsize$\pm$0.3}&62.8{\scriptsize$\pm$0.8}&\textbf{88.2}{\scriptsize$\pm$0.9}&23.5{\scriptsize$\pm$0.6}&50.6{\scriptsize$\pm$0.2}\\
&&ALL&71.4{\scriptsize$\pm$0.3}&21.8{\scriptsize$\pm$3.2}&\textbf{66.4}{\scriptsize$\pm$0.2}&\textbf{69.9}{\scriptsize$\pm$0.1}&49.9{\scriptsize$\pm$0.5}&\textbf{19.9}{\scriptsize$\pm$0.4}&46.2{\scriptsize$\pm$0.3}&64.1{\scriptsize$\pm$0.9}&\textbf{90.7}{\scriptsize$\pm$0.5}&23.3{\scriptsize$\pm$1.0}&52.4{\scriptsize$\pm$0.3}\\
&&ALL (TTA)&72.9{\scriptsize$\pm$0.2}&22.5{\scriptsize$\pm$4.1}&\textbf{68.3}{\scriptsize$\pm$0.4}&\textbf{71.2}{\scriptsize$\pm$0.2}&53.0{\scriptsize$\pm$0.4}&\textbf{20.7}{\scriptsize$\pm$0.6}&48.3{\scriptsize$\pm$0.4}&65.9{\scriptsize$\pm$0.9}&\textbf{91.9}{\scriptsize$\pm$0.5}&25.1{\scriptsize$\pm$1.1}&54.0{\scriptsize$\pm$0.4}\\
\midrule
\multirow{9}{*}{\shortstack[l]{ResNet-50\\(UPerNet)}}&\multirow{3}{*}{RSS}&WI&65.6{\scriptsize$\pm$0.8}&17.1{\scriptsize$\pm$3.2}&56.4{\scriptsize$\pm$2.2}&61.6{\scriptsize$\pm$2.9}&41.6{\scriptsize$\pm$1.7}&13.2{\scriptsize$\pm$0.9}&38.0{\scriptsize$\pm$2.2}&59.9{\scriptsize$\pm$0.2}&81.3{\scriptsize$\pm$2.9}&18.0{\scriptsize$\pm$1.2}&45.3{\scriptsize$\pm$1.0}\\
&&ALL&68.3{\scriptsize$\pm$0.2}&22.5{\scriptsize$\pm$2.2}&59.8{\scriptsize$\pm$1.4}&65.3{\scriptsize$\pm$1.3}&46.3{\scriptsize$\pm$1.2}&14.3{\scriptsize$\pm$0.7}&41.7{\scriptsize$\pm$2.4}&62.2{\scriptsize$\pm$0.1}&87.0{\scriptsize$\pm$1.6}&18.7{\scriptsize$\pm$1.1}&48.6{\scriptsize$\pm$0.3}\\
&&ALL (TTA)&70.7{\scriptsize$\pm$0.3}&\textbf{24.9}{\scriptsize$\pm$3.9}&63.1{\scriptsize$\pm$1.4}&67.6{\scriptsize$\pm$1.2}&50.7{\scriptsize$\pm$1.1}&14.8{\scriptsize$\pm$0.8}&44.6{\scriptsize$\pm$2.1}&64.5{\scriptsize$\pm$0.1}&90.2{\scriptsize$\pm$1.5}&23.3{\scriptsize$\pm$1.0}&51.4{\scriptsize$\pm$0.6}\\
\cmidrule(l){2-14}
&\multirow{3}{*}{SeCo, location}&WI&67.3{\scriptsize$\pm$0.8}&\textbf{20.8}{\scriptsize$\pm$6.3}&\textbf{57.6}{\scriptsize$\pm$0.9}&64.1{\scriptsize$\pm$1.5}&43.0{\scriptsize$\pm$0.8}&15.2{\scriptsize$\pm$0.5}&\textbf{39.0}{\scriptsize$\pm$1.1}&60.5{\scriptsize$\pm$0.9}&86.1{\scriptsize$\pm$0.7}&\textbf{19.2}{\scriptsize$\pm$1.2}&\textbf{47.3}{\scriptsize$\pm$0.5}\\
&&ALL&69.9{\scriptsize$\pm$1.1}&\textbf{26.3}{\scriptsize$\pm$4.5}&\textbf{61.6}{\scriptsize$\pm$0.3}&67.2{\scriptsize$\pm$0.3}&47.4{\scriptsize$\pm$0.3}&16.4{\scriptsize$\pm$0.4}&\textbf{43.5}{\scriptsize$\pm$0.7}&62.6{\scriptsize$\pm$0.2}&88.9{\scriptsize$\pm$0.4}&\textbf{21.7}{\scriptsize$\pm$1.8}&\textbf{50.5}{\scriptsize$\pm$0.5}\\
&&ALL (TTA)&71.6{\scriptsize$\pm$1.0}&24.6{\scriptsize$\pm$4.1}&65.0{\scriptsize$\pm$0.4}&\textbf{69.3}{\scriptsize$\pm$0.3}&51.0{\scriptsize$\pm$0.2}&17.0{\scriptsize$\pm$0.5}&\textbf{46.4}{\scriptsize$\pm$0.6}&64.7{\scriptsize$\pm$0.1}&90.6{\scriptsize$\pm$0.2}&\textbf{24.1}{\scriptsize$\pm$2.0}&\textbf{52.4}{\scriptsize$\pm$0.5}\\
\cmidrule(l){2-14}
&\multirow{3}{*}{SeCo, class}&WI&\textbf{68.2}{\scriptsize$\pm$1.2}&15.2{\scriptsize$\pm$1.8}&56.8{\scriptsize$\pm$2.4}&\textbf{64.5}{\scriptsize$\pm$1.3}&\textbf{43.3}{\scriptsize$\pm$0.6}&\textbf{15.8}{\scriptsize$\pm$0.4}&37.2{\scriptsize$\pm$1.8}&\textbf{60.7}{\scriptsize$\pm$0.7}&\textbf{86.9}{\scriptsize$\pm$1.2}&16.7{\scriptsize$\pm$4.3}&46.5{\scriptsize$\pm$0.8}\\
&&ALL&\textbf{70.3}{\scriptsize$\pm$0.9}&20.4{\scriptsize$\pm$1.0}&61.5{\scriptsize$\pm$1.0}&\textbf{67.3}{\scriptsize$\pm$0.4}&\textbf{47.7}{\scriptsize$\pm$0.7}&\textbf{17.0}{\scriptsize$\pm$0.4}&42.9{\scriptsize$\pm$0.7}&\textbf{62.7}{\scriptsize$\pm$0.2}&\textbf{89.4}{\scriptsize$\pm$0.5}&19.8{\scriptsize$\pm$3.7}&49.9{\scriptsize$\pm$0.3}\\
&&ALL (TTA)&\textbf{72.1}{\scriptsize$\pm$0.7}&19.6{\scriptsize$\pm$1.8}&\textbf{65.1}{\scriptsize$\pm$0.7}&\textbf{69.3}{\scriptsize$\pm$0.2}&\textbf{51.6}{\scriptsize$\pm$0.5}&\textbf{17.7}{\scriptsize$\pm$0.4}&46.2{\scriptsize$\pm$0.4}&\textbf{64.8}{\scriptsize$\pm$0.4}&\textbf{90.9}{\scriptsize$\pm$0.3}&21.4{\scriptsize$\pm$4.3}&51.9{\scriptsize$\pm$0.5}\\
\bottomrule
\end{tabular}}
\end{table*}

\begin{table*}[p]
\centering
\caption{Multi-temporal fusion, per-class IoU (\%), mean$\pm$std over 3 seeds (17, 42, 127). ALL: a single seasonal image as input; ALL (TTA): fused prediction from all available seasons of each tile. Best mean per backbone and target in bold. Results for each single input season in the supplementary material.}
\label{tab:app_mt_iou}
\setlength{\tabcolsep}{2.5pt}
\renewcommand{\arraystretch}{0.9}
\resizebox{\textwidth}{!}{%
\begin{tabular}{lllcccccccccc|c}
\toprule
Model & Method & Target & agric. & bare & broadl. & conif. & grassl. & roads & shrubs & urban & water & wetl. & \textbf{Avg.} \\
\midrule
\multirow{10}{*}{\shortstack[l]{ConvNeXt-L\\(UPerNet)}}&\multirow{2}{*}{Early fusion}&ALL&60.1{\scriptsize$\pm$1.6}&13.0{\scriptsize$\pm$1.7}&46.0{\scriptsize$\pm$5.0}&58.8{\scriptsize$\pm$1.4}&34.1{\scriptsize$\pm$1.8}&17.4{\scriptsize$\pm$0.7}&27.6{\scriptsize$\pm$1.2}&56.1{\scriptsize$\pm$3.3}&85.3{\scriptsize$\pm$1.1}&8.5{\scriptsize$\pm$1.0}&40.7{\scriptsize$\pm$0.6}\\
&&ALL (TTA)&71.6{\scriptsize$\pm$0.3}&24.7{\scriptsize$\pm$0.6}&68.3{\scriptsize$\pm$0.1}&71.2{\scriptsize$\pm$0.1}&51.5{\scriptsize$\pm$0.6}&21.5{\scriptsize$\pm$0.9}&46.7{\scriptsize$\pm$0.7}&63.1{\scriptsize$\pm$3.5}&91.8{\scriptsize$\pm$0.0}&23.8{\scriptsize$\pm$1.0}&53.4{\scriptsize$\pm$0.2}\\
\cmidrule(l){2-14}
&\multirow{2}{*}{\shortstack[l]{Early fusion +\\ season dropout}}&ALL&\textbf{70.2}{\scriptsize$\pm$0.6}&\textbf{26.9}{\scriptsize$\pm$1.1}&\textbf{63.9}{\scriptsize$\pm$0.4}&\textbf{68.3}{\scriptsize$\pm$0.4}&\textbf{48.9}{\scriptsize$\pm$0.5}&\textbf{19.6}{\scriptsize$\pm$1.1}&\textbf{44.2}{\scriptsize$\pm$0.4}&\textbf{61.6}{\scriptsize$\pm$0.8}&\textbf{88.3}{\scriptsize$\pm$1.2}&\textbf{19.4}{\scriptsize$\pm$1.0}&\textbf{51.1}{\scriptsize$\pm$0.2}\\
&&ALL (TTA)&72.4{\scriptsize$\pm$0.1}&\textbf{29.9}{\scriptsize$\pm$2.1}&67.8{\scriptsize$\pm$0.2}&70.8{\scriptsize$\pm$0.1}&\textbf{53.1}{\scriptsize$\pm$0.2}&20.9{\scriptsize$\pm$1.0}&\textbf{47.4}{\scriptsize$\pm$0.2}&64.1{\scriptsize$\pm$1.3}&91.0{\scriptsize$\pm$0.8}&\textbf{24.6}{\scriptsize$\pm$1.0}&\textbf{54.2}{\scriptsize$\pm$0.1}\\
\cmidrule(l){2-14}
&\multirow{2}{*}{\shortstack[l]{Late fusion,\\ logits mean pool.}}&ALL&65.0{\scriptsize$\pm$0.8}&20.4{\scriptsize$\pm$0.2}&59.5{\scriptsize$\pm$0.7}&64.8{\scriptsize$\pm$0.4}&42.3{\scriptsize$\pm$0.5}&19.3{\scriptsize$\pm$0.4}&36.7{\scriptsize$\pm$1.1}&60.3{\scriptsize$\pm$1.3}&86.9{\scriptsize$\pm$0.6}&15.6{\scriptsize$\pm$0.2}&47.1{\scriptsize$\pm$0.2}\\
&&ALL (TTA)&71.7{\scriptsize$\pm$0.6}&23.3{\scriptsize$\pm$2.9}&\textbf{68.6}{\scriptsize$\pm$0.4}&71.5{\scriptsize$\pm$0.1}&51.2{\scriptsize$\pm$0.3}&22.2{\scriptsize$\pm$0.7}&46.8{\scriptsize$\pm$0.3}&\textbf{66.2}{\scriptsize$\pm$0.9}&\textbf{92.1}{\scriptsize$\pm$0.1}&22.5{\scriptsize$\pm$1.1}&53.6{\scriptsize$\pm$0.3}\\
\cmidrule(l){2-14}
&\multirow{2}{*}{\shortstack[l]{Late fusion,\\ feature mean pool.}}&ALL&65.9{\scriptsize$\pm$1.5}&21.5{\scriptsize$\pm$2.5}&59.7{\scriptsize$\pm$0.4}&65.0{\scriptsize$\pm$0.5}&43.5{\scriptsize$\pm$0.8}&\textbf{19.6}{\scriptsize$\pm$0.2}&37.4{\scriptsize$\pm$0.8}&59.1{\scriptsize$\pm$1.3}&86.9{\scriptsize$\pm$1.4}&14.9{\scriptsize$\pm$0.3}&47.4{\scriptsize$\pm$0.5}\\
&&ALL (TTA)&\textbf{72.7}{\scriptsize$\pm$0.7}&24.4{\scriptsize$\pm$3.2}&68.5{\scriptsize$\pm$0.1}&\textbf{71.6}{\scriptsize$\pm$0.2}&52.5{\scriptsize$\pm$0.4}&\textbf{22.9}{\scriptsize$\pm$0.6}&47.3{\scriptsize$\pm$0.3}&65.2{\scriptsize$\pm$1.0}&\textbf{92.1}{\scriptsize$\pm$0.4}&21.6{\scriptsize$\pm$0.5}&53.9{\scriptsize$\pm$0.3}\\
\cmidrule(l){2-14}
&\multirow{2}{*}{\shortstack[l]{Late fusion,\\ feature attn. pool.}}&ALL&66.2{\scriptsize$\pm$0.8}&19.1{\scriptsize$\pm$2.4}&58.3{\scriptsize$\pm$1.9}&65.3{\scriptsize$\pm$0.4}&43.3{\scriptsize$\pm$0.7}&19.2{\scriptsize$\pm$0.4}&36.3{\scriptsize$\pm$0.4}&59.3{\scriptsize$\pm$0.3}&84.7{\scriptsize$\pm$1.1}&16.0{\scriptsize$\pm$0.6}&46.8{\scriptsize$\pm$0.5}\\
&&ALL (TTA)&\textbf{72.7}{\scriptsize$\pm$0.7}&27.4{\scriptsize$\pm$3.7}&68.5{\scriptsize$\pm$0.1}&\textbf{71.6}{\scriptsize$\pm$0.2}&51.8{\scriptsize$\pm$0.5}&22.5{\scriptsize$\pm$0.4}&47.3{\scriptsize$\pm$0.2}&65.7{\scriptsize$\pm$0.2}&91.7{\scriptsize$\pm$0.3}&22.8{\scriptsize$\pm$0.6}&\textbf{54.2}{\scriptsize$\pm$0.5}\\
\midrule
\multirow{10}{*}{\shortstack[l]{SegFormer\\MiT-B5}}&\multirow{2}{*}{Early fusion}&ALL&57.8{\scriptsize$\pm$0.4}&14.0{\scriptsize$\pm$2.6}&43.6{\scriptsize$\pm$5.1}&51.8{\scriptsize$\pm$2.6}&33.2{\scriptsize$\pm$1.6}&15.0{\scriptsize$\pm$0.9}&22.4{\scriptsize$\pm$6.0}&52.0{\scriptsize$\pm$2.6}&84.3{\scriptsize$\pm$2.8}&8.0{\scriptsize$\pm$0.6}&38.2{\scriptsize$\pm$1.6}\\
&&ALL (TTA)&72.0{\scriptsize$\pm$0.8}&29.6{\scriptsize$\pm$1.1}&68.0{\scriptsize$\pm$0.2}&70.5{\scriptsize$\pm$0.2}&52.8{\scriptsize$\pm$0.7}&19.9{\scriptsize$\pm$1.1}&47.3{\scriptsize$\pm$0.8}&63.0{\scriptsize$\pm$1.6}&\textbf{92.1}{\scriptsize$\pm$0.2}&24.0{\scriptsize$\pm$1.1}&53.9{\scriptsize$\pm$0.2}\\
\cmidrule(l){2-14}
&\multirow{2}{*}{\shortstack[l]{Early fusion +\\ season dropout}}&ALL&\textbf{68.7}{\scriptsize$\pm$1.1}&\textbf{24.7}{\scriptsize$\pm$3.9}&\textbf{62.1}{\scriptsize$\pm$0.4}&\textbf{67.4}{\scriptsize$\pm$0.5}&\textbf{46.6}{\scriptsize$\pm$0.9}&16.8{\scriptsize$\pm$0.3}&\textbf{41.9}{\scriptsize$\pm$0.9}&\textbf{60.2}{\scriptsize$\pm$1.1}&86.3{\scriptsize$\pm$2.3}&\textbf{20.0}{\scriptsize$\pm$1.1}&\textbf{49.5}{\scriptsize$\pm$0.2}\\
&&ALL (TTA)&72.0{\scriptsize$\pm$0.5}&30.7{\scriptsize$\pm$3.2}&67.4{\scriptsize$\pm$0.4}&70.6{\scriptsize$\pm$0.3}&52.7{\scriptsize$\pm$0.4}&18.7{\scriptsize$\pm$0.3}&46.4{\scriptsize$\pm$0.8}&64.0{\scriptsize$\pm$0.6}&90.9{\scriptsize$\pm$1.3}&\textbf{27.0}{\scriptsize$\pm$1.8}&54.0{\scriptsize$\pm$0.4}\\
\cmidrule(l){2-14}
&\multirow{2}{*}{\shortstack[l]{Late fusion,\\ logits mean pool.}}&ALL&67.6{\scriptsize$\pm$1.3}&21.5{\scriptsize$\pm$1.5}&60.5{\scriptsize$\pm$0.3}&66.2{\scriptsize$\pm$0.3}&45.8{\scriptsize$\pm$0.0}&18.9{\scriptsize$\pm$0.8}&38.5{\scriptsize$\pm$1.4}&59.2{\scriptsize$\pm$1.6}&\textbf{86.7}{\scriptsize$\pm$0.4}&16.5{\scriptsize$\pm$1.3}&48.1{\scriptsize$\pm$0.2}\\
&&ALL (TTA)&\textbf{73.1}{\scriptsize$\pm$0.7}&\textbf{31.9}{\scriptsize$\pm$1.5}&68.6{\scriptsize$\pm$0.8}&71.6{\scriptsize$\pm$0.4}&\textbf{53.9}{\scriptsize$\pm$0.3}&\textbf{21.6}{\scriptsize$\pm$1.1}&47.5{\scriptsize$\pm$1.4}&65.1{\scriptsize$\pm$1.1}&91.9{\scriptsize$\pm$0.3}&23.4{\scriptsize$\pm$3.0}&\textbf{54.9}{\scriptsize$\pm$0.3}\\
\cmidrule(l){2-14}
&\multirow{2}{*}{\shortstack[l]{Late fusion,\\ feature mean pool.}}&ALL&67.2{\scriptsize$\pm$0.8}&21.8{\scriptsize$\pm$0.8}&60.3{\scriptsize$\pm$0.9}&65.9{\scriptsize$\pm$0.5}&45.5{\scriptsize$\pm$0.3}&18.7{\scriptsize$\pm$0.5}&38.9{\scriptsize$\pm$0.3}&58.6{\scriptsize$\pm$1.7}&86.4{\scriptsize$\pm$0.8}&16.8{\scriptsize$\pm$0.5}&48.0{\scriptsize$\pm$0.2}\\
&&ALL (TTA)&72.8{\scriptsize$\pm$0.4}&31.1{\scriptsize$\pm$2.1}&68.8{\scriptsize$\pm$0.1}&71.6{\scriptsize$\pm$0.0}&53.5{\scriptsize$\pm$0.3}&21.5{\scriptsize$\pm$0.4}&47.9{\scriptsize$\pm$0.7}&64.6{\scriptsize$\pm$1.3}&91.9{\scriptsize$\pm$0.3}&25.0{\scriptsize$\pm$2.1}&\textbf{54.9}{\scriptsize$\pm$0.1}\\
\cmidrule(l){2-14}
&\multirow{2}{*}{\shortstack[l]{Late fusion,\\ feature attn. pool.}}&ALL&66.5{\scriptsize$\pm$1.1}&15.1{\scriptsize$\pm$1.6}&60.2{\scriptsize$\pm$0.6}&66.2{\scriptsize$\pm$0.6}&45.8{\scriptsize$\pm$0.4}&\textbf{19.1}{\scriptsize$\pm$0.4}&38.7{\scriptsize$\pm$1.0}&59.9{\scriptsize$\pm$1.2}&85.6{\scriptsize$\pm$0.7}&17.7{\scriptsize$\pm$0.6}&47.5{\scriptsize$\pm$0.1}\\
&&ALL (TTA)&72.4{\scriptsize$\pm$0.8}&29.2{\scriptsize$\pm$0.9}&\textbf{69.0}{\scriptsize$\pm$0.2}&\textbf{71.8}{\scriptsize$\pm$0.0}&53.3{\scriptsize$\pm$0.5}&\textbf{21.6}{\scriptsize$\pm$0.8}&\textbf{48.0}{\scriptsize$\pm$0.9}&\textbf{65.6}{\scriptsize$\pm$0.7}&\textbf{92.1}{\scriptsize$\pm$0.3}&25.1{\scriptsize$\pm$1.5}&54.8{\scriptsize$\pm$0.4}\\
\midrule
\multirow{10}{*}{\shortstack[l]{ResNet-50\\(UPerNet)}}&\multirow{2}{*}{Early fusion}&ALL&18.8{\scriptsize$\pm$10.6}&4.7{\scriptsize$\pm$2.4}&22.7{\scriptsize$\pm$2.1}&19.7{\scriptsize$\pm$6.9}&20.0{\scriptsize$\pm$2.1}&6.6{\scriptsize$\pm$0.4}&10.6{\scriptsize$\pm$0.8}&23.4{\scriptsize$\pm$4.3}&34.8{\scriptsize$\pm$7.4}&1.1{\scriptsize$\pm$0.3}&16.3{\scriptsize$\pm$0.6}\\
&&ALL (TTA)&66.3{\scriptsize$\pm$0.2}&21.4{\scriptsize$\pm$4.3}&64.0{\scriptsize$\pm$0.2}&66.3{\scriptsize$\pm$0.3}&47.9{\scriptsize$\pm$0.3}&16.3{\scriptsize$\pm$0.5}&39.1{\scriptsize$\pm$1.1}&60.5{\scriptsize$\pm$1.9}&86.5{\scriptsize$\pm$4.0}&20.5{\scriptsize$\pm$4.9}&48.9{\scriptsize$\pm$1.4}\\
\cmidrule(l){2-14}
&\multirow{2}{*}{\shortstack[l]{Early fusion +\\ season dropout}}&ALL&43.8{\scriptsize$\pm$7.5}&8.5{\scriptsize$\pm$2.3}&41.4{\scriptsize$\pm$5.0}&44.7{\scriptsize$\pm$3.4}&32.0{\scriptsize$\pm$1.4}&9.4{\scriptsize$\pm$0.6}&21.8{\scriptsize$\pm$2.0}&48.2{\scriptsize$\pm$1.1}&55.7{\scriptsize$\pm$13.5}&8.1{\scriptsize$\pm$0.6}&31.4{\scriptsize$\pm$2.8}\\
&&ALL (TTA)&62.8{\scriptsize$\pm$3.6}&20.3{\scriptsize$\pm$8.0}&62.9{\scriptsize$\pm$0.7}&66.2{\scriptsize$\pm$0.0}&48.7{\scriptsize$\pm$0.7}&14.7{\scriptsize$\pm$1.2}&37.9{\scriptsize$\pm$3.7}&59.9{\scriptsize$\pm$2.0}&89.6{\scriptsize$\pm$0.6}&18.4{\scriptsize$\pm$2.1}&48.2{\scriptsize$\pm$1.9}\\
\cmidrule(l){2-14}
&\multirow{2}{*}{\shortstack[l]{Late fusion,\\ logits mean pool.}}&ALL&61.1{\scriptsize$\pm$2.4}&15.4{\scriptsize$\pm$2.0}&47.2{\scriptsize$\pm$1.6}&59.0{\scriptsize$\pm$0.9}&39.6{\scriptsize$\pm$1.1}&\textbf{16.3}{\scriptsize$\pm$0.1}&31.6{\scriptsize$\pm$2.2}&\textbf{58.8}{\scriptsize$\pm$1.1}&84.9{\scriptsize$\pm$0.5}&11.1{\scriptsize$\pm$1.8}&42.5{\scriptsize$\pm$0.2}\\
&&ALL (TTA)&68.8{\scriptsize$\pm$1.7}&\textbf{28.7}{\scriptsize$\pm$4.7}&63.1{\scriptsize$\pm$2.6}&68.6{\scriptsize$\pm$0.4}&49.3{\scriptsize$\pm$0.9}&\textbf{18.5}{\scriptsize$\pm$0.2}&41.6{\scriptsize$\pm$3.0}&64.4{\scriptsize$\pm$0.2}&90.9{\scriptsize$\pm$1.0}&19.8{\scriptsize$\pm$6.4}&51.4{\scriptsize$\pm$1.5}\\
\cmidrule(l){2-14}
&\multirow{2}{*}{\shortstack[l]{Late fusion,\\ feature mean pool.}}&ALL&\textbf{62.1}{\scriptsize$\pm$3.0}&\textbf{16.2}{\scriptsize$\pm$1.1}&\textbf{48.3}{\scriptsize$\pm$1.3}&59.6{\scriptsize$\pm$1.3}&\textbf{39.7}{\scriptsize$\pm$1.4}&16.0{\scriptsize$\pm$0.3}&31.9{\scriptsize$\pm$1.2}&58.3{\scriptsize$\pm$0.6}&\textbf{85.0}{\scriptsize$\pm$0.3}&\textbf{13.2}{\scriptsize$\pm$1.6}&\textbf{43.0}{\scriptsize$\pm$0.5}\\
&&ALL (TTA)&69.4{\scriptsize$\pm$2.9}&27.5{\scriptsize$\pm$2.7}&\textbf{64.6}{\scriptsize$\pm$2.1}&68.5{\scriptsize$\pm$0.6}&49.6{\scriptsize$\pm$0.9}&18.3{\scriptsize$\pm$0.6}&44.0{\scriptsize$\pm$1.0}&64.1{\scriptsize$\pm$0.7}&91.0{\scriptsize$\pm$0.6}&\textbf{21.5}{\scriptsize$\pm$4.1}&\textbf{51.9}{\scriptsize$\pm$0.8}\\
\cmidrule(l){2-14}
&\multirow{2}{*}{\shortstack[l]{Late fusion,\\ feature attn. pool.}}&ALL&61.1{\scriptsize$\pm$2.6}&10.1{\scriptsize$\pm$0.7}&42.7{\scriptsize$\pm$2.4}&\textbf{60.4}{\scriptsize$\pm$1.0}&39.1{\scriptsize$\pm$2.2}&16.0{\scriptsize$\pm$0.5}&\textbf{32.1}{\scriptsize$\pm$2.1}&58.6{\scriptsize$\pm$1.4}&84.1{\scriptsize$\pm$0.2}&12.0{\scriptsize$\pm$2.4}&41.6{\scriptsize$\pm$0.9}\\
&&ALL (TTA)&\textbf{69.8}{\scriptsize$\pm$1.9}&25.4{\scriptsize$\pm$3.1}&64.4{\scriptsize$\pm$1.7}&\textbf{68.7}{\scriptsize$\pm$0.2}&\textbf{49.8}{\scriptsize$\pm$1.0}&18.4{\scriptsize$\pm$0.9}&\textbf{44.5}{\scriptsize$\pm$2.4}&\textbf{64.7}{\scriptsize$\pm$0.6}&\textbf{91.2}{\scriptsize$\pm$0.3}&20.3{\scriptsize$\pm$3.3}&51.7{\scriptsize$\pm$1.0}\\
\bottomrule
\end{tabular}}
\end{table*}

\begin{table*}[p]
\centering
\caption{Native multi-temporal architectures, per-class IoU (\%), mean$\pm$std over 3 seeds (17, 42, 127). ALL: a single seasonal image as input; ALL (TTA): all available seasons of each tile as input. Best mean per target in bold. Results for each single input season in the supplementary material.}
\label{tab:app_native_iou}
\setlength{\tabcolsep}{2.5pt}
\renewcommand{\arraystretch}{0.9}
\resizebox{\textwidth}{!}{%
\begin{tabular}{llcccccccccc|c}
\toprule
Model & Target & agric. & bare & broadl. & conif. & grassl. & roads & shrubs & urban & water & wetl. & \textbf{Avg.} \\
\midrule
\multirow{2}{*}{U-TAE}&ALL&34.5{\scriptsize$\pm$4.4}&6.7{\scriptsize$\pm$0.3}&35.6{\scriptsize$\pm$3.5}&57.8{\scriptsize$\pm$1.7}&31.2{\scriptsize$\pm$0.7}&11.5{\scriptsize$\pm$1.9}&19.0{\scriptsize$\pm$1.0}&45.4{\scriptsize$\pm$3.8}&76.2{\scriptsize$\pm$8.8}&5.8{\scriptsize$\pm$0.7}&32.4{\scriptsize$\pm$0.9}\\
&ALL (TTA)&67.7{\scriptsize$\pm$1.2}&17.4{\scriptsize$\pm$3.0}&66.1{\scriptsize$\pm$1.3}&69.5{\scriptsize$\pm$0.7}&50.5{\scriptsize$\pm$1.0}&16.1{\scriptsize$\pm$2.8}&40.9{\scriptsize$\pm$1.4}&59.8{\scriptsize$\pm$2.4}&87.4{\scriptsize$\pm$6.9}&16.7{\scriptsize$\pm$1.6}&49.2{\scriptsize$\pm$1.0}\\
\cmidrule(l){1-13}
\multirow{2}{*}{TSViT}&ALL&47.8{\scriptsize$\pm$1.5}&7.3{\scriptsize$\pm$0.9}&34.5{\scriptsize$\pm$3.1}&36.8{\scriptsize$\pm$3.4}&28.6{\scriptsize$\pm$1.1}&6.3{\scriptsize$\pm$1.2}&16.3{\scriptsize$\pm$1.8}&41.4{\scriptsize$\pm$0.7}&82.8{\scriptsize$\pm$1.6}&3.2{\scriptsize$\pm$2.1}&30.5{\scriptsize$\pm$0.2}\\
&ALL (TTA)&69.0{\scriptsize$\pm$1.0}&22.0{\scriptsize$\pm$1.4}&66.4{\scriptsize$\pm$1.1}&69.2{\scriptsize$\pm$0.6}&49.0{\scriptsize$\pm$1.0}&12.2{\scriptsize$\pm$3.2}&42.3{\scriptsize$\pm$1.1}&57.9{\scriptsize$\pm$0.6}&91.1{\scriptsize$\pm$0.7}&21.7{\scriptsize$\pm$2.4}&50.1{\scriptsize$\pm$0.8}\\
\cmidrule(l){1-13}
\multirow{2}{*}{Galileo-Tiny}&ALL&\textbf{57.1}{\scriptsize$\pm$3.5}&\textbf{14.1}{\scriptsize$\pm$1.7}&\textbf{45.3}{\scriptsize$\pm$2.2}&\textbf{61.5}{\scriptsize$\pm$2.7}&37.5{\scriptsize$\pm$1.6}&\textbf{12.3}{\scriptsize$\pm$1.4}&\textbf{28.6}{\scriptsize$\pm$0.9}&\textbf{54.8}{\scriptsize$\pm$0.9}&\textbf{87.8}{\scriptsize$\pm$0.4}&9.2{\scriptsize$\pm$1.9}&\textbf{40.8}{\scriptsize$\pm$0.5}\\
&ALL (TTA)&\textbf{71.6}{\scriptsize$\pm$0.9}&26.7{\scriptsize$\pm$3.0}&\textbf{67.7}{\scriptsize$\pm$0.2}&\textbf{70.9}{\scriptsize$\pm$0.3}&\textbf{51.4}{\scriptsize$\pm$1.2}&\textbf{16.9}{\scriptsize$\pm$1.0}&\textbf{46.4}{\scriptsize$\pm$1.6}&\textbf{63.7}{\scriptsize$\pm$0.7}&\textbf{91.7}{\scriptsize$\pm$0.4}&\textbf{26.3}{\scriptsize$\pm$2.3}&\textbf{53.3}{\scriptsize$\pm$0.2}\\
\cmidrule(l){1-13}
\multirow{2}{*}{Prithvi-EO-2.0 100M}&ALL&50.4{\scriptsize$\pm$3.5}&7.7{\scriptsize$\pm$1.1}&43.5{\scriptsize$\pm$2.4}&61.1{\scriptsize$\pm$2.4}&38.2{\scriptsize$\pm$1.0}&9.2{\scriptsize$\pm$1.5}&25.6{\scriptsize$\pm$2.1}&43.1{\scriptsize$\pm$1.2}&81.4{\scriptsize$\pm$0.5}&\textbf{10.9}{\scriptsize$\pm$0.8}&37.1{\scriptsize$\pm$0.8}\\
&ALL (TTA)&69.4{\scriptsize$\pm$1.5}&25.8{\scriptsize$\pm$2.5}&66.7{\scriptsize$\pm$0.9}&70.0{\scriptsize$\pm$0.2}&51.3{\scriptsize$\pm$0.4}&12.1{\scriptsize$\pm$2.3}&43.9{\scriptsize$\pm$1.0}&57.4{\scriptsize$\pm$2.0}&\textbf{91.7}{\scriptsize$\pm$0.1}&24.0{\scriptsize$\pm$0.3}&51.2{\scriptsize$\pm$0.5}\\
\cmidrule(l){1-13}
\multirow{2}{*}{Prithvi-EO-2.0 300M}&ALL&51.3{\scriptsize$\pm$2.7}&9.3{\scriptsize$\pm$1.4}&43.2{\scriptsize$\pm$1.5}&\textbf{61.5}{\scriptsize$\pm$1.6}&\textbf{38.4}{\scriptsize$\pm$0.2}&8.7{\scriptsize$\pm$1.4}&26.8{\scriptsize$\pm$0.5}&44.7{\scriptsize$\pm$0.9}&82.0{\scriptsize$\pm$0.7}&10.1{\scriptsize$\pm$1.8}&37.6{\scriptsize$\pm$0.7}\\
&ALL (TTA)&69.8{\scriptsize$\pm$1.2}&\textbf{28.3}{\scriptsize$\pm$5.3}&66.7{\scriptsize$\pm$0.9}&69.8{\scriptsize$\pm$0.5}&51.1{\scriptsize$\pm$0.4}&11.2{\scriptsize$\pm$1.7}&44.4{\scriptsize$\pm$0.9}&59.0{\scriptsize$\pm$0.8}&91.4{\scriptsize$\pm$0.3}&24.1{\scriptsize$\pm$1.3}&51.6{\scriptsize$\pm$0.3}\\
\bottomrule
\end{tabular}}
\end{table*}

\flushallfloats

\flushallfloats

\bibliography{references}

\makeatletter
\def\@IEEEBIOskipN{1\baselineskip}
\expandafter\patchcmd\csname\string\IEEEbiography\endcsname{plus 1fil}{plus 2pt}{}{\typeout{WARNING: biography spacing patch failed}}
\makeatother

\begin{IEEEbiography}[{\includegraphics[width=1in,height=1.25in,clip,keepaspectratio]{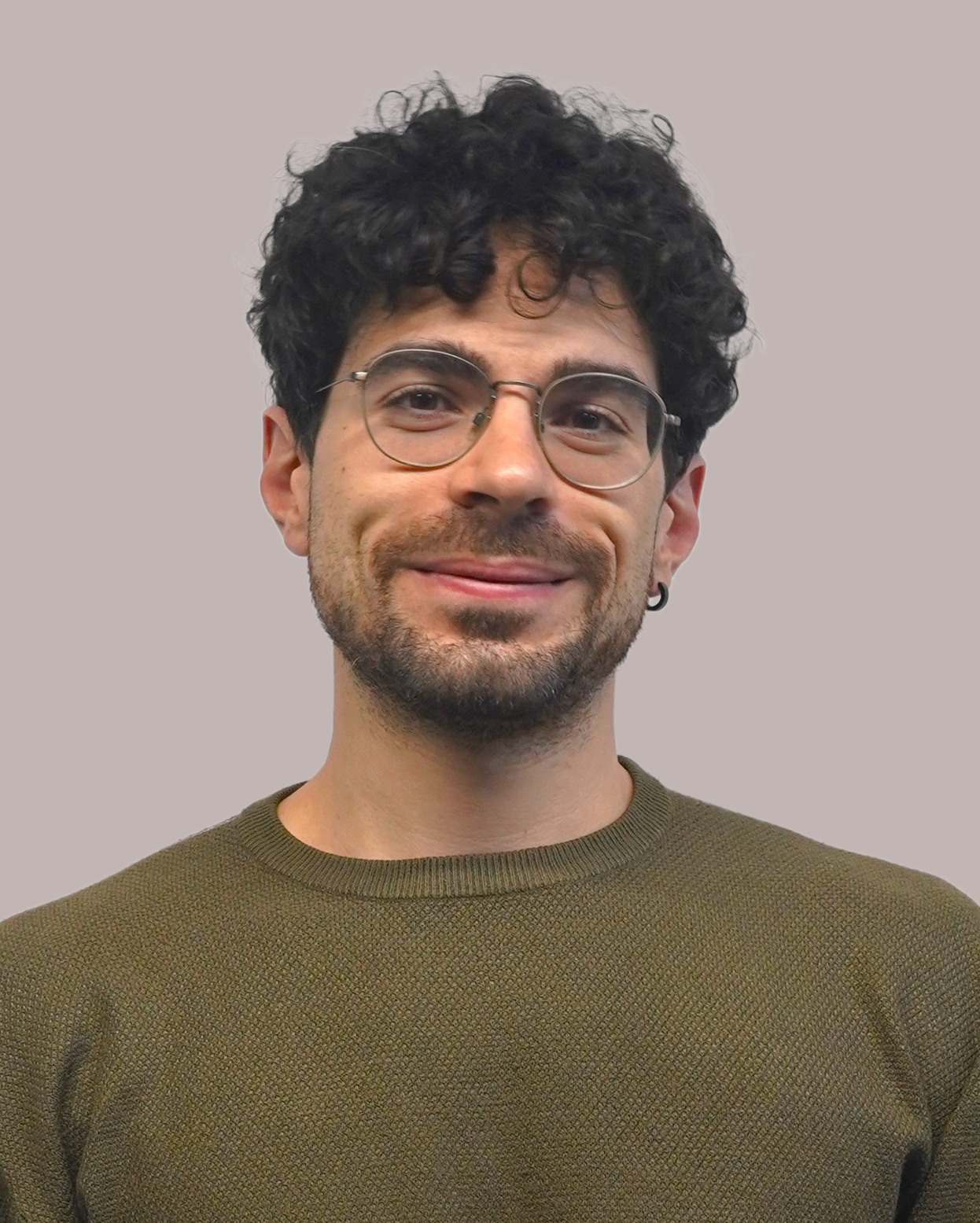}}]{Luca Barco} received the M.Sc. degree in computer engineering from Politecnico di Torino in 2021. Since 2024, he has been pursuing the Ph.D. degree with the Machine Intelligence and Data Science (MINDS) Group at Politecnico di Torino. Since 2022, he has been an AI Applied Researcher with LINKS Foundation. His research interests include computer vision for Earth observation data.
\end{IEEEbiography}

\begin{IEEEbiography}[{\includegraphics[width=1in,height=1.25in,clip,keepaspectratio]{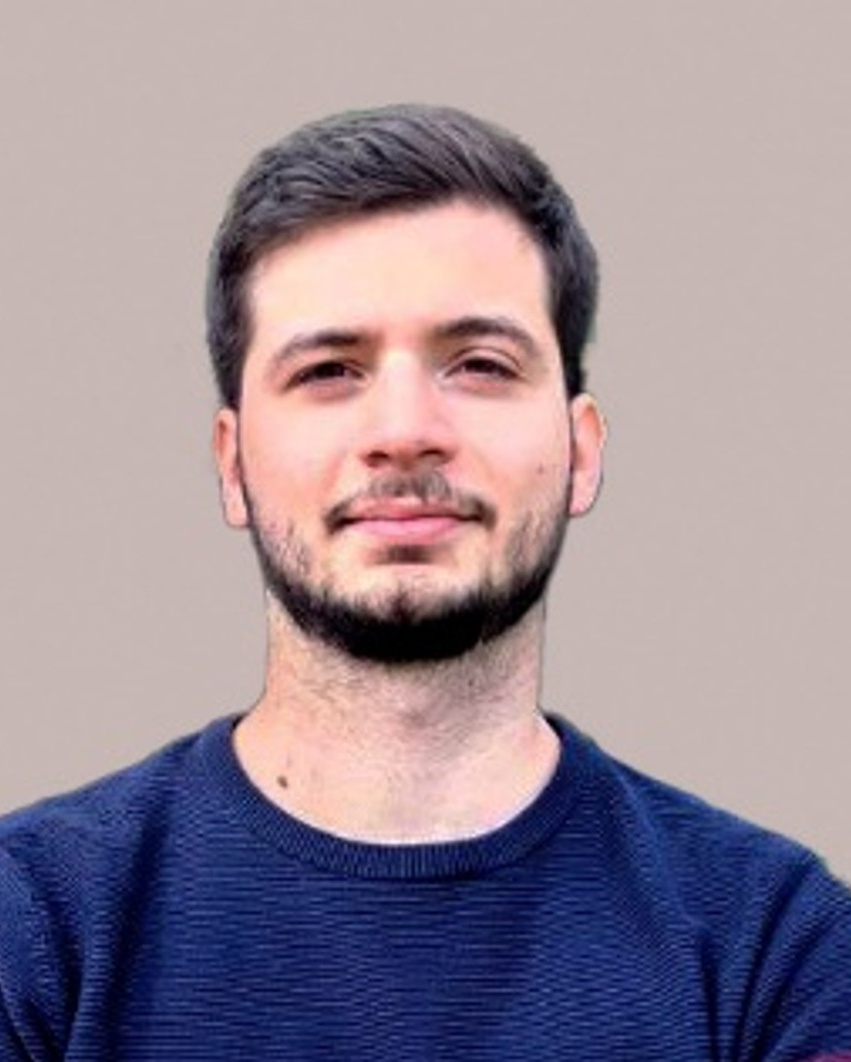}}]{Marco Galatola} received the M.Sc. degree in computer science, with a specialization in artificial intelligence, from the University of Turin in 2022. Until 2026, he was an AI Applied Researcher with LINKS Foundation, and since 2026, he has been a Senior AI Developer with Health Triage. His work covers deep learning solutions for computer vision and energy time-series analysis, developed in EU, national, and ESA-funded projects, and AI solutions for medical applications.
\end{IEEEbiography}

\begin{IEEEbiography}[{\includegraphics[width=1in,height=1.25in,clip,keepaspectratio]{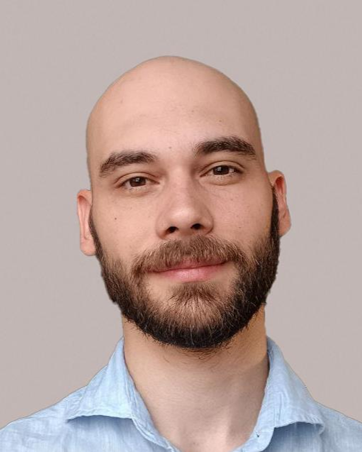}}]{Andrea Bragagnolo} received the Ph.D. degree (cum laude) in computer science from the University of Turin in 2023, with a thesis on deep learning and neural network pruning that received the 2023 con.Scienze award for the best Ph.D. thesis. He is currently a Senior AI Researcher with LINKS Foundation. His work focuses on AI-driven satellite image pipelines for rapid disaster detection and management. He has co-authored several peer-reviewed publications and holds a patent on neural network pruning.
\end{IEEEbiography}

\begin{IEEEbiography}[{\includegraphics[width=1in,height=1.25in,clip,keepaspectratio]{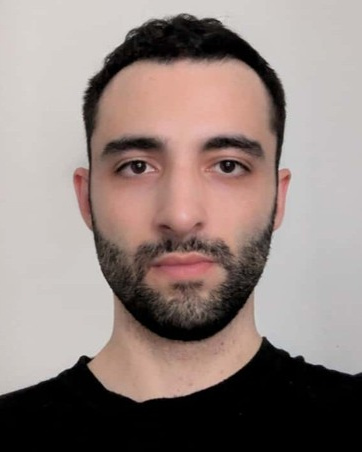}}]{Gaetano Chiriaco} received the M.Sc. degree in data science from the University of Milano-Bicocca. He is currently an AI Research Scientist with LINKS Foundation, Turin. His research interests include computer vision for remote sensing and 3D data, in particular deep learning for the analysis of satellite imagery and LiDAR point clouds, including flood and wildfire mapping from Sentinel and geostationary data.
\end{IEEEbiography}

\begin{IEEEbiography}[{\includegraphics[width=1in,height=1.25in,clip,keepaspectratio]{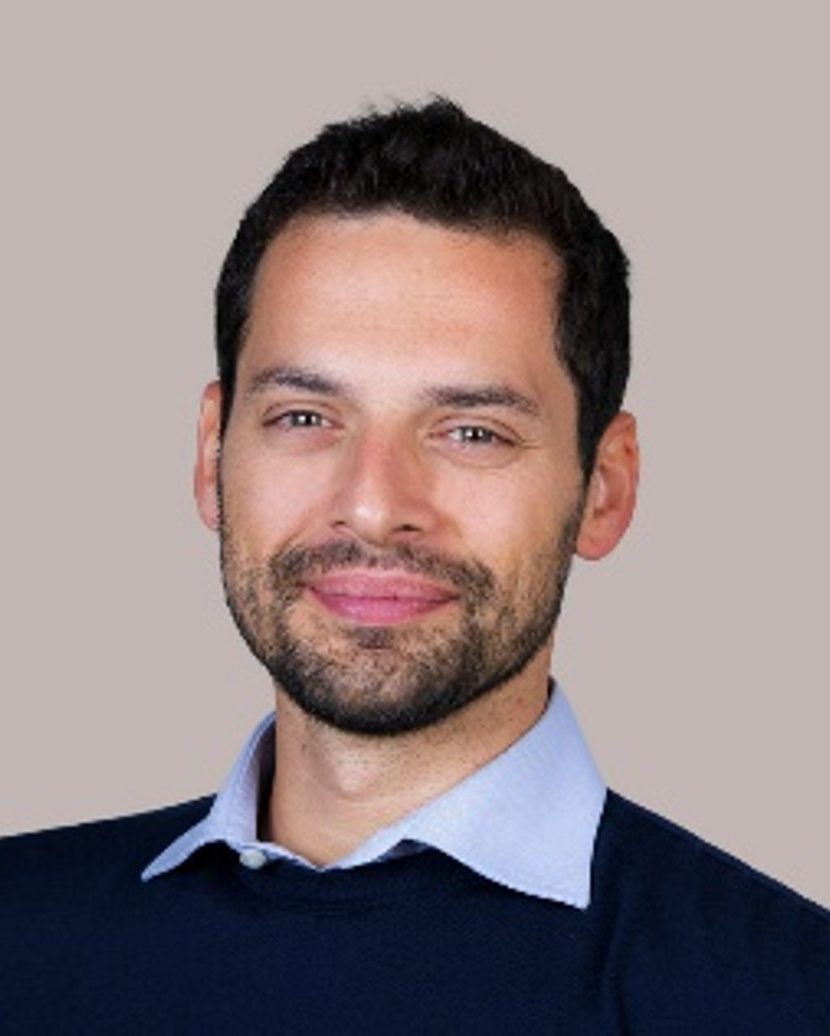}}]{Claudio Rossi} received the M.S. degree in electrical and computer engineering from the University of Illinois at Chicago (UIC) in 2005, also graduating summa cum laude in electronics from Politecnico di Torino, and the Ph.D. degree from Politecnico di Torino in 2014. He worked as a Project Manager with Fiat Group Automobiles (FGA) and, during his Ph.D., as a Research Intern with Telef\'{o}nica I+D. He is currently a Program Manager with LINKS Foundation.
\end{IEEEbiography}

\begin{IEEEbiography}[{\includegraphics[width=1in,height=1.25in,clip,keepaspectratio]{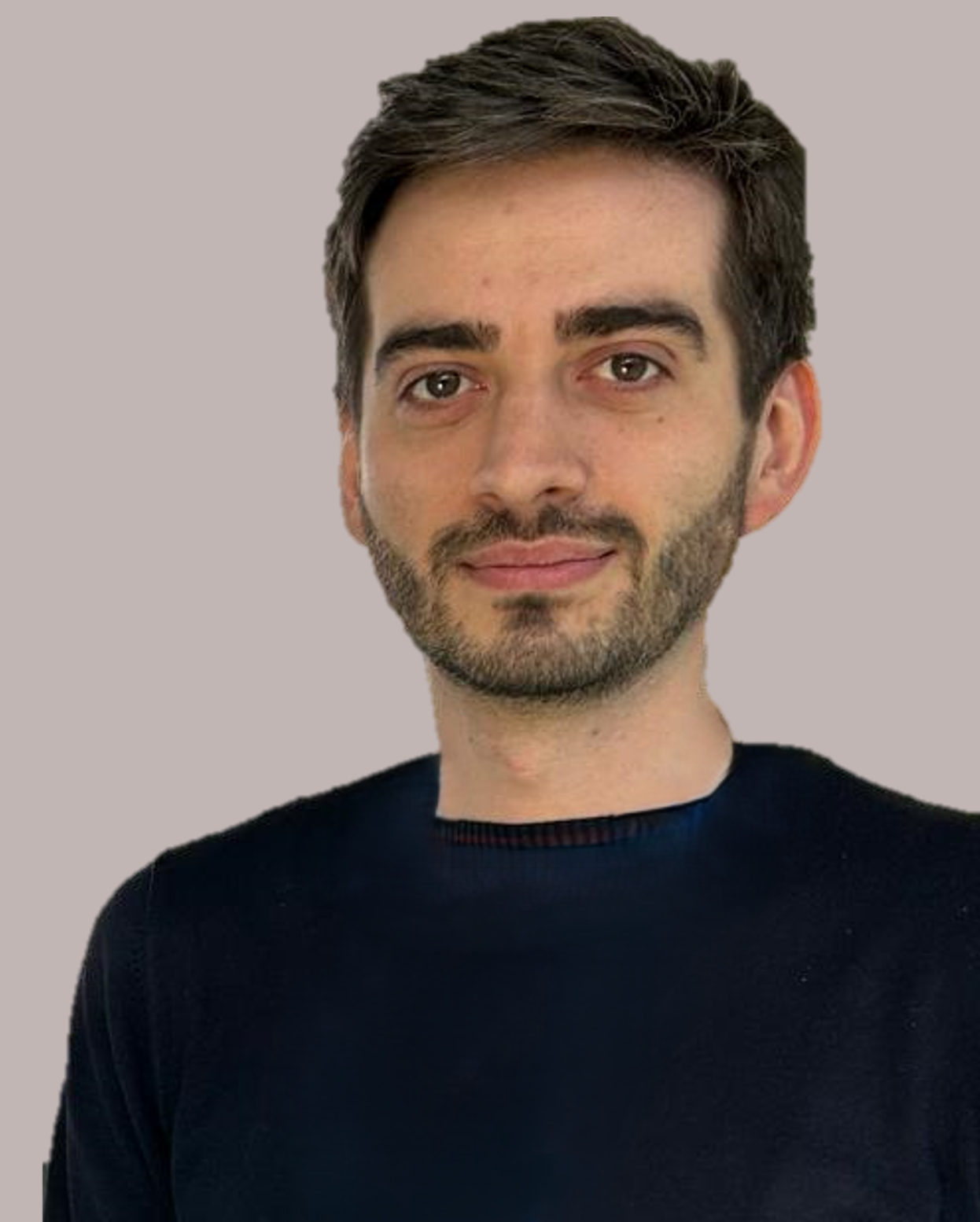}}]{Edoardo Arnaudo} received the M.Sc. degree in computer science from the University of Turin and the Ph.D. degree in computer science from Politecnico di Torino in 2024. He joined LINKS Foundation in 2019, where he is currently a Senior AI Applied Researcher and Technical Lead in the AI, Data and Space (ADS) Area. His research interests include computer vision and deep learning for Earth observation, with an emphasis on semantic segmentation of satellite imagery and geospatial foundation models.
\end{IEEEbiography}

\begin{IEEEbiography}[{\includegraphics[width=1in,height=1.25in,clip,keepaspectratio]{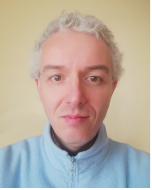}}]{Paolo Garza} received the M.Sc. and Ph.D. degrees in computer engineering from Politecnico di Torino in 2001 and 2005, respectively. Since 2018, he has been an Associate Professor with the Dipartimento di Automatica e Informatica, Politecnico di Torino. His research interests include data mining algorithms, big data analytics, and data science, in particular classification, clustering, itemset mining, and scalable algorithms.
\end{IEEEbiography}

\EOD

\end{document}